\PassOptionsToPackage{table}{xcolor}
\ifdefined\pdfobjcompresslevel
\fi
\documentclass{article} % For LaTeX2e
\usepackage{iclr2027_conference,times}

\usepackage[utf8]{inputenc}
\usepackage[T1]{fontenc}
\usepackage{url}
\usepackage{booktabs}
\usepackage{amsfonts}
\usepackage{nicefrac}
\usepackage{microtype}
\usepackage{graphicx}
\usepackage{subcaption}
\usepackage{multirow}
\usepackage{makecell}
\usepackage{pifont}

\usepackage{threeparttable}
\usepackage{array}
\usepackage{pifont}
\usepackage{amsmath}
\usepackage{float}
\usepackage{xcolor}
\usepackage{wrapfig}
\usepackage{adjustbox}
\usepackage{placeins}
\usepackage{amssymb}
\usepackage{titlesec}
\usepackage[normalem]{ulem}
\titlespacing*{\section}{0pt}{0.6ex}{0.5ex}
\titlespacing*{\subsection}{0pt}{0.4ex}{0.3ex}
\titlespacing*{\paragraph}{0pt}{0.4ex}{0.8em}
\usepackage{tabularx}
\usepackage{array}
\usepackage{amsmath,amsfonts,bm}
\usepackage{hyperref} % 必须最后

\usepackage{amsmath,amsfonts,bm}

\def\eqref#1{equation~\ref{#1}}
\def\1{\bm{1}}

\DeclareMathAlphabet{\mathsfit}{\encodingdefault}{\sfdefault}{m}{sl}
\SetMathAlphabet{\mathsfit}{bold}{\encodingdefault}{\sfdefault}{bx}{n}

\newcommand{\deltext}[1]{\textcolor{red}{\sout{#1}}}
\newcommand{\addtext}[1]{\textcolor{blue}{#1}}
\hypersetup{hidelinks}
\title{DARTCache:Dual-Stage Temporal Reuse Planning for Efficient Inversion-Based Editing}

\author{
\textbf{Yiming Liu}$^{1,3}$ \quad
\textbf{Ben Wan}$^{2}$ \quad
\textbf{Jinbao Xue}$^{2}$ \quad
\textbf{Hui Chen}$^{3,\dagger}$ \quad
\textbf{Guiguang Ding}$^{1,3,\dagger}$
\\
$^{1}$School of Software, Tsinghua University, Beijing, China
\\
$^{2}$JD.com, Beijing, China
\\
$^{3}$BNRist, Tsinghua University, Beijing, China
}

\iclrfinalcopy

\begin{document}

\maketitle
\begingroup
\renewcommand{\thefootnote}{\fnsymbol{footnote}}
\footnotetext[2]{Corresponding authors.}
\endgroup

\par\noindent
\begin{minipage}{\textwidth}
\vspace{-2em}
\centering

% ============================================================
% Method names -- shown only once
% ============================================================
\begin{minipage}[t]{0.495\textwidth}
\centering
\makebox[0.195\linewidth][c]{\fontsize{5}{5.5}\selectfont Full}%
\makebox[0.195\linewidth][c]{\fontsize{5}{5.5}\selectfont\textbf{DARTCache~2.8$\times$}}%
\makebox[0.195\linewidth][c]{\fontsize{5}{5.5}\selectfont EEdit~2.45$\times$}%
\makebox[0.195\linewidth][c]{\fontsize{5}{5.5}\selectfont SenCache~2.28$\times$}%
\makebox[0.195\linewidth][c]{\fontsize{5}{5.5}\selectfont SeaCache~2.45$\times$}%
\end{minipage}
\hfill
\begin{minipage}[t]{0.495\textwidth}
\centering
\makebox[0.195\linewidth][c]{\fontsize{5}{5.5}\selectfont Full}%
\makebox[0.195\linewidth][c]{\fontsize{5}{5.5}\selectfont\textbf{DARTCache~2.8$\times$}}%
\makebox[0.195\linewidth][c]{\fontsize{5}{5.5}\selectfont EEdit~2.45$\times$}%
\makebox[0.195\linewidth][c]{\fontsize{5}{5.5}\selectfont SenCache~2.28$\times$}%
\makebox[0.195\linewidth][c]{\fontsize{5}{5.5}\selectfont SeaCache~2.45$\times$}%
\end{minipage}

\vspace{-0.2mm}

% ============================================================
% Row 1
% ============================================================
\begin{minipage}[t]{0.495\textwidth}
\centering
\includegraphics[width=0.195\linewidth]{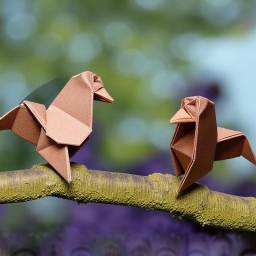}%
\includegraphics[width=0.195\linewidth]{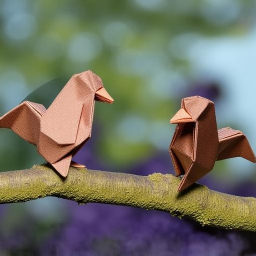}%
\includegraphics[width=0.195\linewidth]{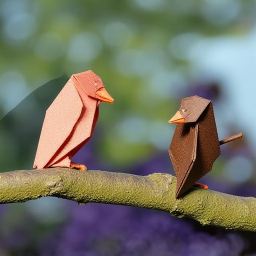}%
\includegraphics[width=0.195\linewidth]{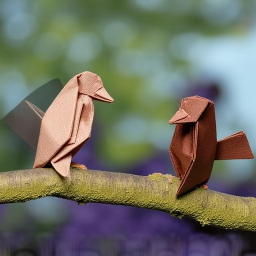}%
\includegraphics[width=0.195\linewidth]{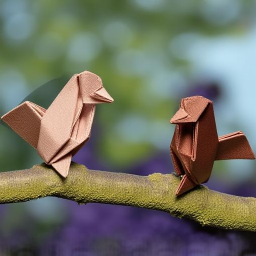}

\vspace{-0.8 mm}

{\scriptsize\itshape
Two \addtext{origami} birds sitting on a branch.}
\end{minipage}
\hfill
\begin{minipage}[t]{0.495\textwidth}
\centering
\includegraphics[width=0.195\linewidth]{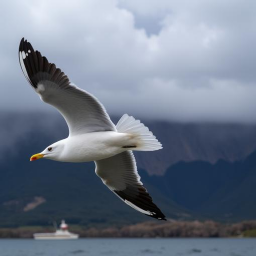}%
\includegraphics[width=0.195\linewidth]{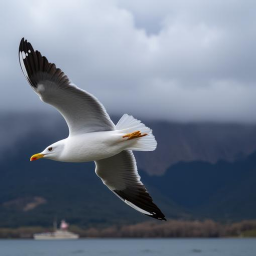}%
\includegraphics[width=0.195\linewidth]{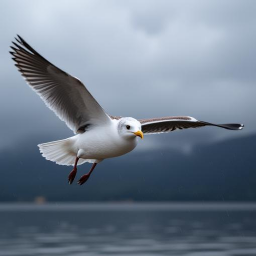}%
\includegraphics[width=0.195\linewidth]{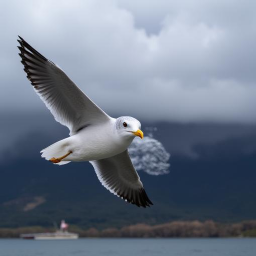}%
\includegraphics[width=0.195\linewidth]{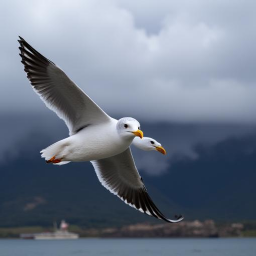}

\vspace{-0.8 mm}

{\scriptsize\itshape
A seagull flying over the water with a \deltext{blue} \addtext{rainy} sky.}
\end{minipage}

\vspace{0.7mm}

% ============================================================
% Row 2
% ============================================================
\begin{minipage}[t]{0.495\textwidth}
\centering
\includegraphics[width=0.195\linewidth]{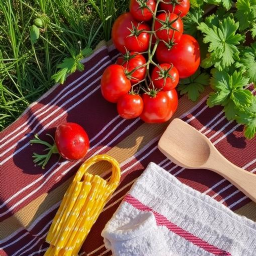}%
\includegraphics[width=0.195\linewidth]{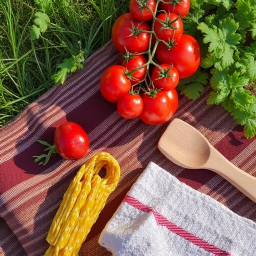}%
\includegraphics[width=0.195\linewidth]{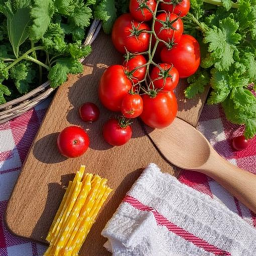}%
\includegraphics[width=0.195\linewidth]{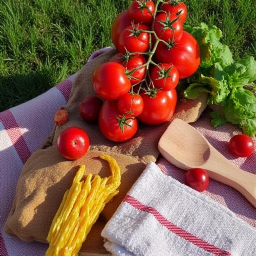}%
\includegraphics[width=0.195\linewidth]{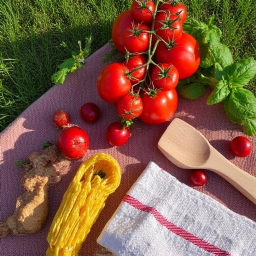}

\vspace{-0.8 mm}

{\scriptsize\itshape
Italian food ingredients on a \deltext{wooden table} \addtext{picnic blanket}.}
\end{minipage}
\hfill
\begin{minipage}[t]{0.495\textwidth}
\centering
\includegraphics[width=0.195\linewidth]{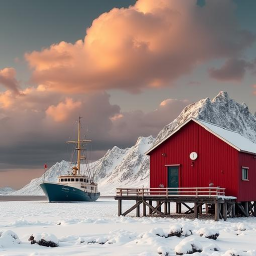}%
\includegraphics[width=0.195\linewidth]{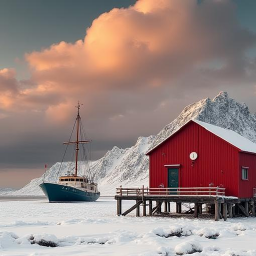}%
\includegraphics[width=0.195\linewidth]{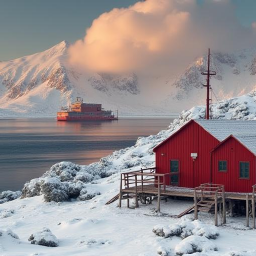}%
\includegraphics[width=0.195\linewidth]{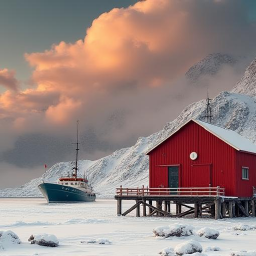}%
\includegraphics[width=0.195\linewidth]{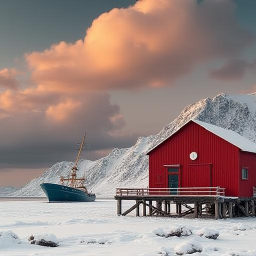}

\vspace{-0.8 mm}

{\scriptsize\itshape \addtext{Digital art of} winter in Lofoten by Johan Hansen.}
\end{minipage}

\vspace{0.7mm}

% ============================================================
% Row 3
% ============================================================
\begin{minipage}[t]{0.495\textwidth}
\centering
\includegraphics[width=0.195\linewidth]{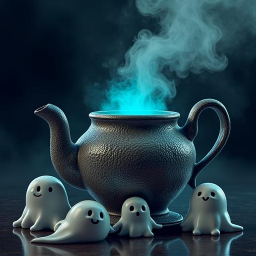}%
\includegraphics[width=0.195\linewidth]{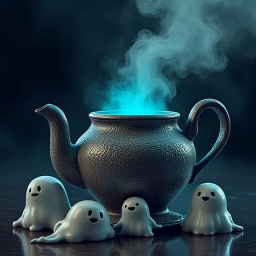}%
\includegraphics[width=0.195\linewidth]{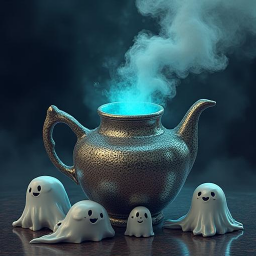}%
\includegraphics[width=0.195\linewidth]{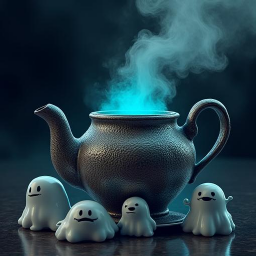}%
\includegraphics[width=0.195\linewidth]{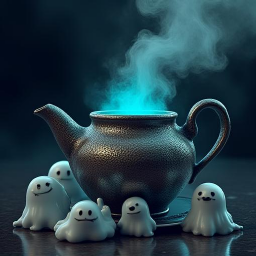}

\vspace{-0.8 mm}

{\scriptsize\itshape
A teapot \addtext{surrounded with ghosts} with smoke coming out of it.}

\end{minipage}
\hfill
\begin{minipage}[t]{0.495\textwidth}
\centering
\includegraphics[width=0.195\linewidth]{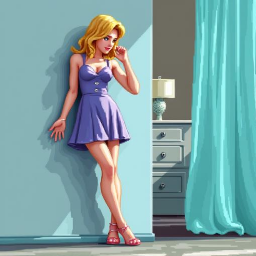}%
\includegraphics[width=0.195\linewidth]{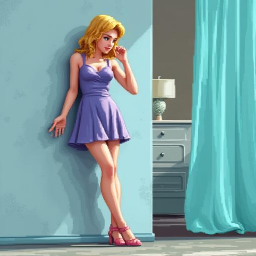}%
\includegraphics[width=0.195\linewidth]{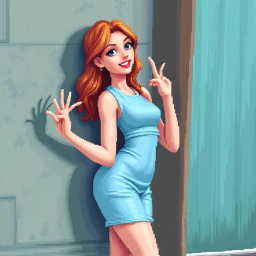}%
\includegraphics[width=0.195\linewidth]{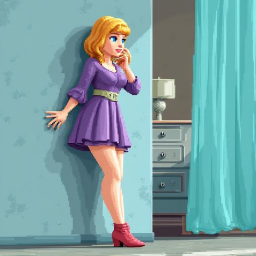}%
\includegraphics[width=0.195\linewidth]{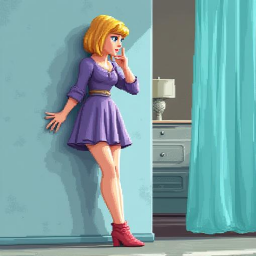}

\vspace{-0.8 mm}

{\scriptsize\itshape
 \addtext{A pixel art of} a woman in a blue dress leaning against a wall.}
\end{minipage}

\vspace{0.7mm}

% ============================================================
% Row 4
% ============================================================
\begin{minipage}[t]{0.495\textwidth}
\centering
\includegraphics[width=0.195\linewidth]{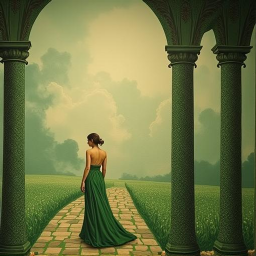}%
\includegraphics[width=0.195\linewidth]{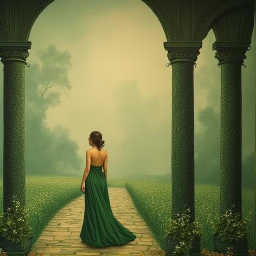}%
\includegraphics[width=0.195\linewidth]{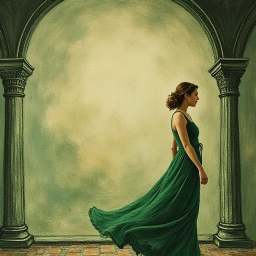}%
\includegraphics[width=0.195\linewidth]{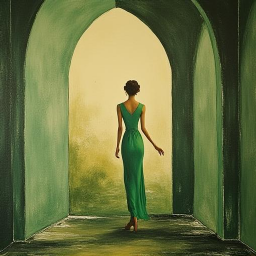}%
\includegraphics[width=0.195\linewidth]{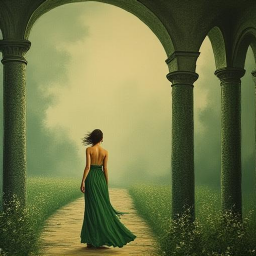}

\vspace{-0.8 mm}

{\scriptsize\itshape
\addtext{A wall mural of} a woman in a green dress walking through an archway.}
\end{minipage}
\hfill
\begin{minipage}[t]{0.495\textwidth}
\centering
\includegraphics[width=0.195\linewidth]{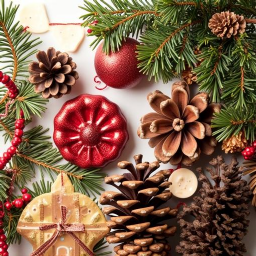}%
\includegraphics[width=0.195\linewidth]{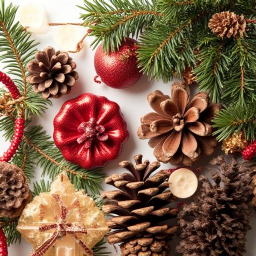}%
\includegraphics[width=0.195\linewidth]{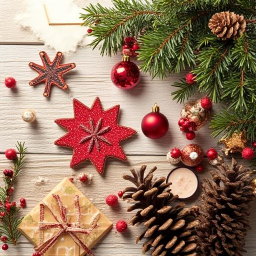}%
\includegraphics[width=0.195\linewidth]{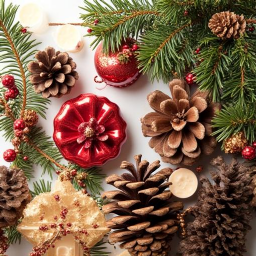}%
\includegraphics[width=0.195\linewidth]{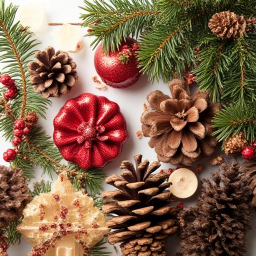}

\vspace{-0.8 mm}

{\scriptsize\itshape
Pine cones, fir cones, and other decorations on \deltext{a table} \addtext{white background}.}
\end{minipage}

\vspace{0.3mm}

\captionof{figure}{\textbf{Qualitative comparison.} DARTCache consistently preserves full-inference editing results across diverse scenarios.}
\label{fig:qualitative_comparison}

\end{minipage}
\par
\begin{abstract}
Inversion-based image editing requires repeated model evaluations during both inversion and denoising, making inference computationally expensive.
Training-free caching can reduce this cost, but applying caching policies independently to the two stages leaves a shared-budget planning problem unresolved: where to refresh predictions within each stage and how to allocate computation between stages.
We propose \textbf{DARTCache}, a training-free framework that jointly plans these two decisions using a single trajectory-based surrogate objective.
We introduce \emph{Temporal Variation Exposure} (TVE), which quantifies cumulative prediction variation between refresh locations.
A quadratic TVE objective promotes exposure-balanced refresh placement and guides stage-wise budget allocation.
\textbf{DARTCache} estimates temporal variation profiles from full-computation trajectories on a small calibration set and constructs fixed refresh schedules without candidate-level replay or online schedule search.
On RF-Inversion and OT-RF, \textbf{DARTCache} achieves end-to-end speedups of 2.80$\times$ and 2.67$\times$, with full-image LPIPS of 0.107 and 0.137 relative to the full-inference outputs, yielding favorable efficiency--fidelity trade-offs against evaluated acceleration baselines.
Further experiments on U-Net-based MasaCtrl and EDICT support the applicability of the planning framework beyond FLUX-based editing pipelines. Code is available at \url{https://github.com/yiming-l21/DARTCache}.
\end{abstract}

\section{Introduction}
Inversion-based diffusion methods provide an effective approach to
real-image editing~\cite{mokady2023nulltext,ju2024direct,rout2025rfinversion,wang2025rfsolver},
enabling semantic modifications while preserving source-image content.
These methods typically involve two iterative stages:
an \emph{inversion} stage that maps the source image to a noisy latent
representation, followed by a \emph{denoising} stage that produces the
edited image under the target
condition~\cite{rout2025rfinversion,wang2025rfsolver}.
Both stages require repeated evaluations of the underlying network,
introducing substantial inference cost.
Reducing this cost while preserving the behavior of the original editing
pipeline is therefore important for practical deployment.

Training-free caching reduces repeated computation by reusing intermediate
features or model predictions across
timesteps~\cite{ma2024deepcache,selvaraju2024fora,zou2025toca,zou2024duca}.
Many existing methods design reuse policies for a single sampling
trajectory~\cite{ma2024deepcache,selvaraju2024fora,zou2025toca,liu2025teacache}.
In inversion-based editing, however, a fixed computation budget must support
both inversion and denoising.
This introduces two planning decisions:
\emph{where} to refresh predictions within each stage and
\emph{how many} fresh evaluations to assign to each stage.
The decisions are coupled through the shared budget:
allocating more evaluations to one stage leaves fewer for the other,
while the utility of each allocation depends on its refresh locations.
Applying a caching policy independently to each stage does not, by itself,
determine an effective joint plan under this constraint.

\begin{wrapfigure}{r}{0.61\textwidth}
    \centering
    \vspace{-1.0em}
    \includegraphics[width=\linewidth]{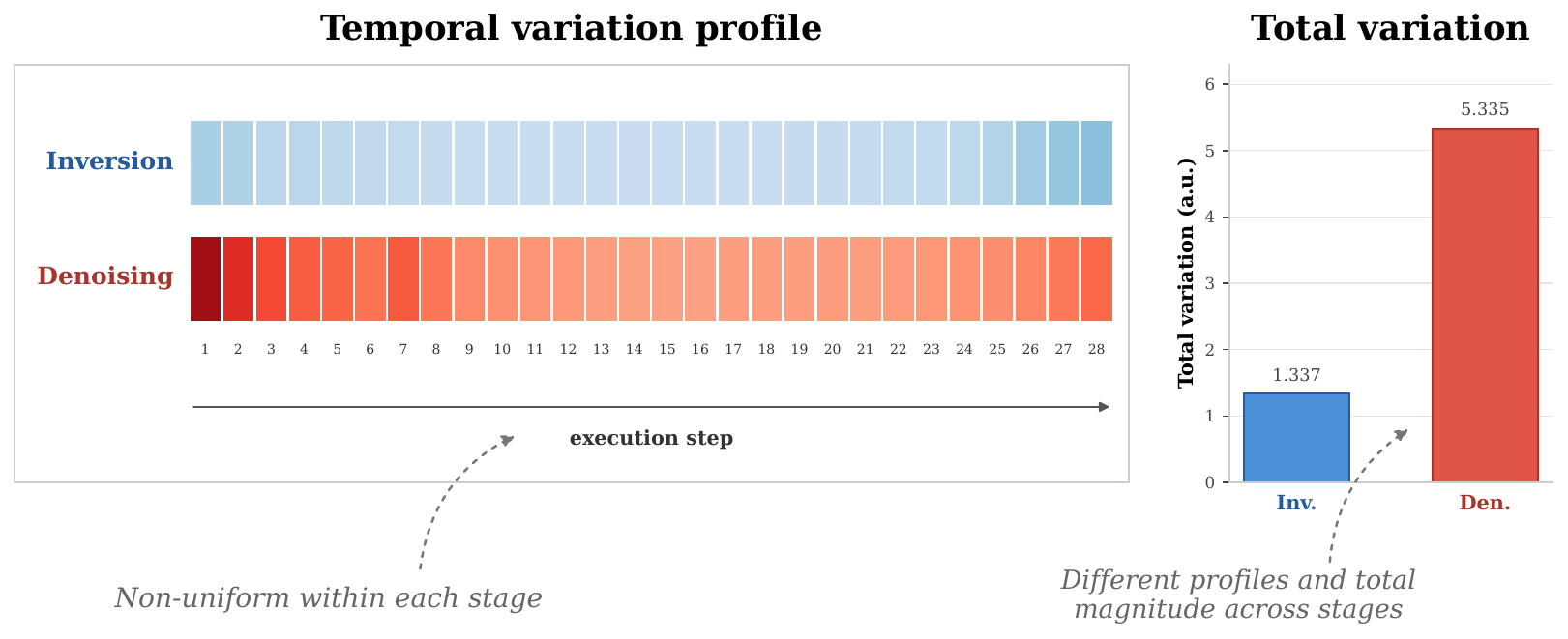}
    \caption{
    \textbf{Dual-stage temporal prediction variation.}
    Inversion and denoising exhibit non-uniform temporal dynamics with
    substantially different variation magnitudes and profiles.
    }
    \label{fig:dual_stage_variation}
    \vspace{-1.0em}
\end{wrapfigure}

Figure~\ref{fig:dual_stage_variation} illustrates two properties that can
inform this planning problem.
First, adjacent-step prediction variation is non-uniform within each stage,
so equally spaced refreshes can span substantially different amounts of
trajectory change.
Second, inversion and denoising differ in both the temporal distribution
and the total magnitude of this variation.
These observations motivate using temporal prediction variation to guide
both refresh placement and stage-wise budget allocation.
The resulting question is whether a common statistic extracted from
full-computation trajectories can support both decisions without evaluating
the output quality of individual candidate plans.

To this end, we introduce \emph{Temporal Variation Exposure} (TVE),
defined as the cumulative prediction variation between consecutive refresh
locations.
Along a full-computation trajectory, accumulated adjacent-step variation
bounds the prediction difference from an earlier step by the triangle
inequality.
This motivates TVE as a tractable surrogate that captures the temporal variation accumulated within a reuse interval.
We minimize the sum of squared interval exposures under a shared
computation budget.
For a fixed stage budget, this objective favors refresh locations that
balance exposure across intervals.
Across stages, the same objective selects the budget split by comparing
the exposures of the resulting schedules.
Thus, refresh placement and stage allocation follow a single planning
criterion.

Based on this formulation, we propose \textbf{DARTCache}, a training-free
framework for dual-stage temporal reuse planning.
DARTCache collects full-computation trajectories on a small calibration
set and estimates an average temporal variation profile for each stage.
For each feasible stage budget, it constructs refresh locations using
cumulative-variation quantiles.
It then evaluates the resulting inversion--denoising budget splits with
the TVE objective and selects the best plan within this schedule family.
The schedules are frozen before evaluation and shared across test examples.
Planning requires no candidate-level replay, and inference requires no
auxiliary prediction model or online schedule optimization.
Once the profiles are collected, schedules for different computation
budgets can be constructed without additional model evaluations.

We evaluate DARTCache on RF-Inversion~\cite{rout2025rfinversion}
and OT-RF~\cite{Lupascu_2026_WACV}, both using FLUX.1-dev.
DARTCache achieves end-to-end speedups of 2.80$\times$ and 2.67$\times$,
with full-image LPIPS of 0.107 and 0.137 relative to the corresponding
full-inference outputs.
These results show favorable efficiency--fidelity trade-offs against the
evaluated acceleration baselines.
Further analyses assess schedule ranking and selection, isolate the
contributions of refresh placement and stage allocation, and examine
robustness to calibration size and composition.
A comparison with an adapted outcome-aware planner shows comparable
fidelity at substantially lower offline planning cost.
Additional quantitative experiments on U-Net-based MasaCtrl and EDICT
support the applicability of the framework beyond FLUX-based editing.

Our contributions are summarized as follows:
\begin{list}{$\bullet$}{
    \setlength{\leftmargin}{1.6em}
    \setlength{\labelsep}{0.5em}
    \setlength{\topsep}{0.2em}
    \setlength{\partopsep}{0pt}
    \setlength{\itemsep}{0.15em}
    \setlength{\parsep}{0pt}
}

\item
We formulate prediction caching for inversion-based image editing as a
\emph{dual-stage temporal reuse planning} problem, jointly selecting
within-stage refresh locations and cross-stage computation budgets.

\item
We introduce TVE as a trajectory-based surrogate and develop a unified
objective for refresh scheduling and stage allocation.
The resulting planner constructs fixed-budget schedules from
full-computation calibration trajectories without candidate-level replay.

\item
We demonstrate competitive efficiency--fidelity trade-offs across
rectified-flow and U-Net-based editing pipelines, supported by analyses
of objective validity, component contributions, calibration robustness,
and offline planning cost.

\end{list}

\section{Related Work}
\label{sec:related-work}
\subsection{Diffusion Model Acceleration}

Diffusion models require repeated network evaluations along an iterative
sampling trajectory, motivating extensive efforts to reduce inference cost.
Existing acceleration approaches mainly follow three directions: reducing
sampling steps through improved numerical solvers
~\cite{song2021ddim,lu2022dpmsolver,lu2025dpmsolverpp}
or distillation
~\cite{luo2023lcm},
reducing per-step computation through token reduction
~\cite{bolya2023tomesd},
and reusing intermediate computations across timesteps through
training-free caching
~\cite{ma2024deepcache,li2024faster,so2024frdiff,selvaraju2024fora,liu2026racfgcache,lan2026postcache}.
Among them, training-free caching is attractive because it requires no
additional training and can be directly applied to pretrained diffusion
models.

Existing caching methods exploit temporal redundancy along diffusion
trajectories through different reuse strategies.
Transformer-based approaches, including FORA~\cite{selvaraju2024fora},
ToCa~\cite{zou2025toca}, and DuCa~\cite{zou2024duca}, improve efficiency
through feature or token reuse across timesteps.
Adaptive methods, such as TeaCache
~\cite{liu2025teacache}, SenCache~\cite{haghighi2026sencache}, and SeaCache
~\cite{chung2026seacache}, determine refresh decisions based on estimated
variation, sensitivity, or feature differences.
Recent offline planning approaches, such as LeMiCa~\cite{lemica},
formulate cache scheduling as budget-constrained optimization using
outcome-aware segment costs obtained through candidate replay.
However, existing caching methods mainly focus on reuse decisions within a
single trajectory. In inversion-based editing, acceleration involves two
iterative stages with different temporal dynamics under a shared computation
budget. Therefore, independent stage-wise caching does not explicitly address
joint refresh scheduling and budget allocation.

\subsection{Image Editing}

Diffusion models have enabled a wide range of image editing tasks, including
prompt-guided editing, image composition, and spatially controlled
manipulation
~\cite{hertz2022p2p,lu2023tficon,shi2023dragdiffusion}.
Training-free editing methods manipulate pretrained diffusion trajectories
through latent modification, attention control, feature injection, or
conditioning guidance
~\cite{hertz2022p2p,tumanyan2023plugandplay,cao2023masactrl},
allowing flexible editing without task-specific retraining.

Among these approaches, inversion-based methods first recover a latent or
noise trajectory from the source image and then perform conditional
generation. Representative methods include DDIM inversion
~\cite{song2021ddim}, Null-Text Inversion
~\cite{mokady2023nulltext}, Direct Inversion
~\cite{ju2024direct}, and recent rectified-flow-based approaches such as
RF-Inversion~\cite{rout2025rfinversion} and RF-Solver
~\cite{wang2025rfsolver}.
Meanwhile, inversion-free approaches avoid explicit inversion and perform
editing through modified generation trajectories
~\cite{xu2024infedit,kulikov2024flowedit}.

Our work focuses on accelerating inversion-based editing.
EEdit~\cite{yan2025eedit} is closely related, as it exploits redundancy in
the editing pipeline through editing-specific caching strategies, token index
preprocessing, and inversion step skipping.
However, it does not jointly optimize refresh placement and stage-wise
computation allocation under a shared budget.
In contrast, we formulate inversion-based acceleration as a
\emph{dual-stage temporal reuse planning} problem, jointly determining
refresh locations and computation budgets across inversion and denoising.

\section{Method}
\label{sec:method}
Unlike standard diffusion generation, inversion-based editing contains two consecutive iterative stages with distinct temporal dynamics. \textbf{DARTCache} jointly plans prediction reuse over inversion and denoising under a fixed number of fresh model evaluations, deciding both where to refresh predictions within each stage and how to distribute the refresh budget between the two stages.

\begin{figure}[t]
    \centering
    \includegraphics[width=1.0\linewidth]{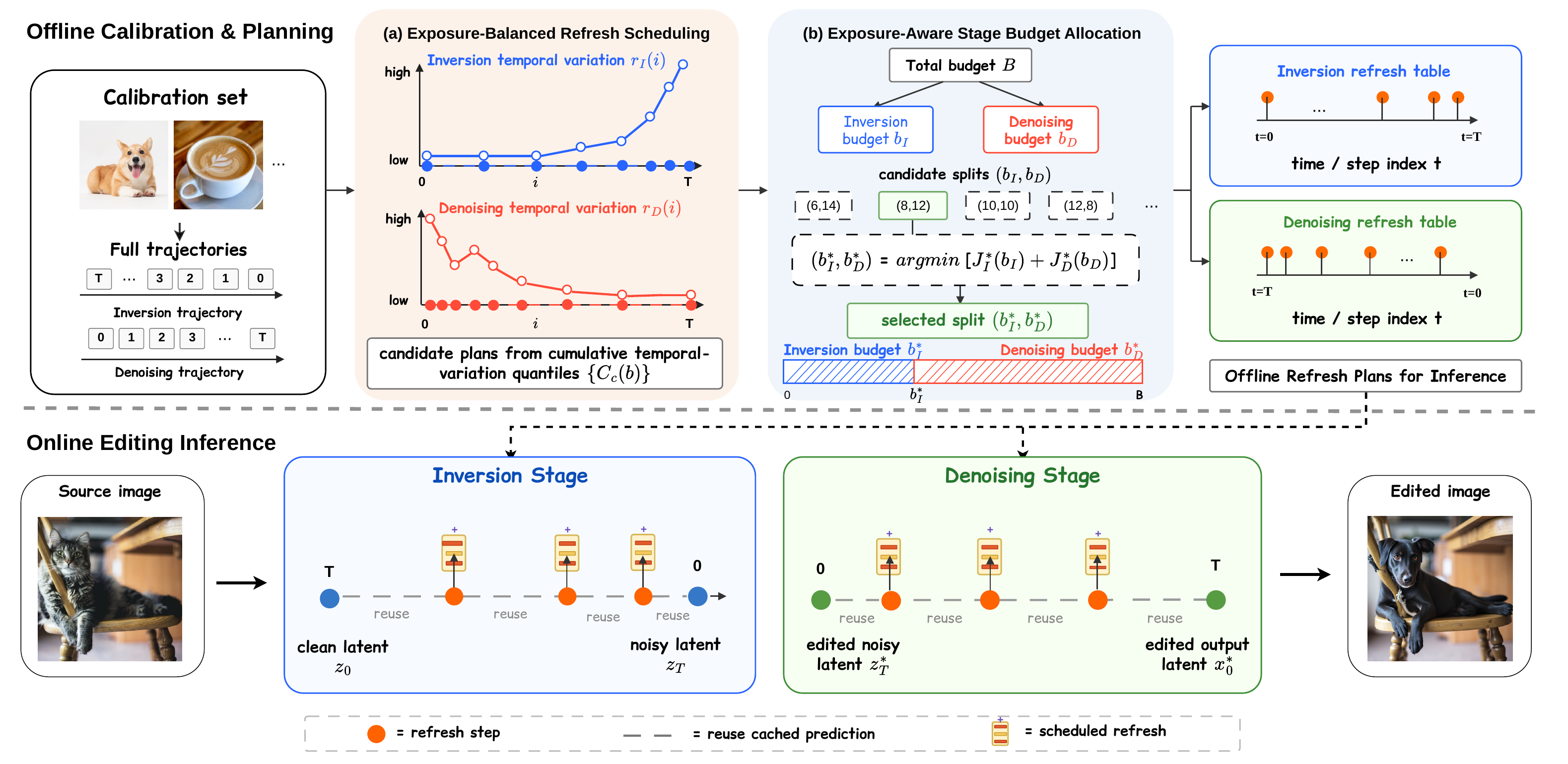}
    \caption{
    \textbf{Overview of DARTCache.}
    Given a calibration set, DARTCache extracts stage-specific temporal
    prediction variation from full inversion and denoising trajectories.
    For each stage-wise budget, it constructs exposure-balanced refresh schedules
    from cumulative temporal variation and then allocates the global computation
    budget between inversion and denoising using the same TVE objective.
    The resulting stage-wise refresh schedules are frozen and directly reused
    during inference.
    }
    \label{fig:overview}
    \vspace{-1em}
\end{figure}

\textbf{DARTCache} builds on the observation that reuse difficulty is closely related to the amount of trajectory change covered by stale predictions, rather than
timestep distance alone.
Based on this observation, \textbf{DARTCache} introduces Temporal Variation Exposure
(TVE), which quantifies the cumulative prediction variation exposed by each
reuse interval. By minimizing the concentration of TVE, \textbf{DARTCache}
jointly determines where predictions should be refreshed within each stage and
how the refresh budget should be allocated between inversion and denoising.
The overall framework is illustrated in Figure~\ref{fig:overview}.

\subsection{Problem Formulation}
\label{sec:dual_stage}

\paragraph{Dual-stage inversion-based editing.}
We consider inversion-based editing as two consecutive iterative stages,
\(s\in\{I,D\}\), corresponding to inversion and denoising.
Timesteps in stage \(s\) are indexed by execution order
\(i=0,\ldots,N_s-1\), and \(p_i^s\) denotes the model prediction used by the
underlying inversion or denoising procedure, e.g., a velocity or noise
prediction.
The formulation is applicable to different prediction semantics as long as
the temporal variation magnitude is measured in the corresponding prediction
space.

\paragraph{Dual-stage prediction reuse.}
For stage \(s\), we define a refresh schedule
\begin{equation}
    C_s=\{c_0^s,\ldots,c_{b_s-1}^s\},
    \qquad
    b_I+b_D=B,
    \label{eq:dual_stage_budget}
\end{equation}
where \(C_s\) contains the timesteps at which fresh model predictions are
evaluated, \(b_s\) is the number of fresh evaluations assigned to stage \(s\),
and \(B\) is the global computation budget.
At timesteps not included in \(C_s\), the latest available prediction is
reused.

Under the shared budget \(B\), temporal reuse therefore involves two coupled
decisions: \emph{where} to place refreshes within inversion and denoising, and
\emph{how} to divide the available fresh evaluations between the two stages.
We next derive a unified objective for both decisions.

\subsection{Temporal Variation Exposure Objective}
\label{sec:variation_modeling}

Temporal reuse becomes less reliable when a stale prediction spans a region
where model predictions change substantially.
Rather than evaluating the reuse error of every candidate schedule,
DARTCache derives a schedule-independent temporal variation profile
directly from full-computation trajectories.

\paragraph{Temporal prediction variation.}
For calibration example \(j\) and stage \(s\), we measure the local prediction
variation between consecutive steps as
\begin{equation}
    q_{j,s}(i)
    =
   \left\|
        p_{j,i}^{s}-p_{j,i-1}^{s}
    \right\|_1,
    \qquad i\geq 1 ,
    \label{eq:local_variation}
\end{equation}
Suppose a prediction computed at step \(a\) is reused at a later step
\(t>a\). The triangle
inequality gives
\begin{equation}
    \left\|
        p_{j,t}^{s}-p_{j,a}^{s}
    \right\|_1
    \leq
    \sum_{u=a+1}^{t}
    q_{j,s}(u).
    \label{eq:variation_bound}
\end{equation}
Thus, the accumulated temporal variation along a reuse interval provides a
trajectory-level surrogate for stale prediction exposure.
Given a candidate refresh schedule, TVE summarizes the temporal variation
covered by its induced reuse intervals and provides a trajectory-based
criterion for offline reuse planning.

Since \textbf{DARTCache} uses a shared offline schedule, we aggregate this local
variation over the calibration set:
\begin{equation}
        r_s(i)=\frac{1}{|\mathcal D_{\mathrm{calib}}|}
    \sum_{j\in\mathcal D_{\mathrm{calib}}} q_{j,s}(i),
    \label{eq:variation_profile}
\end{equation}
where \(r_s(i)\) captures the stage-specific temporal prediction
variation used for offline planning.

\paragraph{Temporal Variation Exposure.}
Given a refresh schedule \(C_s\), two consecutive refresh locations define a
reuse interval.
We define the \emph{Temporal Variation Exposure} (TVE) of the interval as
\begin{equation}
    E_\ell^s(C_s)
    =
    \sum_{i=c_\ell^s+1}^{c_{\ell+1}^s}
    r_s(i).
    \label{eq:tve}
\end{equation}
TVE measures the cumulative prediction variation covered between two consecutive refresh locations.
A large \(E_\ell^s\) therefore indicates that the same stale prediction is
reused across a strongly varying region of the prediction trajectory.

\paragraph{Global TVE objective.}
Under a fixed computation budget, we seek refresh plans that avoid
concentrating excessive temporal prediction variation into a small number of
reuse intervals.
We therefore define the global planning objective as
\begin{equation}
    \mathcal J(C_I,C_D)
    =
    \sum_{s\in\{I,D\}}
    \sum_{\ell}
    \left(E_\ell^s(C_s)\right)^2 .
    \label{eq:global_objective}
\end{equation}

The quadratic objective penalizes concentrated TVE and favors plans in which
prediction variation is more evenly distributed over reuse intervals.
More importantly, Eq.~\ref{eq:global_objective} provides a single criterion
for both planning decisions:
for a fixed stage-wise budget it selects where refreshes should be placed,
while under a fixed global budget it selects how refreshes should be
distributed between inversion and denoising.
We show in the Appendix \ref{app:minimax_to_quadratic} that equalizing TVE
minimizes maximum interval exposure under the TVE formulation, while the quadratic objective provides a discrete concentration penalty motivated by this equal-exposure principle.

\subsection{Exposure-Balanced Refresh Scheduling}
\label{sec:refresh_scheduling}

We first optimize the refresh locations for a given stage-wise budget
\(b_s\).
Under a fixed \(b_s\), all reuse intervals together span the same stage
trajectory, and hence their total accumulated temporal variation is fixed.
Therefore, minimizing the stage-wise contribution of
Eq.~\ref{eq:global_objective} is equivalent to minimizing the dispersion of
TVE across reuse intervals.
The continuous optimum is attained when all intervals have equal TVE;
a detailed derivation is provided in the Appendix \ref{app:theory_scheduling}.
On the discrete trajectory, we realize this equal-exposure principle through
cumulative-variation quantiles.

Specifically, we define the normalized cumulative variation
\begin{equation}
    F_s(i)
    =
    \frac{
        \sum_{u=1}^{i} r_s(u)
    }{
        \sum_{u=1}^{N_s-1} r_s(u)
    } .
    \label{eq:cumulative_variation}
\end{equation}
\textbf{DARTCache} constructs a base refresh schedule using uniformly spaced quantiles of \(F_s\):
\begin{equation}
    C_s(b_s)
    =
    \left\{
        0,\,
        F_s^{-1}\!\left(\frac{1}{b_s-1}\right),
        \ldots,\,
        F_s^{-1}\!\left(\frac{b_s-2}{b_s-1}\right),
        N_s-1
    \right\}.
    \label{eq:variation_quantile_schedule}
\end{equation}

This construction approximately equalizes TVE among reuse intervals on a
discrete trajectory.
Consequently, refreshes become denser where model predictions change rapidly
and sparser where they evolve slowly.
When temporal prediction variation is uniform, cumulative variation is
proportional to timestep distance, and
Eq.~\ref{eq:variation_quantile_schedule} naturally reduces to uniform
refresh scheduling. In practice, we additionally retain a small number of 
boundary-adjacent refresh positions within the prescribed 
budget, as detailed in Appendix~\ref{app:implement}.

\subsection{Exposure-Aware Stage Budget Allocation}
\label{sec:budget_allocation}

The previous section constructs an exposure-balanced refresh schedule
\(C_s(b_s)\) for any given stage-wise budget.
We now optimize the second variable of the global planning problem:
how the total budget \(B\) should be divided between inversion and
denoising.

The same TVE objective also guides cross-stage budget allocation.
Let $V_s=\sum_{i=1}^{N_s-1}r_s(i)$ denote the total temporal variation of
stage $s$.
Under exposure-balanced scheduling,
\[
    \sum_{\ell}(E_\ell^s)^2
    \geq
    \frac{V_s^2}{b_s-1},
\]
indicating that stages with larger temporal variation are favored to receive
more refreshes under the TVE objective; in the continuous relaxation,
$b_s-1\propto V_s$.
A full derivation is provided in the Appendix \ref{app:theory_allocation}.

On the discrete trajectory, however, exact equal exposure may not be
attainable. We therefore evaluate the actual TVE objective induced by
\(C_I(b_I)\) and \(C_D(b_D)\) for every feasible budget split and select
\begin{equation}
    (b_I^\star,b_D^\star)
    =
    \arg\min_{b_I+b_D=B}
    \mathcal J
    \left(
        C_I(b_I),
        C_D(b_D)
    \right).
    \label{eq:budget_allocation}
\end{equation}

Because the feasible number of stage splits is small, \textbf{DARTCache} evaluates all
candidate splits offline.
Eq.~\ref{eq:budget_allocation} therefore gives the exact optimum over
the family of exposure-balanced schedules constructed in
Sec.~\ref{sec:refresh_scheduling}.
Importantly, the allocation retains the native magnitude of temporal
prediction variation in the two stages, allowing stages with different
amounts of temporal variation to receive different computation budgets.

\subsection{DARTCache Inference}
\label{sec:DARTCache_inference}

\textbf{DARTCache} separates offline reuse planning from online execution.
During offline planning, full-computation trajectories from a calibration set
are used to estimate the stage-specific temporal variation
\(r_I(i)\) and \(r_D(i)\).
The exposure-balanced schedules are then constructed for feasible stage-wise
budgets, and the global TVE objective selects the final budget split,
yielding frozen refresh schedules \(C_I^\star\) and \(C_D^\star\).

During inference, these schedules are directly shared across evaluation
examples.
A fresh model evaluation is performed only at the selected refresh locations;
otherwise, the latest available prediction is reused.
Thus, \textbf{DARTCache} requires no per-instance scheduling or online
optimization, introducing only the overhead of cache management during
inference.

\section{Experiments}
\label{sec:experiments}
\subsection{Experimental Setup}
\label{sec:exp_setup}

\begin{table*}[t]
\centering
\caption{
\textbf{Main quantitative comparison on PIE-Bench.}
We compare \textbf{DARTCache} with acceleration baselines under RF-Inversion and OT-RF using FLUX.1-dev.
Fidelity is measured against full inference over the editing mask, background, and full image.
}
\label{tab:main_results}
\resizebox{\textwidth}{!}{
\begin{tabular}{lcccccccccc}
\toprule
& \multicolumn{6}{c}{Fidelity to Full Inference}
& \multicolumn{4}{c}{Efficiency} \\
\cmidrule(lr){2-7}
\cmidrule(lr){8-11}
Method
& PSNR$_{\mathrm{M}}$ $\uparrow$
& LPIPS$_{\mathrm{M}}$ $\downarrow$
& PSNR$_{\mathrm{BG}}$ $\uparrow$
& LPIPS$_{\mathrm{BG}}$ $\downarrow$
& PSNR$_{\mathrm{All}}$ $\uparrow$
& LPIPS$_{\mathrm{All}}$ $\downarrow$
& Inv. (s) $\downarrow$
& Den. (s) $\downarrow$
& Latency (s) $\downarrow$
& Speedup $\uparrow$ \\
\midrule

% ============================================================
% RF-Inversion
% ============================================================
\multicolumn{11}{c}{
\textbf{RF-Inversion}
\quad
\textit{(FLUX.1-dev)}
} \\
\midrule

Full Inference
& $\infty$ & 0.0000
& $\infty$ & 0.0000
& $\infty$ & 0.0000
& 2.28 & 2.33 & 4.71 & $1.00\times$ \\

50\%-step
& 19.22 & 0.1901
& 29.80 & 0.0402
& 22.31 & 0.2191
& 1.15 & 1.15 & 2.39 & $1.97\times$ \\

FORA
& 18.83 & 0.1938
& 29.16 & 0.0452
& 21.71 & 0.2251
& 0.89 & 0.97 & 1.96 & $2.40\times$ \\

ToCa
& 17.26 & 0.2472
& 25.86 & 0.0941
& 19.95 & 0.3143
& 1.50 & 1.54 & 3.14 & $1.50\times$ \\

DuCa
& 18.94 & 0.1924
& 29.38 & 0.0444
& 21.83 & 0.2232
& 1.28 & 1.38 & 2.76 & $1.71\times$ \\

TeaCache
& 20.81 & 0.1503
& 29.45 & 0.0451
& 23.43 & 0.1829
& 0.90 & 0.97 & 1.97 & $2.40\times$ \\

SenCache
& 23.16 & 0.1102
& 30.29 & 0.0440
& 25.37 & 0.1423
& 1.01 & 1.05 & 2.06 & $2.28\times$ \\

SeaCache
& 21.76 & 0.1372
& 27.39 & 0.0749
& 23.58 & 0.1929
& 0.92 & 0.92 & 1.93 & $2.45\times$ \\

EEdit
& 19.02 & 0.1909
& 29.49 & 0.0438
& 21.93 & 0.2215
& 0.73 & 1.10 & 1.92 & $2.45\times$ \\

\rowcolor{gray!10}
\textbf{DARTCache}
& \textbf{24.06} & \textbf{0.0777}
& \textbf{31.94} & \textbf{0.0387}
& \textbf{26.90} & \textbf{0.1071}
& 0.48 & 1.12 & \textbf{1.68} & \textbf{$2.80\times$} \\

\midrule

\multicolumn{11}{c}{
\textbf{OT-RF}
\quad
\textit{(FLUX.1-dev)}
} \\
\midrule

Full Inference
& $\infty$ & 0.0000
& $\infty$ & 0.0000
& $\infty$ & 0.0000
& 2.03 & 2.02 & 4.04 & $1.00\times$ \\

50\%-step
& 19.91 & 0.1151
& 22.27 & 0.1468
& 21.08 & 0.2195
& 1.04 & 1.03 & 2.07 & $1.95\times$ \\

FORA
& 17.70 & 0.1777
& 19.79 & 0.2210
& 18.84 & 0.3358
& 0.77 & 0.76 & 1.53 & $2.62\times$ \\

ToCa
& 18.61 & 0.1483
& 20.73 & 0.1848
& 19.74 & 0.2794
& 1.32 & 1.26 & 2.58 & $1.56\times$ \\

DuCa
& 22.05 & 0.0817
& 24.44 & 0.1041
& 23.14 & 0.1568
& 1.48 & 1.41 & 2.89 & $1.39\times$ \\

TeaCache
& 21.44 & 0.0957
& 23.78 & 0.1231
& 22.50 & 0.1848
& 0.74 & 0.81 & 1.56 & $2.58\times$ \\

SenCache
& 20.19 & 0.1230
& 22.46 & 0.1533
& 21.23 & 0.2331
& 0.71 & 0.83 & 1.55 & $2.60\times$ \\

SeaCache
& 21.95 & 0.0906
& 24.36 & 0.1127
& 23.04 & 0.1562
& 0.67 & 0.87 & 1.54 & $2.62\times$ \\

EEdit
& 14.78 & 0.2345
& 16.87 & 0.2990
& 15.90 & 0.3434
& 0.76 & 0.98 & 1.74 & $2.32\times$ \\

\rowcolor{gray!10}
\textbf{DARTCache}
& \textbf{23.70} & \textbf{0.0706}
& \textbf{25.98} & \textbf{0.0906}
& \textbf{24.67} & \textbf{0.1374}
& 0.54 & 0.97 & \textbf{1.51} & \textbf{$2.67\times$} \\
\bottomrule
\end{tabular}
}
\end{table*}
\begin{figure*}[t]
    \centering
    \vspace{-0.35cm}
    \hspace{-0.8cm}
    \includegraphics[height=3.6cm,keepaspectratio]{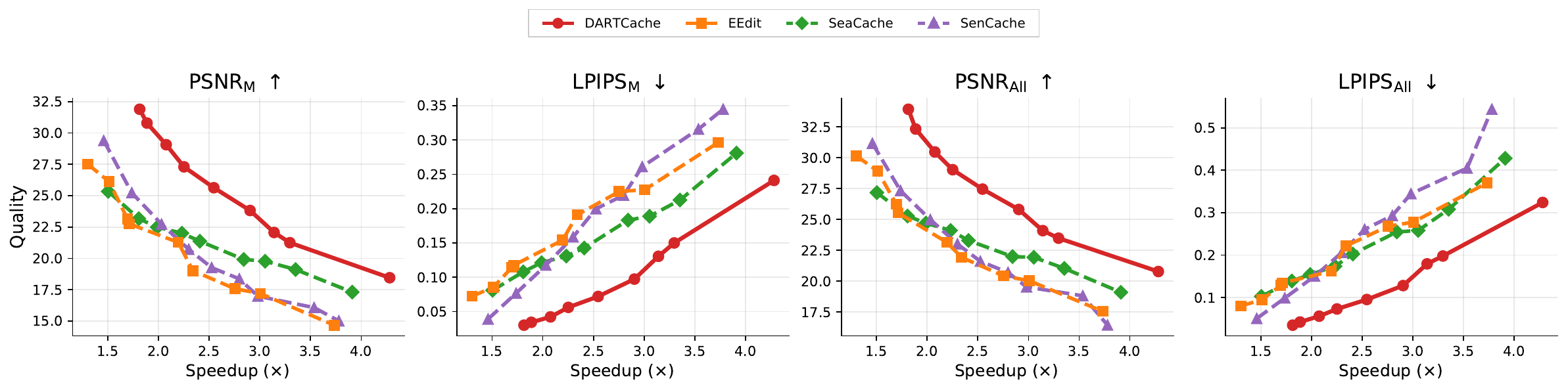}
    \caption{\textbf{Speed--quality trade-off.}
    DARTCache consistently achieves better fidelity at comparable speedups.}
    \vspace{-0.5cm}
    \label{fig:pareto_curves}
\end{figure*}

\paragraph{Models and baselines.}
We evaluate \textbf{DARTCache} on RF-Inversion~\cite{rout2025rfinversion}
and OT-RF~\cite{Lupascu_2026_WACV}, both using FLUX.1-dev.
We follow the official host configurations unless otherwise specified.
Baselines include FORA, ToCa, DuCa, TeaCache, SenCache, and
SeaCache~\cite{selvaraju2024fora,zou2025toca,zou2024duca,
liu2025teacache,haghighi2026sencache,chung2026seacache},
and the editing-specific EEdit~\cite{yan2025eedit}. For absolute editing-quality comparison in Table 2, we additionally include representative editing methods, including Prompt-to-Prompt~\cite{hertz2022p2p}, MasaCtrl~\cite{cao2023masactrl}, PnP~\cite{tumanyan2023plugandplay}, InfEdit~\cite{xu2024infedit}, RF-Solver-Edit~\cite{wang2025rfsolver}, FlowEdit~\cite{kulikov2024flowedit}, UniEdit-Flow~\cite{jiao2026unieditflow}, and StableFlow~\cite{Avrahami_2025_CVPR}, following their released or reported configurations.
Adaptations and configurations of the acceleration baselines are detailed in
Appendix~\ref{app:baseline_configs}.

\paragraph{Main evaluation settings.}
Full inference follows the official 28-step configuration per stage.
RF-Inversion executes 27 inversion updates (indices 0--26) and
28 denoising updates (0--27), totaling 55 Transformer evaluations.
Its guidance scale is 7.0; OT-RF follows its official settings.
We calibrate DARTCache on 70 PIE-Bench examples and evaluate all main results in Tables \ref{tab:main_results} and \ref{tab:editing_quality_efficiency} on the disjoint remaining 630 examples, using a fixed split seed of 0. Profiles and schedules are frozen before evaluation.
The default budget $B=20$ counts fresh Transformer evaluations
across both stages, excluding text encoding, VAE operations,
and offline calibration.

\paragraph{Data and metrics.}
PIE-Bench~\cite{ju2024direct} contains 700 examples across 10 editing
types, with source/target prompts and editing masks. All main results are evaluated on the fixed 630-example evaluation split disjoint from the 70-example calibration set.
Table \ref{tab:main_results} measures fidelity to the corresponding
full-inference outputs using full-image, edited-region, and background
PSNR and LPIPS~\cite{zhang2018lpips}.
Table \ref{tab:editing_quality_efficiency} evaluates absolute editing quality on the same 630-example split.
Its PSNR and AlexNet LPIPS compare outputs with full RGB source images.
CLIP-I and CLIP-T use normalized-feature cosine similarity from
\texttt{CLIP ViT-L/14} against source images and target prompts,
respectively.
We also report latency and speedup relative to full inference.

\paragraph{Implementation details.}
Experiments use PyTorch and NVIDIA H200 GPUs.
Caches are reset between inversion and denoising.
OT-RF reuses Transformer predictions while executing OT control
and latent updates at every step.
For Table~\ref{tab:main_results} and ~\ref{tab:editing_quality_efficiency}, eight single-GPU
workers process separate examples at $512\times512$, in BF16,
with batch size 1.
Each case is timed once with CUDA synchronization and no additional
warm-up.
Timing includes text encoding and VAE operations, but excludes
model loading and image saving.

\subsection{Main Results}
\label{sec:main_results}

\paragraph{Quantitative comparison.}
Table~\ref{tab:main_results} reports fidelity and efficiency on
RF-Inversion and OT-RF.
At the reported operating points, \textbf{DARTCache} achieves the
lowest full-image LPIPS among the evaluated acceleration methods,
with values of 0.107 and 0.137 at $2.80\times$ and $2.67\times$
speedups, respectively.
It also preserves edited and background content effectively,
supporting its applicability to both evaluated editors.
Appendix~\ref{app:lemica} compares fidelity and offline cost
with an adapted outcome-aware planner.

\begin{wraptable}[14]{r}{0.47\textwidth}
\vspace{-1.0\baselineskip}
\centering

\caption{
\textbf{Editing quality and efficiency on PIE-Bench.}
PSNR and LPIPS are measured against source images.
}
\label{tab:editing_quality_efficiency}

\vspace{-2mm}
\fontsize{6.3}{6.8}\selectfont
\renewcommand{\arraystretch}{0.72}
\setlength{\tabcolsep}{1.5pt}

\begin{tabular}{@{}lccccc@{}}
\toprule
Method
& CLIP-T $\uparrow$
& CLIP-I $\uparrow$
& LPIPS $\downarrow$
& PSNR $\uparrow$
& Latency $\downarrow$ \\
\midrule

Prompt-to-Prompt
& 25.75
& 86.32
& 0.240
& 20.94
& 45.70 \\

MasaCtrl
& 24.00
& 87.70
& 0.180
& 19.12
& 6.48 \\

MasaCtrl+DI
& 24.39
& 90.88
& 0.153
& 19.50
& 9.36 \\

PnP
& 25.00
& 91.13
& 0.116
& 22.30
& 6.32 \\

PnP+DI
& 25.48
& 87.92
& 0.182
& 19.12
& 4.77 \\

InfEdit
& 25.67
& 91.44
& 0.173
& 21.86
& 0.63 \\

\midrule

RF-Inversion
& 25.81
& 85.26
& 0.365
& 18.01
& 4.71 \\

RF-Solver-Edit
& 25.80
& 86.08
& 0.300
& 21.05
& 9.78 \\

FlowEdit
& 26.16
& 87.97
& 0.280
& 18.53
& 3.91 \\

OT-RF
& 24.96
& 85.08
& 0.287
& 16.84
& 4.04 \\

UniEdit-Flow
& 25.71
& 89.53
& 0.154
& 25.49
& 2.16 \\

StableFlow
& 24.76
& 92.70
& 0.180
& 19.93
& 10.85 \\

\midrule

EEdit-SLoC
& 25.83
& 85.59
& 0.367
& 17.82
& 3.13 \\

EEdit-SLoC+ISS
& 25.80
& 85.57
& 0.367
& 17.82
& 1.92 \\

DARTCache-RF
& 25.86
& 85.55
& 0.359
& 18.21
& 1.68 \\

DARTCache-OT-RF
& 25.37
& 85.40
& 0.402
& 17.28
& 1.51 \\

\bottomrule
\end{tabular}

\end{wraptable}

\paragraph{Editing quality and efficiency.}
Table~\ref{tab:editing_quality_efficiency} complements the full-inference fidelity evaluation in Table 1 with source-referenced editing and preservation metrics on the same held-out 630-example evaluation split.
On RF-Inversion, \textbf{DARTCache} reduces latency from 4.71\,s
to 1.68\,s while maintaining CLIP scores and source-preservation
metrics close to the full host.
It also achieves higher CLIP-T and PSNR, lower LPIPS, and lower
latency than the reported EEdit-SLoC+ISS configuration. On OT-RF, latency decreases from 4.04\,s to 1.51\,s.
CLIP-T, CLIP-I, and PSNR increase, whereas source-referenced LPIPS
rises from 0.287 to 0.402.
These results indicate a trade-off among quality metrics rather
than uniform improvement.

\paragraph{Trade-off curves.}
Figure~\ref{fig:pareto_curves} compares efficiency--fidelity trade-offs
across multiple operating points.
DARTCache achieves higher PSNR and lower LPIPS than the plotted
baselines at comparable speedups for both edited-region and
full-image evaluation.
The advantage therefore extends beyond the default budget.

\subsection{Ablation Studies}
\label{sec:ablation}
\begin{figure*}[t]
    \centering
    \hspace{-1.0cm}
    \includegraphics[height=3.6cm,keepaspectratio]{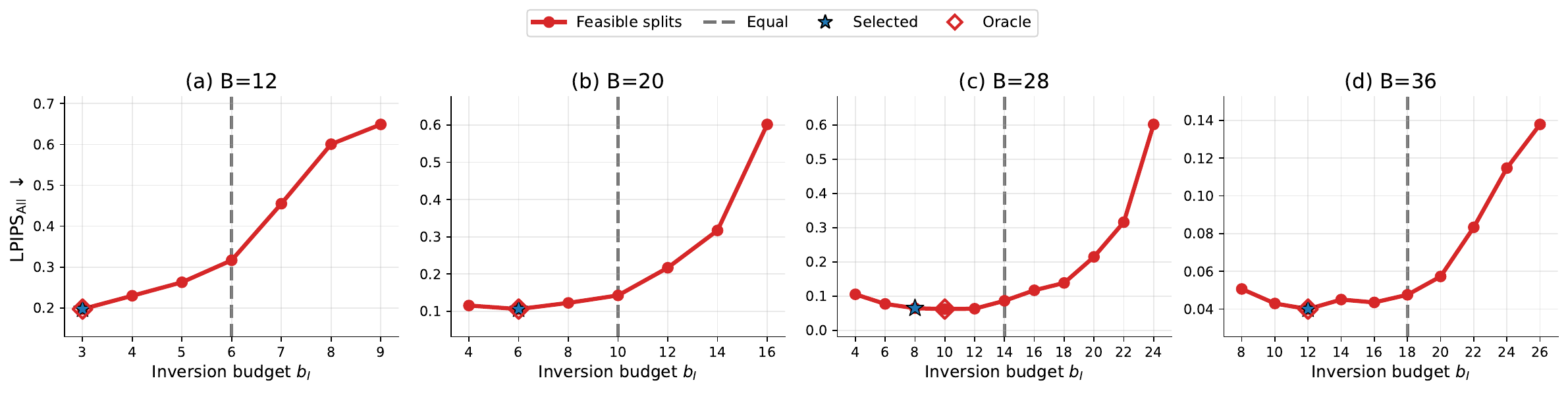}
    \caption{
    \textbf{Validation of stage budget allocation.}
    The objective-selected split matches the empirical LPIPS oracle at
    $B=12$, $20$, and $36$, and remains within one search interval at
    $B=28$, consistently outperforming equal allocation.
    }
    \vspace{-1em}
    \label{fig:budget_allocation}
\end{figure*}

Unless otherwise specified, ablations use RF-Inversion with FLUX.1-dev.
We examine component contributions, objective validity, stage
allocation, and calibration sensitivity.

\paragraph{Contribution of each component.}
Table~\ref{tab:component_ablation} compares uniform and
exposure-balanced scheduling under equal and TVE-selected allocations
at $B=28$.
With the $14/14$ split, exposure-balanced scheduling reduces
full-image LPIPS from 0.1157 to 0.0877.
The $8/20$ allocation improves both scheduling variants, and
combining it with exposure-balanced scheduling achieves 0.0603.
Both placement and allocation thus contribute to the improvement.
\begin{table*}[t]
\centering

% ==================== Left ====================
\begin{minipage}[t]{0.54\textwidth}
\vspace{0pt}
\centering

\captionof{table}{
\textbf{Component ablation of DARTCache.}
Exposure-balanced scheduling improves fidelity,
while stage budget allocation provides further gains.
}
\label{tab:component_ablation}

\vspace{-0.35em}
\scriptsize
\setlength{\tabcolsep}{1.8pt}
\renewcommand{\arraystretch}{1.05}

\resizebox{\linewidth}{!}{
\begin{tabular}{cc c cccc}
\toprule

\multicolumn{2}{c}{Components}
& \multicolumn{1}{c}{Budget}
& \multicolumn{4}{c}{Fidelity to Full Inference} \\

\cmidrule(lr){1-2}
\cmidrule(lr){3-3}
\cmidrule(lr){4-7}

Scheduling
& Allocation
& Inv./Den.
& PSNR$_M$ $\uparrow$
& LPIPS$_M$ $\downarrow$
& PSNR$_{All}$ $\uparrow$
& LPIPS$_{All}$ $\downarrow$ \\
\midrule

$\times$ & $\times$
& 14/14
& 22.770 & 0.0949
& 26.303 & 0.1157 \\

$\checkmark$ & $\times$
& 14/14
& 25.427 & 0.0593
& 28.003 & 0.0877 \\

$\times$ & $\checkmark$
& 8/20
& 27.022 & 0.0593
& 28.990 & 0.0738 \\

$\checkmark$ & $\checkmark$
& 8/20
& \textbf{27.846} & \textbf{0.0403}
& \textbf{30.287} & \textbf{0.0603} \\

\bottomrule
\end{tabular}
}

\end{minipage}
\hfill
% ==================== Right ====================
\begin{minipage}[t]{0.44\textwidth}
\vspace{0pt}
\centering

\captionof{table}{
\textbf{Comparison of offline objectives.}
Quadratic TVE achieves the strongest ranking agreement and lowest selection regret.
}
\label{tab:objective_comparison}

\vspace{-0.35em}
\scriptsize
\setlength{\tabcolsep}{3.2pt}
\renewcommand{\arraystretch}{1.15}

\begin{tabular}{lccc}
\toprule
Objective
& $\rho\uparrow$
& Top-1 regret$\downarrow$
& Top-5 regret$\downarrow$ \\
\midrule

Endpoint
& 0.6433
& 0.0501
& 0.0371 \\

Integrated
& 0.7695
& 0.0194
& 0.0134 \\

Lexi-Minimax
& 0.9316
& 0.0294
& 0.0178 \\

\textbf{Quadratic TVE}
& \textbf{0.9637}
& \textbf{0.0116}
& \textbf{0.0102} \\

\bottomrule
\end{tabular}

\end{minipage}

\vspace{-1.6em}
\end{table*}

\paragraph{Validation of stage budget allocation.}

We evaluate allocation across $B\in\{12,20,28,36\}$ using
exposure-balanced schedules for each split.
The TVE-selected split outperforms equal allocation at all four
budgets, matches the empirical LPIPS oracle among evaluated splits
at $B=12,20,36$, and differs by one evaluated split interval
at $B=28$.
This supports its effectiveness as an allocation criterion
in the tested settings.

\begin{table*}[t]
\centering
\caption{Comparison with jointly tuned scheduling baselines on PIE-Bench with
$B=20$. Calibration LPIPS is measured on the 70 calibration cases; test
metrics are measured on the disjoint 630 held-out edits. Lower is better for all reported metrics.}
\label{tab:jointly_tuned_scheduling}
\small
\setlength{\tabcolsep}{6pt}
\begin{tabular}{lccccc}
\hline
Method & $b_I/b_D$ & Cal. LPIPS$_\mathrm{All}$ & Test LPIPS$_\mathrm{All}$ & Test LPIPS$_\mathrm{M}$ & Cal. cost (GPU-h) \\
\hline
U-Equal         & 10/10 & 0.1388 & 0.1657 & 0.1338 & 0 \\
U-TVE           & 6/14  & 0.1024 & 0.1673 & 0.1427 & 0.1491 \\
U-Joint         & 6/14  & 0.1024 & 0.1673 & 0.1427 & 0.513 \\
U-3Phase        & 4/16  & 0.0969 & 0.1212 & 0.1023 & 3.260 \\
TVE-Tuned       & 6/14  & 0.0851 & 0.1071 & 0.0777 & 0.393 \\
\textbf{DARTCache} & \textbf{6/14} & 0.0851 & \textbf{0.1071} & \textbf{0.0777} & \textbf{0.1491} \\
U-Piecewise     & 4/16  & 0.0992 & 0.1267 & 0.0978 & 3.290 \\
Outcome-Search  & 5/15  & \textbf{0.0776} & \textbf{0.1066} & 0.0892 & 5.010 \\
\hline
\end{tabular}
\end{table*}

\paragraph{Validation of the TVE objective.}

\begin{wrapfigure}[15]{r}{0.44\textwidth}
\vspace{-1.3em}
\centering

\includegraphics[width=\linewidth,keepaspectratio]
{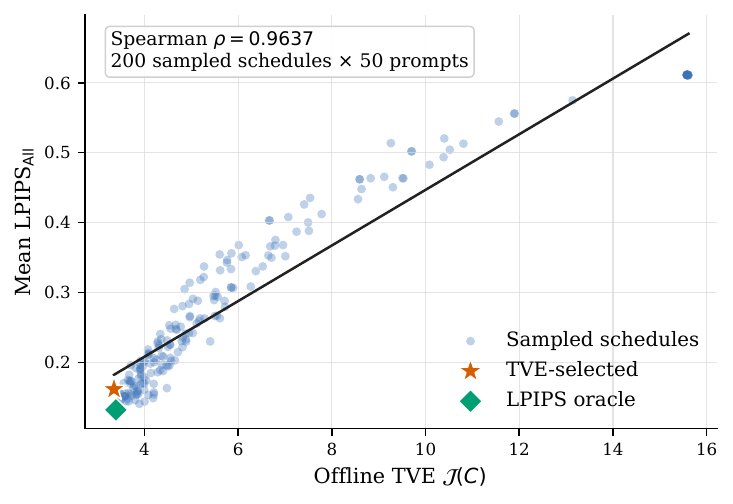}

\vspace{-0.5em}
\caption{
\textbf{Validation of the optimization objective.}
The offline objective $\mathcal{J}(C)$ strongly aligns with actual
schedule degradation over sampled refresh schedules.
}
\label{fig:objective_validation1}

\vspace{-0.8em}
\end{wrapfigure}

We sample 200 refresh schedules at a fixed $10/10$ stage split
and evaluate each on 50 prompts.
The objective $\mathcal{J}$ is computed solely from frozen
calibration profiles.
Figure~\ref{fig:objective_validation1} shows a Spearman correlation
of 0.9637 between TVE and mean full-image LPIPS relative to
full inference.
The TVE-selected schedule also has low regret relative to the
best candidate in the sampled pool, supporting its use for
schedule ranking and selection.

Table~\ref{tab:objective_comparison} compares quadratic TVE with
Endpoint, Integrated, and Lexi-Minimax on the same candidates.
Quadratic TVE achieves the highest rank correlation and lowest
Top-1 and Top-5 regret at this setting.
Top-$k$ regret compares the best empirical result among the
objective's top-$k$ candidates with the sampled-pool oracle.
Additional budgets and host comparisons appear in
Appendix~\ref{app:objective_solver}.

\paragraph{Comparison with Jointly Tuned Scheduling Baselines.}
We compare eight scheduling configurations on FLUX.1-dev with RF-Inversion, using 70 calibration and 630 held-out PIE-Bench cases at \(B=20\). Outcome-tuned baselines select schedules by calibration LPIPSAll through complete editing replay. DARTCache instead derives allocation and placement from temporal variation profiles. All schedules are frozen before testing; detailed configurations appear in Appendix ~\ref{app:jointly_tuned_scheduling}.

Table~\ref{tab:jointly_tuned_scheduling} shows that DARTCache reduces test LPIPSAll by 36.0\%, 11.6\%, and 15.5\% relative to U-Joint, U-3Phase, and U-Piecewise, respectively, and matches TVE-Tuned. Outcome-Search achieves slightly lower LPIPSAll (0.1066 versus 0.1071), but higher edited-region error and 33.6$\times$ the calibration GPU-hour cost.

\begin{table*}[t]
\centering
\caption{Comparison with three LeMiCa-style planning configurations
on PIE-Bench under $B=20$. All fidelity metrics are evaluated
on the same 630 held-out edits. Final MAE measures deviation
at the final denoising latent. Offline calls count Transformer
evaluations required for calibration, including reference
trajectories and segment replay.}
\label{tab:lemica_comparison}
\small
\setlength{\tabcolsep}{6pt}
\begin{tabular}{lcccccc}
\hline
Method & $b_I/b_D$ &
LPIPS$_{\mathrm{All}}\downarrow$ &
LPIPS$_{\mathrm{M}}\downarrow$ &
Final MAE$\downarrow$ &
Offline calls$\downarrow$ &
GPU-h$\downarrow$ \\
\hline
Stage-K8
& 6/14 & 0.1103 & 0.0762 & 0.10987
& 261,590 & 6.61 \\

Stage-Unrestricted
& 5/15 & 0.1053 & 0.0778 & 0.10687
& 425,810 & 10.31 \\

LeMiCa-E2E
& 7/13 & \textbf{0.1036} & \textbf{0.0699}
& \textbf{0.10453} & 966,770 & 22.42 \\

\textbf{DARTCache}
& \textbf{6/14} & 0.1071 & 0.0777 & 0.10669
& \textbf{3,850} & \textbf{0.1491} \\
\hline
\end{tabular}
\end{table*}

\paragraph{Comparison with LeMiCa-Style Planners}
We compare three dual-stage LeMiCa adaptations using the same FLUX.1-dev/RF-Inversion setup, 70 calibration and 630 held-out PIE-Bench cases, and online budget \(B=20\). Stage-K8 measures stage-terminal latent errors with a maximum reuse interval of eight positions. Stage-Unrestricted removes this constraint, while LeMiCa-E2E further propagates inversion perturbations through subsequent denoising to measure final-latent errors. All variants use latent-MAE edge costs and jointly select stage allocation and refresh positions.

LeMiCa-E2E achieves the lowest mean errors across all three fidelity metrics, with LPIPSAll of 0.1036 versus 0.1071 for DARTCache. However, it requires 966,770 offline Transformer evaluations versus 3,850, or 251.1$\times$ as many calls. DARTCache therefore achieves competitive fidelity at substantially lower calibration cost. Detailed graph construction, edge-cost evaluation, and calibration-size analyses are provided in Appendix ~\ref{app:lemica}.

\paragraph{Calibration profile sensitivity.}

\setlength{\intextsep}{2pt}
\setlength{\columnsep}{6pt}

\begin{wraptable}[7]{r}{0.46\textwidth}
\vspace{-0.4em}
\centering

\captionsetup{skip=2pt}
\caption{\textbf{Calibration profile sensitivity.}}
\label{tab:calibration_robustness}

\scriptsize
\setlength{\tabcolsep}{2.0pt}
\renewcommand{\arraystretch}{0.88}

\begin{tabular}{c cccc}
\toprule
Calib.
& PSNR$_M$ $\uparrow$
& LPIPS$_M$ $\downarrow$
& PSNR$_{All}$ $\uparrow$
& LPIPS$_{All}$ $\downarrow$ \\
\midrule

5\%
& 24.0072 & 0.0767
& 26.8243 & 0.1056 \\

10\%
& 24.1234 & 0.0734
& 26.9247 & 0.1064 \\

25\%
& 24.1863 & 0.0764
& 26.9561 & 0.1061 \\

50\%
& 24.1862 & \textbf{0.0760}
& 26.9685 & 0.1053 \\

100\%
& \textbf{24.2489} & 0.0761
& \textbf{26.9931} & \textbf{0.1051} \\

\bottomrule
\end{tabular}

\vspace{-0.8em}
\end{wraptable}

We construct profiles from 35, 70, 175, 350, and 700 PIE-Bench
examples, corresponding to 5\%, 10\%, 25\%, 50\%, and 100\% coverage.
All resulting schedules are evaluated on the full 700 examples,
including their calibration subsets.
Performance varies little across these settings, with full-image LPIPS
ranging from 0.1051 to 0.1064.
This indicates limited sensitivity to calibration coverage.
This experiment assesses profile-based planning sensitivity,
not held-out generalization.

\section{Conclusion}
\label{sec:conclusion}
We formulate training-free caching for inversion-based image editing as a dual-stage temporal reuse planning problem. \textbf{DARTCache} uses Temporal Variation Exposure (TVE) to align refresh decisions with prediction variation along the trajectory, and jointly optimizes stage-wise refresh scheduling and inversion--denoising budget allocation under a shared computation budget. Experiments on RF-Inversion and OT-RF show that this dual-stage planning consistently improves the efficiency-fidelity trade-off across
the evaluated inversion-based editing pipelines.

\newpage
\section*{Acknowledgments and Disclosure of Funding}

This work was supported by National Natural Science Foundation of China (No. 62525103) and Beijing Natural Science Foundation (L247026).
\section*{AI use statement}

In this work, we used generative AI tools to provide feedback on research
methodology and experimental design, assist with implementation and result
interpretation, and support manuscript editing and literature search, and assist with checking mathematical derivations.
We did not use generative AI to generate experimental results or replace
human verification of scientific claims.
All AI-assisted code, analyses, and manuscript content were reviewed and
verified by the authors.
We take full responsibility for the final content of this work, including
all reported results and scientific claims.
\bibliography{references}
\bibliographystyle{iclr2027_conference}

\clearpage
\appendix
\appendix

\section{Limitations}
\label{app:limitations}

\textbf{DARTCache} still has several limitations.
First, TVE is designed as a tractable surrogate for reuse difficulty based on
accumulated prediction variation. While it is strongly aligned with empirical
fidelity degradation, it does not explicitly model the nonlinear propagation
and interaction of reuse errors across subsequent inversion and denoising
steps.

Second, \textbf{DARTCache} adopts dataset-level temporal variation profiles estimated
from an offline calibration set and freezes the resulting schedules during
evaluation. This design keeps test-time overhead negligible, but may be less
responsive to atypical samples or distribution shifts whose temporal dynamics
differ substantially from the calibration data.

Third, TVE relies on the temporal prediction variation measured under
a fixed model architecture and prediction parameterization.
Therefore, the resulting schedules are intended for the same
host pipeline rather than arbitrary cross-model transfer.

Finally, refresh locations are constructed through exposure-balanced
cumulative-variation quantiles. Therefore, the resulting stage allocation is
optimized over this structured schedule family rather than the complete space
of discrete refresh schedules. Exploring more general discrete scheduling
while retaining the simplicity and robustness of \textbf{DARTCache} is left for future
work.

\section{Implementation Details}
\label{app:implement}
\subsection{Baseline Configurations}
\label{app:baseline_configs}

\paragraph{Common adaptation and tuning protocol.}
We use the official implementations and released configurations when
available, and explicitly adapt methods that do not provide native support
for the evaluated inversion--denoising pipelines.
Unless otherwise stated, caching is applied independently to inversion and
denoising, with separate cache states reset at the stage boundary.
The host-specific editing procedure, guidance, controller operations, and
latent updates are otherwise left unchanged.

For adaptive baselines requiring hyperparameter selection, parameters are
selected exclusively on the same 70-case calibration split used by
DARTCache (split seed 0), without accessing the 630 evaluation cases.
Adaptive gating does not necessarily yield exactly $B=20$ fresh model
evaluations on every example; such methods are therefore evaluated at
comparable rather than strictly identical computation levels.

\textbf{FORA}~\cite{selvaraju2024fora} is a training-free caching method for diffusion transformers that exploits temporal redundancy across adjacent denoising steps.
It caches and reuses intermediate outputs from the attention and MLP modules, allowing selected transformer computations to be skipped at subsequent timesteps without model retraining.
In our experiments, we follow the official implementation and apply FORA
independently to the inversion and denoising stages of both RF-Inversion and
OT-RF, with the cache state reset at the stage boundary.
We set the cache interval to $3$.

\textbf{ToCa}~\cite{zou2025toca} is a training-free acceleration method for
diffusion transformers that exploits token-wise temporal redundancy by
selectively recomputing important tokens while reusing cached features for
less sensitive ones.
We follow the official FLUX implementation with attention-based caching,
a fresh threshold of $4$, a fresh ratio of $0.1$, the ToCa ratio scheduler,
global forced refresh, and a soft fresh weight of $0.25$.
We apply ToCa independently to inversion and denoising in both RF-Inversion
and OT-RF, resetting the cache state at the stage boundary.

\textbf{DuCa}~\cite{zou2024duca} is a training-free diffusion transformer
acceleration method that employs dual feature caching to exploit temporal
redundancy while retaining important feature updates.
Following the official configuration, we use attention-based caching with
a fresh threshold of $3$, a fresh ratio of $0.05$, the ToCa ratio scheduler,
global forced refresh, and a soft fresh weight of $0.25$.
We apply DuCa independently to inversion and denoising in both RF-Inversion
and OT-RF, resetting the cache state at the stage boundary.

\textbf{TeaCache}~\cite{liu2025teacache} is a training-free caching
method that estimates model-output changes from timestep embeddings and
uses an accumulated relative-error criterion to determine whether a
Transformer evaluation can be reused.
We adopt the official TeaCache4FLUX gating rule and its released
$\texttt{rel\_l1\_thresh}=0.6$ setting.
Because the official FLUX implementation is designed for the denoising
trajectory rather than inversion-based editing, we extend the same
gating rule independently to inversion and denoising.
The two stages maintain separate cache states, which are reset at the
stage boundary, while the host-specific guidance, control, and latent
updates remain unchanged.

\textbf{SenCache}~\cite{haghighi2026sencache}.
We apply its sensitivity-aware gating independently to inversion and
denoising, with separate cache states reset at the stage boundary.
At step $k$, the reuse score is $E_k=
\widehat J_{z,a}\|z_k-z_a\|_2+
\widehat J_{t,a}|t_k-t_a|$, where $a$ is the most recent full-computation position and
$\widehat J_{z,a},\widehat J_{t,a}$ are stage- and position-specific
finite-difference sensitivity estimates.
We use absolute tensor-scale errors without feature-norm normalization and
set \texttt{max\_skips}=3.
For RF-Inversion, we use
$(\tau_{\mathrm{start}},\tau_{\mathrm{main}})=(130,220)$;
for OT-RF, we use $(157.5,262.5)$.
The start threshold is used at inversion indices $0$--$4$ and denoising
indices $0$--$5$, after which the main threshold is applied.
Reuse is allowed when $E_k<\tau_k$ subject to the original SenCache
constraints.

\textbf{SeaCache}~\cite{chung2026seacache}.
We adopt the official SeaCache FLUX gating mechanism, which uses the
SEA-filtered modulated input and accumulated relative-$L_1$ change to
determine whether the Transformer blocks should be recomputed or the
cached residual reused.
We apply the same gating rule independently to inversion and denoising,
with separate cache states reset at the stage boundary.
Host-specific thresholds are selected from a sweep on the 70-case
calibration split to target an end-to-end speedup comparable to DARTCache,
without using evaluation-set fidelity.
This yields $\delta=0.40$ for RF-Inversion and $\delta=0.50$ for OT-RF;
the selected configurations are then frozen for evaluation.

\textbf{EEdit}~\cite{yan2025eedit} combines Spatial Locality Caching
(SLoC), Token Index Preprocessing (TIP), and Inversion Step Skipping (ISS).
For RF-Inversion, we use the official prompt-guided configuration:
\texttt{cascade\_num}=3, \texttt{fresh\_ratio}=0.1,
\texttt{fresh\_threshold}=3, \texttt{soft\_fresh\_weight}=0.25,
\texttt{tailing\_step}=1, \texttt{inv\_skip}=3,
$\eta=\gamma=0.7$, \texttt{stop\_timestep}=6,
\texttt{mask\_timestep}=18, and
\texttt{cache\_type}=\texttt{ours\_predefine}.
For OT-RF, we adapt ISS to inversion with interval $3$.
At skipped inversion steps, the previous velocity is reused while OT control
and latent updates continue.
During denoising, we retain the same SLoC+TIP configuration; all 28 steps
invoke the Transformer, with 10 full evaluations and 18 feature/token-level
partial refreshes.
The original OT control windows are preserved.

\subsection{Calibration Details}

\paragraph{Calibration protocol.}
For the main fidelity evaluation, PIE-Bench is split into 70 calibration
and 630 evaluation cases using seed 0.
RF-Inversion and OT-RF are calibrated independently on the same split,
with schedules frozen before evaluation.
All results reported in Tables \ref{tab:main_results} and \ref{tab:editing_quality_efficiency} are computed on the disjoint 630-case evaluation split. The calibration-profile sensitivity experiment in Table \ref{tab:calibration_robustness} is a separate analysis: it constructs profiles using 35, 70, 175, 350, and 700 examples and evaluates the resulting schedules on all 700 PIE-Bench examples. Because calibration and evaluation may overlap in that analysis, Table \ref{tab:calibration_robustness} is intended to measure profile sensitivity rather than held-out generalization.

\paragraph{Calibration of stage-wise variation profiles.}
For each calibration sample, we run full, non-cached inference and record
the effective model prediction that drives the update at every inversion and
denoising step.
For sample $j$ and stage $s$, we compute the adjacent-step variation as $q_{j,s}(i)
=
\left\|
p^s_{j,i}-p^s_{j,i-1}
\right\|_1$
.
We then average these traces timestep-wise across the calibration set to
obtain the dataset-level stage profile $r_s(i)$.
Calibration is performed separately for each host pipeline so that the
profiles reflect its native inversion and denoising dynamics.

\paragraph{Calibration of stage allocation and refresh schedules.}
Given a global fresh-evaluation budget $B$, we construct candidate inversion
and denoising refresh schedules from equal-mass quantiles of their cumulative
variation profiles.
For every feasible allocation satisfying $b_I+b_D=B$, we construct the two
stage schedules and evaluate the TVE objective defined in
Sec.~\ref{sec:method}.
The allocation with the minimum TVE is selected, and the resulting schedules
are fixed before evaluation.
At the default $B=20$, RF-Inversion selects
$(b_I,b_D)=(6,14)$ on PIE-Bench.
OT-RF is calibrated independently under the same procedure.

\paragraph{Boundary anchor retention.}
To ensure sufficient refresh coverage near the inversion--denoising
transition, we retain
additional refresh positions (inversion indices 24, 25 and denoising
indices 1, 2 for RF-Inversion), identified from the calibration
profiles and counted within the respective stage budgets.

\paragraph{Offline calibration cost and inference-time overhead.}
Calibration is performed entirely offline and requires only full,
non-cached trajectories from the 70 calibration samples.
Profile aggregation, quantile schedule construction, and stage-allocation
search take only milliseconds.
Once the profiles have been collected, changing the global budget $B$ does
not require rerunning the diffusion model; new schedules are obtained
directly from the frozen profiles.
At inference time, \textbf{DARTCache} simply loads the precomputed schedules and
therefore introduces no additional model forward pass, learned predictor,
or online optimization.

\paragraph{Calibration reuse.}
The calibrated stage profiles and refresh schedules are shared by all
samples in the corresponding evaluation split.
Thus, calibration is performed once per host pipeline rather than per image,
and the same profiles can be reused to construct schedules for different
computation budgets.

\section{Theoretical Analysis of the TVE Objective}
\label{app:tve_theory}

This section analyzes TVE as a reference-trajectory surrogate.
For fixed calibration profiles and trajectory endpoints, the sum of
interval exposures is invariant to refresh placement.
In an unconstrained exposure relaxation, both minimax and quadratic
objectives favor equal exposure.
This yields a common interpretation of within-stage scheduling and
cross-stage allocation.
The analysis does not establish equivalence between these objectives
on the discrete schedule space or bound downstream editing error.

\subsection{A Minimax Principle for Temporal Variation Exposure}
\label{app:minimax_tve}

\paragraph{Exposure as a surrogate for reuse discrepancy.}
Recall that for calibration example $j$ and stage $s$, the local temporal
prediction variation is defined as
\begin{equation}
q_{j,s}(i)
=
\left\|
p^s_{j,i}-p^s_{j,i-1}
\right\|_1.
\label{eq:appendix_local_variation}
\end{equation}
Consider consecutive refresh locations $a<b$.
The cached prediction is reused only at steps $a<t<b$;
step $b$ is refreshed.
For any $a<t\le b$, prediction drift along the full-computation
reference trajectory satisfies
\begin{align}
\left\|
p^s_{j,t}-p^s_{j,a}
\right\|_1
&=
\left\|
\sum_{u=a+1}^{t}
\left(
p^s_{j,u}-p^s_{j,u-1}
\right)
\right\|_1
\nonumber\\
&\le
\sum_{u=a+1}^{t}
q_{j,s}(u)
\nonumber\\
&\le
\sum_{u=a+1}^{b}
q_{j,s}(u).
\label{eq:appendix_raw_exposure_bound}
\end{align}
We define the corresponding per-example interval exposure as
\begin{equation}
\bar E_j^s(a,b)
=
\sum_{u=a+1}^{b}
q_{j,s}(u).
\label{eq:appendix_raw_exposure}
\end{equation}
Eq.~\ref{eq:appendix_raw_exposure_bound} shows that the accumulated
temporal variation over a reuse interval upper-bounds the prediction drift
spanned by that interval along the reference full-computation trajectory.
Consequently, for a complete pair of stage schedules $(C_I,C_D)$,
\begin{equation}
\max_{s,\ell,t}
\left\|
p^s_{j,t}-p^s_{j,c_\ell^s}
\right\|_1
\le
\max_{s,\ell}
\bar E^s_{j,\ell}(C_s),
\label{eq:appendix_worst_reuse_bound}
\end{equation}
where $t$ ranges over the steps covered by the corresponding reuse interval.

This relation motivates controlling the largest exposure: if one reuse
interval spans substantially more temporal variation than the others, the
stale prediction associated with that interval must cover a more strongly
varying portion of the prediction trajectory.

\paragraph{Why exposure concentration matters.}
Let
\begin{equation}
n_s=b_s-1
\end{equation}
denote the number of reuse intervals in stage $s$. Since
$b_I+b_D=B$, the total number of reuse intervals across inversion and denoising
is
\begin{equation}
K
=
n_I+n_D
=
B-2.
\label{eq:appendix_total_intervals}
\end{equation}
We define the total temporal variation of stage $s$ as
\begin{equation}
V_s
=
\sum_{i=1}^{N_s-1}r_s(i),
\label{eq:appendix_stage_variation}
\end{equation}
and the total variation over both stages as
\begin{equation}
V
=
V_I+V_D.
\label{eq:appendix_total_variation}
\end{equation}
Because the reuse intervals form a partition of the two stage trajectories,
their exposures always satisfy
\begin{equation}
\sum_{s\in\{I,D\}}
\sum_{\ell=1}^{n_s}
E_\ell^s
=
V.
\label{eq:appendix_exposure_conservation}
\end{equation}

Therefore, under a fixed editing trajectory and a fixed global budget, the
total exposure mass $V$ is unavoidable and cannot be reduced by refresh
scheduling. In particular, a linear objective such as
$\sum_{s,\ell}E_\ell^s$ is constant for all feasible reuse plans.
What refresh planning can control is instead how this fixed temporal variation
is distributed across the $K$ reuse intervals. The optimization problem is
therefore fundamentally one of controlling exposure concentration.

\paragraph{A minimax interpretation of temporal variation exposure.}
A conservative way to control exposure concentration is to minimize the
largest interval exposure:
\begin{equation}
\min_{C_I,C_D}
\max_{s,\ell}
E_\ell^s(C_s).
\label{eq:appendix_minimax_objective}
\end{equation}
This objective directly targets the interval in which one stale prediction must
span the largest amount of temporal prediction variation, and serves as the
robust formulation underlying the TVE objective.

\paragraph{Continuous minimax optimum.}
Since the $K$ reuse intervals have a fixed total exposure $V$, the maximum
exposure cannot be smaller than their average:
\begin{equation}
\max_{s,\ell}E_\ell^s
\ge
\frac{1}{K}
\sum_{s,\ell}E_\ell^s
=
\frac{V}{K},
\label{eq:appendix_minimax_lower_bound}
\end{equation}
where equality holds if and only if
\begin{equation}
E_\ell^s
=
\frac{V}{K},
\qquad
\forall s,\ell.
\label{eq:appendix_global_equal_exposure}
\end{equation}
Therefore, the continuous minimax optimum corresponds to global equal
exposure across all reuse intervals. This condition provides the common
principle underlying both within-stage refresh scheduling and cross-stage
budget allocation, which we derive in the following sections.

\subsection{From Minimax Exposure to Quadratic TVE}
\label{app:minimax_to_quadratic}

The minimax formulation identifies global equal exposure as the ideal solution.
However, actual inversion and denoising trajectories consist of a finite set of
timesteps. Refresh locations must lie on this discrete grid, and exact global
equal exposure is therefore generally unattainable.

Let
\begin{equation}
\mu
=
\frac{V}{K}
\label{eq:appendix_mean_exposure}
\end{equation}
denote the continuous minimax exposure, and collect all interval exposures into
a vector
\begin{equation}
\mathbf E
=
(E_1,\ldots,E_K).
\end{equation}
The ideal minimax solution is
\begin{equation}
\mathbf E^\star
=
\mu\mathbf 1.
\end{equation}
A natural discrete counterpart is to select the feasible exposure
configuration closest to this continuous equal-exposure solution. Using the
squared Euclidean distance,
\begin{align}
\left\|
\mathbf E-\mathbf E^\star
\right\|_2^2
&=
\sum_{k=1}^{K}
(E_k-\mu)^2
\nonumber\\
&=
\sum_{k=1}^{K}E_k^2
-
2\mu\sum_{k=1}^{K}E_k
+
K\mu^2.
\end{align}
Since
\begin{equation}
\sum_{k=1}^{K}E_k=V,
\qquad
\mu=\frac{V}{K},
\end{equation}
we obtain
\begin{equation}
\left\|
\mathbf E-\mathbf E^\star
\right\|_2^2
=
\sum_{k=1}^{K}E_k^2
-
\frac{V^2}{K}.
\label{eq:appendix_quadratic_decomposition}
\end{equation}
The second term is constant for a fixed global budget. Therefore,
\begin{equation}
\arg\min_{\mathbf E}
\left\|
\mathbf E-\mathbf E^\star
\right\|_2^2
=
\arg\min_{\mathbf E}
\sum_{k=1}^{K}E_k^2.
\label{eq:appendix_quadratic_equivalence}
\end{equation}

This gives the quadratic TVE objective used by \textbf{DARTCache}:
\begin{equation}
\mathcal J(C_I,C_D)
=
\sum_{s\in\{I,D\}}
\sum_{\ell}
\left(E_\ell^s(C_s)\right)^2.
\label{eq:appendix_quadratic_objective}
\end{equation}

\paragraph{Quadratic TVE as exposure imbalance.}
Combining
Eq.~\ref{eq:appendix_quadratic_decomposition} and
Eq.\ref{eq:appendix_quadratic_objective}, we can rewrite the objective as
\begin{equation}
\mathcal J(C_I,C_D)
=
\frac{V^2}{K}
+
\left\|
\mathbf E-\frac{V}{K}\mathbf 1
\right\|_2^2
=
\frac{V^2}{K}
+
K\,\operatorname{Var}(\mathbf E).
\label{eq:appendix_quadratic_interpretation}
\end{equation}
Here the first term, $V^2/K$, is fixed for a given global budget, while the
second term measures the dispersion of interval exposures around the
equal-exposure solution. Therefore, minimizing quadratic TVE is equivalent to
minimizing the variance of interval exposure. The quadratic objective can thus
be interpreted as a concentration penalty that preserves the same continuous
equal-exposure optimum as minimax TVE while providing a finer ranking over
discrete schedules.

\paragraph{Relation to worst-case exposure.}
The quadratic formulation also continues to control the worst-exposed
interval. Since
\begin{equation}
\max_k(E_k-\mu)
\le
\left\|
\mathbf E-\mu\mathbf 1
\right\|_2,
\end{equation}
Eq.~\ref{eq:appendix_quadratic_interpretation} gives
\begin{equation}
\mathcal M(C_I,C_D)
-
\frac{V}{K}
\le
\sqrt{
\mathcal J(C_I,C_D)
-
\frac{V^2}{K}
}.
\label{eq:appendix_quadratic_controls_max}
\end{equation}
Therefore, reducing the excess quadratic TVE also limits how far the
worst-exposed reuse interval can deviate from the continuous minimax lower
bound.

\paragraph{Why not optimize the discrete maximum directly?}
The minimax objective remains valid on the discrete trajectory, but it provides
a relatively coarse ordering among candidate schedules because it depends only
on the largest interval exposure. For example,
$\mathbf E_A=(4,4,4,8)$ and $\mathbf E_B=(2,5,5,8)$ have the same
maximum exposure of $8$, although $\mathbf E_A$ is closer to the global
equal-exposure solution.

Quadratic TVE resolves this ambiguity by penalizing the deviation of all
interval exposures from equal exposure. Importantly, this does not change the
continuous optimum: both minimax exposure and quadratic TVE are minimized by
the same equal-exposure configuration. The quadratic form therefore provides
a finer criterion for ranking feasible schedules when exact equal exposure
cannot be realized on the discrete timestep grid.

More generally, any strictly convex symmetric penalty under a fixed exposure
sum favors equal exposure. We adopt the quadratic form because it admits the
exact decomposition in Eq.~\ref{eq:appendix_quadratic_interpretation},
provides a simple scalar objective over discrete schedules, and preserves the
same continuous optimum as the minimax exposure formulation.

\subsection{Exposure-Balanced Refresh Scheduling}
\label{app:theory_scheduling}

We first consider refresh placement within a single stage $s$ under a fixed
stage-wise budget $b_s$. Let $n_s=b_s-1$ denote the number of reuse
intervals. Since these intervals partition the entire stage trajectory, their
exposures satisfy
\begin{equation}
\sum_{\ell=1}^{n_s} E_\ell^s = V_s,
\label{eq:appendix_stage_exposure_sum}
\end{equation}
where $V_s=\sum_{i=1}^{N_s-1}r_s(i)$ is the total temporal variation of
the stage.

For a fixed $n_s$, the stage-wise quadratic TVE satisfies
\begin{equation}
\sum_{\ell=1}^{n_s}(E_\ell^s)^2
\ge
\frac{1}{n_s}
\left(
\sum_{\ell=1}^{n_s}E_\ell^s
\right)^2
=
\frac{V_s^2}{n_s},
\label{eq:appendix_stage_lower_bound1}
\end{equation}
where the inequality follows from Cauchy--Schwarz. Equality holds if and only
if all reuse intervals have identical exposure, giving
\begin{equation}
E_\ell^s
=
\frac{V_s}{n_s},
\qquad
\ell=1,\ldots,n_s.
\label{eq:appendix_stage_equal_exposure}
\end{equation}
Therefore, under a fixed stage budget, minimizing quadratic TVE reduces to
partitioning the trajectory into intervals with equal accumulated temporal
variation.

To realize this condition, define the normalized cumulative temporal variation
\begin{equation}
F_s(i)
=
\frac{\sum_{u=1}^{i}r_s(u)}
{\sum_{u=1}^{N_s-1}r_s(u)}
=
\frac{1}{V_s}\sum_{u=1}^{i}r_s(u).
\label{eq:appendix_normalized_cumulative}
\end{equation}
If each of the $n_s$ intervals carries exposure $V_s/n_s$, then the
$\ell$-th internal refresh boundary should accumulate exactly an
$\ell/n_s$ fraction of the total stage variation:
\begin{equation}
F_s(c_\ell^s)
=
\frac{\ell}{n_s},
\qquad
\ell=1,\ldots,n_s-1.
\end{equation}
This directly yields
\begin{equation}
c_\ell^s
=
F_s^{-1}
\left(
\frac{\ell}{n_s}
\right),
\qquad
\ell=1,\ldots,n_s-1.
\label{eq:appendix_quantile_boundary}
\end{equation}

Hence, the cumulative-variation quantile schedule used by
\textbf{DARTCache} follows directly from the equal-exposure optimum.
Because refresh locations are restricted to discrete timesteps, exact equal
exposure may not always be attainable; the quantile construction therefore
serves as the discrete realization of the continuous equal-exposure solution.

\subsection{Exposure-Aware Stage Budget Allocation}
\label{app:theory_allocation}

The same equal-exposure principle also determines how the global refresh budget
should be divided between inversion and denoising.

For stage $s$ with $n_s$ reuse intervals,
Eq.~\ref{eq:appendix_stage_lower_bound1} immediately gives
\begin{equation}
\mathcal J_s
\ge
\frac{V_s^2}{n_s},
\label{eq:appendix_stage_lower_bound}
\end{equation}
with equality when exposure is perfectly balanced within that stage.
Consequently, under ideal within-stage equalization, the global objective
reduces to
\begin{equation}
\mathcal J
=
\frac{V_I^2}{n_I}
+
\frac{V_D^2}{n_D},
\qquad
n_I+n_D=K.
\label{eq:appendix_allocation_relaxation}
\end{equation}

Applying the Cauchy--Schwarz inequality,
\begin{align}
(V_I+V_D)^2
&=
\left(
\frac{V_I}{\sqrt{n_I}}\sqrt{n_I}
+
\frac{V_D}{\sqrt{n_D}}\sqrt{n_D}
\right)^2
\nonumber\\
&\le
(n_I+n_D)
\left(
\frac{V_I^2}{n_I}
+
\frac{V_D^2}{n_D}
\right).
\end{align}
Since $n_I+n_D=K$,
\begin{equation}
\frac{V_I^2}{n_I}
+
\frac{V_D^2}{n_D}
\ge
\frac{(V_I+V_D)^2}{K}
=
\frac{V^2}{K}.
\label{eq:appendix_cross_stage_bound}
\end{equation}
Equality holds when
\begin{equation}
\frac{V_I}{n_I}
=
\frac{V_D}{n_D}.
\label{eq:appendix_cross_stage_equal_exposure}
\end{equation}
Therefore,
\begin{equation}
\frac{n_I}{n_D}
=
\frac{V_I}{V_D},
\end{equation}
and equivalently
\begin{equation}
n_s^\star
=
K
\frac{V_s}{V_I+V_D}.
\label{eq:appendix_continuous_allocation}
\end{equation}
Recalling that $n_s=b_s-1$, we obtain
\begin{equation}
b_s^\star-1
\propto
V_s.
\label{eq:appendix_budget_proportionality}
\end{equation}

This result has a direct interpretation: a stage with larger total temporal
variation should receive more refresh intervals, so that the average temporal
variation carried by each reuse interval remains balanced across inversion and
denoising.

\paragraph{A unified lower bound.}
Combining the within-stage and cross-stage inequalities gives
\begin{equation}
\boxed{
\mathcal J
\ge
\frac{V_I^2}{n_I}
+
\frac{V_D^2}{n_D}
\ge
\frac{(V_I+V_D)^2}{K}.
}
\label{eq:appendix_unified_bound}
\end{equation}
The two equality conditions correspond exactly to the two planning decisions
of \textbf{DARTCache}.

The first inequality becomes tight when
\begin{equation}
E_1^s
=
\cdots
=
E_{n_s}^s
=
\frac{V_s}{n_s},
\end{equation}
which corresponds to exposure-balanced refresh scheduling \emph{within} each
stage.

The second inequality becomes tight when
\begin{equation}
\frac{V_I}{n_I}
=
\frac{V_D}{n_D},
\end{equation}
which corresponds to exposure-balanced computation allocation \emph{across}
the two stages.

Hence, refresh scheduling and stage budget allocation are not two independent
heuristics. They are the two equality conditions required to attain the same
global equal-exposure lower bound.

\paragraph{Discrete stage allocation.}
The continuous solution in
Eq.~\ref{eq:appendix_continuous_allocation} need not correspond to valid
integer budgets, and exact equal exposure may not be attainable on the
discrete timestep grid. \textbf{DARTCache} therefore does not directly round
the continuous solution. Instead, for every feasible integer split
$(b_I,b_D)$ satisfying
\begin{equation}
b_I+b_D=B,
\end{equation}
it first constructs the corresponding exposure-balanced quantile schedules
$C_I(b_I)$ and $C_D(b_D)$ and then evaluates their actual discrete quadratic
TVE:
\begin{equation}
(b_I^\star,b_D^\star)
=
\arg\min_{b_I+b_D=B}
\mathcal J
\left(
C_I(b_I),C_D(b_D)
\right).
\label{eq:appendix_discrete_allocation}
\end{equation}
The selected stage split is therefore the exact optimum over all feasible
integer allocations within the structured family of exposure-balanced
quantile schedules considered by \textbf{DARTCache}. 

\section{Additional Experimental Analysis}
\label{app:additional_analysis}

\subsection{Cross-Stage Scale Ablation}
\label{app:cross_stage_scale}

\textbf{DARTCache} preserves the native magnitude of temporal variation
when allocating the global refresh budget across inversion and denoising.
To examine whether this cross-stage scale is informative, we compare
Equal Allocation, Stage-Normalized TVE, and the default Native-scale TVE
under $B\in\{12,20,28,36\}$ on both RF-Inversion and OT-RF.

Stage-Normalized TVE removes the relative scale between the two stages by
minimizing
\[
\frac{\mathcal{J}_I}{V_I^2}
+
\frac{\mathcal{J}_D}{V_D^2},
\]
whereas Native-scale TVE directly minimizes
$\mathcal{J}_I+\mathcal{J}_D$.
For any fixed stage budget, all variants use exactly the same
quantile-based refresh schedule; hence, the comparison changes only the
cross-stage allocation criterion.
Schedules are selected using the 70-case calibration split and frozen
before evaluation on the remaining 630 cases.
For RF-Inversion, the calibrated denoising trajectory has approximately
$3.99\times$ larger total variation than inversion
($V_D=5.335$ versus $V_I=1.337$); OT-RF is calibrated independently
using its own native stage-wise variation magnitudes.

\begin{table*}[t]
    \centering

    \caption{
    \textbf{Cross-stage scale ablation on RF-Inversion and OT-RF.}
    Native-scale TVE achieves the lowest LPIPS$_{\rm All}$ across all tested budgets.
    }
    \label{tab:cross_stage_scale}

    \vspace{1mm}

    % ================= Left: RF-Inversion =================
    \begin{minipage}[t]{0.49\textwidth}
        \vspace{0pt}
        \centering

        \textbf{(a) RF-Inversion}

        \vspace{1mm}

        \resizebox{\linewidth}{!}{
        \begin{tabular}{@{}clccccc@{}}
        \toprule
        $B$ & Variant & $b_I/b_D$
        & PSNR$_{\rm All}\uparrow$
        & LPIPS$_{\rm All}\downarrow$
        & PSNR$_M\uparrow$
        & LPIPS$_M\downarrow$ \\
        \midrule

        12 & Equal Allocation
        & 6/6 & 20.6133 & 0.3294 & 17.8809 & 0.2058 \\
        12 & Stage-Normalized TVE
        & 6/6 & 20.6133 & 0.3294 & 17.8809 & 0.2058 \\
        12 & \textbf{Native-scale TVE}
        & \textbf{3/9}
        & \textbf{22.6713} & \textbf{0.2422}
        & \textbf{20.0566} & \textbf{0.1549} \\

        \midrule
        20 & Equal Allocation
        & 10/10 & 25.5217 & 0.1416 & 22.6298 & 0.0957 \\
        20 & Stage-Normalized TVE
        & 10/10 & 25.5217 & 0.1416 & 22.6298 & 0.0957 \\
        20 & \textbf{Native-scale TVE}
        & \textbf{6/14}
        & \textbf{26.8982} & \textbf{0.1071}
        & \textbf{24.0576} & \textbf{0.0777} \\

        \midrule
        28 & Equal Allocation
        & 14/14 & 28.0032 & 0.0877 & 25.4267 & 0.0593 \\
        28 & Stage-Normalized TVE
        & 14/14 & 28.0032 & 0.0877 & 25.4267 & 0.0593 \\
        28 & \textbf{Native-scale TVE}
        & \textbf{8/20}
        & \textbf{30.2869} & \textbf{0.0603}
        & \textbf{27.8462} & \textbf{0.0403} \\

        \midrule
        36 & Equal Allocation
        & 18/18 & 30.5434 & 0.0553 & 28.6747 & \textbf{0.0351} \\
        36 & Stage-Normalized TVE
        & 19/17 & 30.4463 & 0.0548 & 27.9501 & 0.0374 \\
        36 & \textbf{Native-scale TVE}
        & \textbf{12/24}
        & \textbf{32.5377} & \textbf{0.0468}
        & \textbf{29.8159} & 0.0393 \\

        \bottomrule
        \end{tabular}
        }
    \end{minipage}
    \hfill
    % ================= Right: OT-RF =================
    \begin{minipage}[t]{0.49\textwidth}
        \vspace{0pt}
        \centering

        \textbf{(b) OT-RF}

        \vspace{1mm}

        \resizebox{\linewidth}{!}{
        \begin{tabular}{@{}clccccc@{}}
        \toprule
        $B$ & Variant & $b_I/b_D$
        & PSNR$_{\rm All}\uparrow$
        & LPIPS$_{\rm All}\downarrow$
        & PSNR$_M\uparrow$
        & LPIPS$_M\downarrow$ \\
        \midrule

        12 & Equal Allocation
        & 6/6 & 17.0580 & 0.3805 & 16.2478 & 0.2038 \\
        12 & Stage-Normalized TVE
        & 6/6 & 17.0580 & 0.3805 & 16.2478 & 0.2038 \\
        12 & \textbf{Native-scale TVE}
        & \textbf{4/8}
        & \textbf{22.5477} & \textbf{0.2110}
        & \textbf{21.4540} & \textbf{0.1098} \\

        \midrule
        20 & Equal Allocation
        & 10/10 & 23.4609 & 0.1484 & 22.4227 & 0.0768 \\
        20 & Stage-Normalized TVE
        & 10/10 & 23.4609 & 0.1484 & 22.4227 & 0.0768 \\
        20 & \textbf{Native-scale TVE}
        & \textbf{9/11}
        & \textbf{24.6725} & \textbf{0.1374}
        & \textbf{23.7038} & \textbf{0.0706} \\

        \midrule
        28 & Equal Allocation
        & 14/14 & 24.5543 & 0.1172 & 23.6552 & 0.0602 \\
        28 & Stage-Normalized TVE
        & 13/15 & 24.8935 & 0.1127 & 23.9976 & 0.0581 \\
        28 & \textbf{Native-scale TVE}
        & \textbf{12/16}
        & \textbf{25.9119} & \textbf{0.1089}
        & \textbf{25.0925} & \textbf{0.0558} \\

        \midrule
        36 & Equal Allocation
        & 18/18 & 25.6789 & 0.0976 & 24.8644 & 0.0504 \\
        36 & Stage-Normalized TVE
        & 17/19 & 25.7507 & 0.0958 & 24.9700 & 0.0493 \\
        36 & \textbf{Native-scale TVE}
        & \textbf{16/20}
        & \textbf{26.8415} & \textbf{0.0925}
        & \textbf{26.1110} & \textbf{0.0475} \\

        \bottomrule
        \end{tabular}
        }
    \end{minipage}

\end{table*}
\begin{figure}[!t]
    \centering

    \includegraphics[
        width=0.9\linewidth
    ]{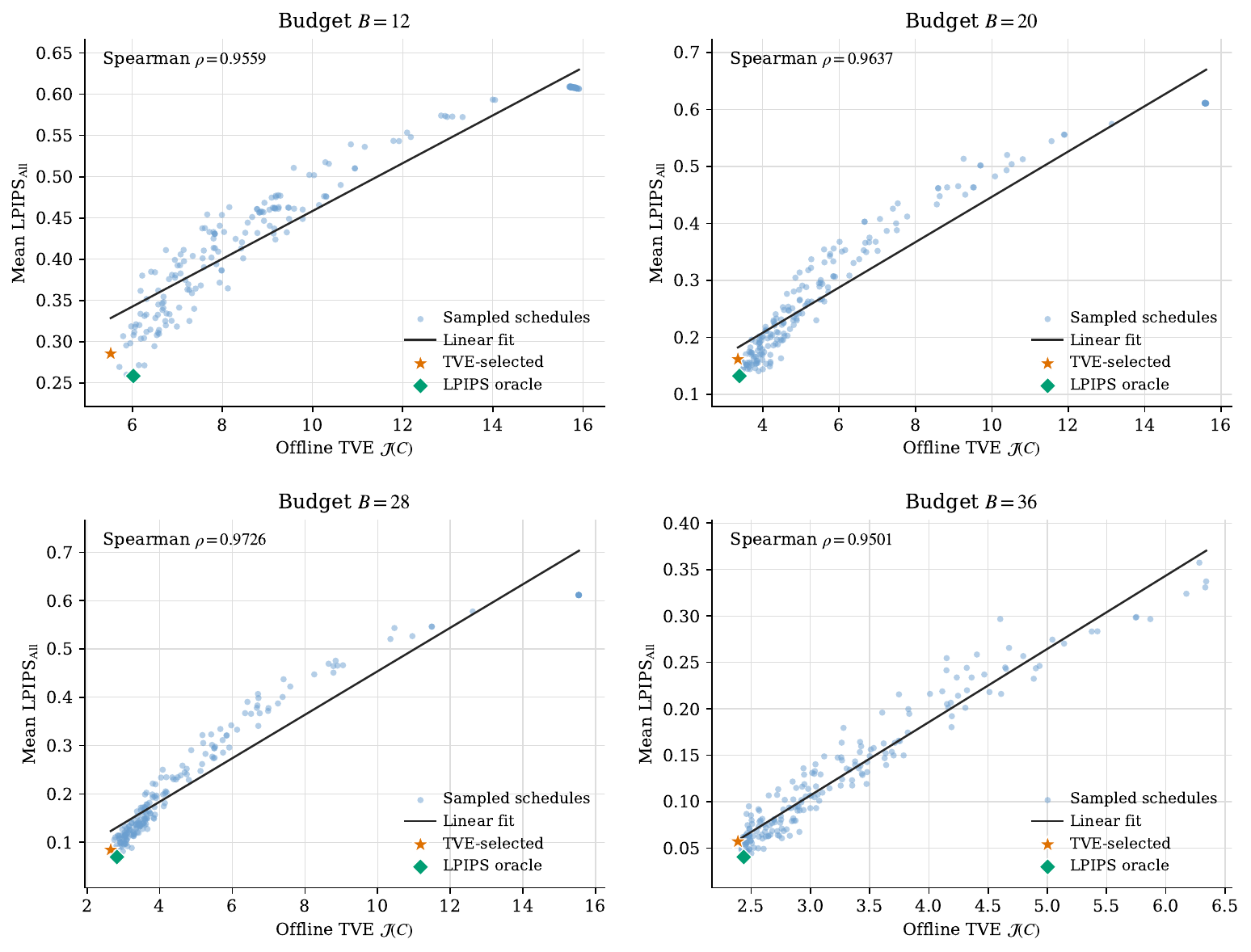}

    \caption{
    \textbf{TVE objective validation across budgets.}
    Each point represents a sampled refresh schedule, with empirical
    LPIPS degradation averaged over 50 prompts.
    TVE maintains a strong monotonic correlation with fidelity degradation
    across different computation budgets.
    }

    \label{fig:objective_validation}

\end{figure}

Table~\ref{tab:cross_stage_scale} shows that preserving the native
cross-stage scale consistently favors more computation for denoising.
For RF-Inversion, Native-scale TVE selects inversion--denoising splits
of $3/9$, $6/14$, $8/20$, and $12/24$ as the global budget increases.
For OT-RF, the corresponding splits are $4/8$, $9/11$, $12/16$, and
$16/20$.
In contrast, Equal Allocation fixes balanced splits, while
Stage-Normalized TVE remains substantially closer to equal allocation.

This allocation difference translates into improved fidelity on both
hosts.
On RF-Inversion, Native-scale TVE achieves the lowest
LPIPS$_{\rm All}$ at all four budgets, reducing it by approximately
$14.6\%$--$31.2\%$ relative to Stage-Normalized TVE.
It also achieves the highest PSNR$_{\rm All}$ and PSNR$_M$ throughout.
At $B=36$, it exhibits a small masked-LPIPS trade-off
($0.0393$ versus $0.0374$ for Stage-Normalized TVE), while retaining
the best whole-image fidelity.

The same trend holds on OT-RF.
Native-scale TVE achieves the lowest LPIPS$_{\rm All}$ and LPIPS$_M$
and the highest PSNR$_{\rm All}$ and PSNR$_M$ at every tested budget.
The improvement is especially pronounced at $B=12$, where preserving
the native scale changes the allocation from $6/6$ to $4/8$ and reduces
LPIPS$_{\rm All}$ from $0.3805$ to $0.2110$.

Overall, the consistent gains across two independently calibrated hosts
indicate that the relative magnitude of temporal variation across stages
contains useful information for inversion--denoising budget allocation,
rather than being an RF-Inversion-specific artifact.
\subsection{Objective and Solver Validation}
\label{app:objective_solver}

\paragraph{Alternative objective comparison.}
To validate the design of the proposed TVE objective, we compare it with
three alternative offline objectives for evaluating candidate refresh
schedules: Endpoint, Integrated, and Lexi-Minimax.
All objectives are computed from the same frozen calibration trajectories and
are used to rank the same set of candidate schedules. For validating the refresh scheduling objective,
we fix B=20 and the inversion-denoising split to 10/10.
Only refresh locations within each stage are randomly sampled.

For a candidate schedule $C$ with reuse intervals
$\{(a_l,b_l)\}_{l=1}^{L}$, let $E_l$ denote the TVE exposure of the
$l$-th interval. We compare the following objectives:

The \emph{Endpoint} objective focuses on the accumulated prediction
discrepancy at the interval boundary:
\[
J_{\mathrm{end}}(C)
=
\sum_{l=1}^{L}
\left\|
p_{b_l}-p_{a_l}
\right\|_1 .
\]

The \emph{Integrated} objective considers the temporal evolution within each
reuse interval by aggregating intermediate discrepancies:
\[
J_{\mathrm{int}}(C)
=
\sum_{l=1}^{L}
\sum_{t=a_l+1}^{b_l}
\left\|
p_t-p_{a_l}
\right\|_1 .
\]

The \emph{Lexi-Minimax} criterion ranks schedules by their
descending-sorted exposure vectors, preferring the
lexicographically smaller vector:
\[
\mathbf J_{\mathrm{lexi}}(C)
=
\operatorname{sort}_{\downarrow}(E_1,\ldots,E_L).
\]

In contrast, the proposed \emph{Quadratic TVE} objective minimizes the sum of
squared interval exposures:
\[
J_{\mathrm{TVE}}(C)
=
\sum_{l=1}^{L}E_l^2,
\]
which encourages globally balanced exposure across all reuse intervals.

We evaluate these objectives by comparing their rankings against empirical
fidelity degradation measured by LPIPS. Detailed results are reported in
Table~\ref{tab:objective_ablation}.
\begin{table*}[t]
\centering
\caption{\textbf{Comparison of alternative offline objectives across hosts and
computation budgets.}
Each entry reports Spearman correlation $\rho$ with empirical fidelity
degradation or Top-1 LPIPS regret $\Delta_{\mathrm{Top1}}$.
All objectives share the same candidate schedule pool and calibration
profiles for each host.}
\label{tab:objective_ablation}

\vspace{-0.3em}
\scriptsize
\setlength{\tabcolsep}{3.5pt}
\renewcommand{\arraystretch}{1.05}

\begin{tabular}{lcccc@{\hspace{1.2em}}lcccc}
\toprule

\multicolumn{5}{c}{\textbf{RF-Inversion}}
&
\multicolumn{5}{c}{\textbf{OT-RF}}
\\
\cmidrule(lr){1-5}
\cmidrule(lr){6-10}

Objective
& $B=12$ & $B=20$ & $B=28$ & $B=36$
&
Objective
& $B=12$ & $B=20$ & $B=28$ & $B=36$
\\
\midrule

\multicolumn{10}{c}{\textbf{(a) Spearman correlation $\rho$ $\uparrow$}}
\\
\midrule

Endpoint
&0.1336&0.6433&0.7945&0.8399
&
Endpoint
&-0.0417&0.3234&0.5785&0.6621
\\

Integrated
&0.8738&0.7695&0.8381&0.8978
&
Integrated
&0.7128&0.6122&0.7471&0.8149
\\

Lexi-Minimax
&0.9326&0.9316&0.9383&0.9247
&
Lexi-Minimax
&0.8425&0.8148&0.8592&0.8994
\\

\textbf{Quadratic TVE}
&\textbf{0.9559}&\textbf{0.9637}
&\textbf{0.9726}&\textbf{0.9501}
&
\textbf{Quadratic TVE}
&\textbf{0.9262}&\textbf{0.9400}
&\textbf{0.9454}&\textbf{0.9793}
\\

\midrule
\multicolumn{10}{c}{\textbf{(b) Top-1 LPIPS regret $\Delta_{\mathrm{Top1}}$ $\downarrow$}}
\\
\midrule

Endpoint
&0.1882&0.0501&0.0147&0.0227
&
Endpoint
&0.3058&0.1258&0.0745&0.0400
\\

Integrated
&0.0397&0.0194&0.0147&0.0183
&
Integrated
&0.1057&0.0812&0.0186&0.0586
\\

Lexi-Minimax
&\textbf{0.0271}&0.0294
&0.0147&\textbf{0.0166}
&
Lexi-Minimax
&\textbf{0.0547}&0.0789
&\textbf{0.0113}&\textbf{0.0443}
\\

\textbf{Quadratic TVE}
&\textbf{0.0271}&\textbf{0.0116}
&\textbf{0.0147}&\textbf{0.0166}
&
\textbf{Quadratic TVE}
&\textbf{0.0547}&\textbf{0.0758}
&\textbf{0.0113}&\textbf{0.0443}
\\

\bottomrule
\end{tabular}

\vspace{-0.5em}
\end{table*}

As shown in Table~\ref{tab:objective_ablation}, Quadratic TVE consistently
achieves the highest Spearman correlation across both RF-Inversion and OT-RF
over all tested computation budgets. 
For RF-Inversion, the correlation remains above $0.95$ for all budgets,
while for OT-RF it ranges from $0.9262$ to $0.9793$.
In contrast, endpoint-based objectives show substantially weaker ranking
ability, especially under aggressive compression budgets, while Integrated
and Lexi-Minimax provide stronger but less consistent correlations.

Top-$k$ regret is the minimum empirical LPIPS among the
objective-ranked top-$k$ candidates minus the minimum LPIPS
over the full candidate pool.
Quadratic TVE attains the lowest reported Top-1 regret,
including ties, across the tested settings.
Top-$k$ regret measures shortlist quality using observed outcomes;
it does not imply that the objective alone identifies the
best candidate within that shortlist.

Overall, the results across two inversion trajectories and multiple budgets
demonstrate that temporal variation exposure provides a reliable surrogate
objective for refresh schedule evaluation.

\paragraph{Controlled profile-signal ablation.}
To isolate the information provided by the scheduling signal, we compare
alternative placement profiles at $B=20$, while fixing the
inversion--denoising split to $(6,14)$ for RF-Inversion and $(9,11)$ for
OT-RF. Within each host, all variants use the same cache target, inference procedure, and cumulative-quantile
schedule constructor.
The stage allocation is not re-optimized for individual profiles.

We compare five scheduling signals:
\[
\begin{aligned}
w_s^{\mathrm{Uniform}}(i)&=1, \qquad
w_s^{\mathrm{Time}}(i)=|\tau_s(i)-\tau_s(i-1)|,\\
w_I^{\mathrm{Asym}}(i)&=2u_I(i), \qquad
w_D^{\mathrm{Asym}}(i)=2(1-u_D(i)),\\
w_s^{\mathrm{Shuffle},m}(i)&=r_s(\pi_s^{(m)}(i)), \qquad
w_s^{\mathrm{True}}(i)=r_s(i),
\end{aligned}
\]
where $u_s(i)=(i-\frac12)/(N_s-1)$, $\tau_s(i)$ is the normalized native scheduler timestep at execution position \(i\).
Uniform, Time, and Asymmetric use no prediction-derived variation.
For Shuffle, we independently permute the frozen calibrated variation
within each stage using five fixed seeds, preserving its value
distribution and total variation while destroying temporal alignment.
All profiles are converted to refresh schedules using the same
constructor and constraints.

\begin{table}[t]
\centering
\caption{\textbf{Controlled profile-signal ablation at $B=20$.}
All variants use fixed stage allocations and identical scheduling constraints.}
\label{tab:profile_signal_ablation}
\resizebox{\linewidth}{!}{
\begin{tabular}{lcccc}
\toprule
Profile
& PSNR$_{\rm All}$ $\uparrow$
& LPIPS$_{\rm All}$ $\downarrow$
& PSNR$_{\rm M}$ $\uparrow$
& LPIPS$_{\rm M}$ $\downarrow$ \\
\midrule

\multicolumn{5}{c}{\textbf{RF-Inversion}, $b_I/b_D=6/14$} \\
\midrule
Uniform
& 23.8509
& 0.1673
& 19.8996
& 0.1427 \\

Time
& 22.2416
& 0.1959
& 18.0098
& 0.1692 \\

Asymmetric prior
& 22.0614
& 0.2474
& 19.7034
& 0.1589 \\

Shuffle
& $23.4400 \pm 0.4187$
& $0.1796 \pm 0.0088$
& $19.8011 \pm 0.5087$
& $0.1461 \pm 0.0057$ \\

\textbf{True variation}
& \textbf{26.8982} & \textbf{0.1071}
        & \textbf{24.0576} & \textbf{0.0777} \\

\midrule
\multicolumn{5}{c}{\textbf{OT-RF}, $b_I/b_D=9/11$} \\
\midrule
Uniform
& 17.5130
& 0.4021
& 16.5013
& 0.2099 \\

Time
& 17.7913
& 0.3866
& 16.7516
& 0.2022 \\

Asymmetric prior
& 21.0006
& 0.2594
& 19.9221
& 0.1356 \\

Shuffle
& $18.5645 \pm 2.0345$
& $0.3547 \pm 0.1120$
& $17.5372 \pm 1.9895$
& $0.1853 \pm 0.0585$ \\

\textbf{True variation}
& \textbf{24.6725}
& \textbf{0.1374}
& \textbf{23.7038}
& \textbf{0.0706} \\

\bottomrule
\end{tabular}
}
\end{table}
As shown in Table~\ref{tab:profile_signal_ablation}, True variation
achieves the lowest whole-image and edited-region LPIPS on both hosts.
Compared with the strongest tested deterministic alternative,
LPIPS$_{\rm All}$ decreases from $0.1673$ to $0.1071$ on RF-Inversion
and from $0.2594$ to $0.1374$ on OT-RF.
True variation also outperforms all five shuffled profiles.
These results indicate that the gain is not explained by generic
non-uniform scheduling alone: the temporal alignment of prediction
variation provides useful information for refresh placement when
allocation and cache execution are held fixed.
\paragraph{TVE fidelity correlation across budgets.}
We first examine whether the relationship between TVE and empirical fidelity
degradation is specific to the default operating point.
For each global budget $B\in\{12,20,28,36\}$, we randomly sample 200 valid
joint refresh schedules and evaluate each schedule on the same 50 held-out
prompts, resulting in 40,000 schedule--prompt measurements in total.
For every schedule, TVE is computed solely from the frozen calibration
profiles, while empirical degradation is measured by
LPIPS$_{\mathrm{All}}$ against Full inference.

As shown in Fig.~\ref{fig:objective_validation}, TVE maintains a strong
monotonic relationship with empirical fidelity degradation across all tested
budgets.
The Spearman correlations are $0.9559$, $0.9637$, $0.9726$, and $0.9501$
for $B=12,20,28,36$, respectively, all exceeding $0.95$.
This indicates that the ranking ability of TVE remains stable across
substantially different compression levels.
Although TVE is not optimized to exactly predict downstream perceptual error,
its consistent ranking behavior across budgets supports its use as a reliable
surrogate objective for refresh schedule selection.

\paragraph{Single-stage applicability of TVE scheduling.}
Although \textbf{DARTCache} is designed for dual-stage inversion-based editing,
the proposed TVE principle only relies on temporal prediction variation and
does not require stage coupling.
To evaluate whether TVE can serve as a general refresh scheduling criterion,
we apply TVE as a standalone scheduling strategy to single-stage FLUX.1-dev
denoising and compare it with representative cache baselines, including
Uniform, TeaCache, SeaCache, and SenCache.
All methods are evaluated under matched computation budgets using the same
FLUX model and PartiPrompts benchmark.

\begin{table}[t]
\centering

% ===================== Left table =====================
\begin{minipage}[t]{0.52\linewidth}
\vspace{0pt}
\centering

\captionof{table}{
\textbf{Single-stage applicability of TVE scheduling on FLUX.1-dev.}
Comparison with representative caching baselines under matched computation
budgets.
}
\label{tab:tve_single_stage}

\vspace{0.3em}

\scriptsize
\setlength{\tabcolsep}{3.5pt}
\renewcommand{\arraystretch}{1.05}

\begin{tabular}{lcccc}
\toprule
Method
& PSNR $\uparrow$
& LPIPS $\downarrow$
& Latency (s) $\downarrow$
& Speedup $\uparrow$
\\
\midrule

Full
& $\infty$
& 0
& 6.598
& 1.00$\times$
\\

Uniform
& 17.574
& 0.33787
& 2.885
& 2.29$\times$
\\

TeaCache
& 19.441
& 0.28009
& 2.890
& 2.28$\times$
\\

SeaCache
& 25.490
& 0.14132
& 2.919
& 2.26$\times$
\\

SenCache
& 26.286
& 0.13811
& 2.860
& 2.31$\times$
\\

\textbf{TVE}
& \textbf{26.846}
& \textbf{0.12558}
& 2.885
& 2.29$\times$
\\

\bottomrule
\end{tabular}

\end{minipage}
\hfill
% ===================== Right table =====================
\begin{minipage}[t]{0.46\linewidth}
\vspace{0pt}
\centering

\captionof{table}{
\textbf{Quantile solver validation.}
Comparison of quantile scheduling and discrete
dynamic programming optimization under different computation budgets.
}
\label{tab:solver_validation}

\vspace{0.3em}

\scriptsize
\setlength{\tabcolsep}{4.5pt}
\renewcommand{\arraystretch}{1.4}

\begin{tabular*}{\linewidth}{@{\extracolsep{\fill}}ccccc}
\toprule
$B$
& TVE Gap
& Uniform
& Quantile
& Exact DP
\\
\midrule

12
& 2.29\%
& 0.51598
& \textbf{0.34434}
& 0.34659
\\

20
& 1.25\%
& 0.28370
& \textbf{0.14544}
& 0.15082
\\

28
& 1.83\%
& 0.16704
& 0.08796
& \textbf{0.08633}
\\

36
& 2.56\%
& 0.09603
& \textbf{0.05577}
& 0.06388
\\

\bottomrule
\end{tabular*}

\end{minipage}

\end{table}

As shown in Table~\ref{tab:tve_single_stage}, TVE substantially improves
fidelity over conventional cache scheduling strategies under comparable
computation budgets.
At 12 refresh calls out of 28 denoising steps, TVE achieves
higher PSNR and lower LPIPS than Uniform, TeaCache, SeaCache, and
SenCache, while maintaining similar inference acceleration.
These results indicate that temporal variation exposure provides a more
effective criterion for determining refresh locations than uniform or
threshold-based reuse strategies.

\paragraph{Quantile scheduling versus exact TVE optimization.}
We next test whether the cumulative-variation quantile construction used by
DARTCache is a sufficiently accurate approximation to exact discrete
optimization of the quadratic TVE objective.
For each budget $B\in\{12,20,28,36\}$, we fix the stage budgets to
$b_I=b_D=B/2$ and compare three within-stage scheduling strategies:
uniform placement, the proposed quantile construction, and exact dynamic
programming (DP).
All three solvers are evaluated on
the same 50 prompts.
The DP solver exactly minimizes the discrete TVE objective under these
constraints and therefore serves as a surrogate-objective oracle.

As summarized in Table~\ref{tab:solver_validation}, Quantile closely
approximates the exact discrete optimum: its TVE objective is only
$1.25\%$--$2.56\%$ higher than DP across the four budgets.
This small surrogate gap is also reflected in empirical fidelity.
Quantile achieves lower LPIPS$_{\mathrm{All}}$ than DP at
$B=12,20,36$, while DP is only $0.0016$ better at $B=28$.
Both TVE-based solvers substantially outperform uniform scheduling at every
budget.
Since DP optimizes TVE rather than LPIPS directly, exact optimality in the
surrogate objective does not imply exact optimality in downstream image
fidelity.

Quantile construction requires only $0.031$--$0.048$ ms of offline planning,
compared with $0.524$--$1.155$ ms for DP.
Both costs are negligible relative to image generation; therefore, the main
advantage of Quantile is not runtime, but its simple and interpretable
construction while retaining nearly the same surrogate and empirical
performance as exact TVE optimization.
Together, these results validate both components of the planning procedure:
TVE provides a stable surrogate for ranking refresh schedules, while the
quantile construction closely approximates exact optimization of that
surrogate without requiring empirical fidelity feedback.
\subsection{Comparison with Tuned and Outcome-Aware Planning}
\label{app:lemica}

We investigate whether the gains of DARTCache persist against calibration-tuned
scheduling rules and stronger outcome-aware planners. All experiments in this
section use FLUX.1-dev with RF-Inversion on PIE-Bench, with 70 calibration
examples and 630 disjoint held-out edits. Unless specified otherwise, the
shared online budget is $B=20$ fresh Transformer evaluations over 27 inversion
and 28 denoising positions. We distinguish the online budget from the offline
cost of selecting a fixed schedule.

\subsubsection{Jointly Tuned Scheduling Baselines}
\label{app:jointly_tuned_scheduling}

\paragraph{Compared methods.}
We evaluate eight configurations that differ in stage-budget allocation and
refresh placement. \textbf{U-Equal} uses an equal 10/10 allocation and uniformly
spaced refresh positions, without calibration-based schedule selection.
\textbf{U-TVE} uses the TVE-selected stage allocation with uniform placement.
\textbf{U-Joint} jointly searches all 17 feasible stage allocations with uniform
placement, selecting the split with the lowest calibration LPIPS$_\mathrm{All}$.
\textbf{U-3Phase} additionally sweeps floor, half-up, and ceil rounding
independently in the two stages, yielding 108 distinct schedules after
deduplication; its candidate pool includes U-Joint.
\textbf{TVE-Tuned} uses TVE-quantile placement but selects the stage allocation
from 13 candidates using calibration LPIPS$_\mathrm{All}$.
\textbf{DARTCache} obtains both allocation and placement from calibrated TVE
profiles, without candidate-level editing replay.
\textbf{U-Piecewise} jointly tunes stage allocation and piecewise-uniform
refresh density (108 candidates).
\textbf{Outcome-Search} searches over legal nonuniform schedules and allocations
using simulated annealing followed by hill climbing (108 candidates).

For a stage with $N_s$ positions and $b_s$ refreshes, uniform placement starts
from $u_j=j(N_s-1)/(b_s-1)$ and uses half-up rounding by default. All schedules
include both stage endpoints and use exactly $B$ fresh evaluations. The
outcome-tuned methods evaluate candidate schedules using the complete
inversion--denoising editing pipeline and LPIPS$_\mathrm{All}$ against
full-inference references on the same calibration examples. U-Piecewise and
Outcome-Search evaluate the same number of distinct candidates as U-3Phase.
Selected schedules are frozen before held-out evaluation.

\paragraph{Offline calibration cost.}
All offline calibration costs are measured on NVIDIA H200 GPUs
and reported in GPU-hours. GPU-hours are computed by
aggregating GPU execution time across the workers used
for calibration. The reported costs include full-reference trajectory
collection, temporal profile construction, schedule
selection, and candidate-level replay where applicable,
but exclude held-out evaluation.

\paragraph{Results.}
Table~\ref{tab:jointly_tuned_scheduling} shows that DARTCache reduces held-out
LPIPS$_\mathrm{All}$ by 36.0\% relative to U-Joint (0.1673 to 0.1071) and
11.6\% relative to U-3Phase (0.1212 to 0.1071). The more flexible U-Piecewise
baseline also yields higher LPIPS$_\mathrm{All}$ (0.1267). Outcome-Search obtains
a marginally lower mean LPIPS$_\mathrm{All}$ (0.1066 versus 0.1071), but
DARTCache achieves lower edited-region LPIPS$_\mathrm{M}$ (0.0777 versus
0.0892) at much lower nominal calibration cost (0.1491 versus 5.010 GPU-h). These comparisons support the use of TVE as a calibration-efficient
planning surrogate rather than an exhaustive optimizer of final-image quality. Notably, the larger calibration-set fidelity improvements achieved through outcome-driven schedule search do not translate proportionally to held-out improvements. This further motivates examining the trade-off between calibration-search effort and generalization, rather than calibration fidelity alone.

\subsubsection{Comparison with LeMiCa-Style Planning}
\label{app:lemica_fair_comparison}

\paragraph{Experimental setup.}
We compare DARTCache with three LeMiCa-style planning configurations
under the same online computation budget $B=20$ on FLUX.1-dev with
RF-Inversion. We use 70 calibration cases and 630 disjoint held-out
edits from PIE-Bench.

LeMiCa~\cite{lemica} formulates cache scheduling as a graph-based
optimization problem, assigning each candidate reuse segment an
error cost and selecting a cache path through lexicographic minimax
optimization. We adapt this formulation to inversion-based editing
by constructing separate cache graphs for inversion and denoising
under a shared budget $b_I+b_D=B$. 
For each candidate edge $(i,j)$, we refresh at
step $i$, reuse the cached prediction until step
$j$, and resume full computation thereafter.
The edge cost is the mean absolute deviation
between the perturbed and reference terminal
latents, averaged over the calibration examples.
The terminal position depends on the variant:
stage-terminal for Stage-K8 and Stage-Unrestricted,
and final-denoising terminal for LeMiCa-E2E.
Each graph edge represents a
reuse segment, and feasible stage allocations are enumerated to
select the final joint schedule.

We evaluate three configurations that progressively strengthen
the LeMiCa-style planner:

\begin{itemize}
    \item \textbf{Stage-K8:}
    The original dual-stage adaptation, which measures cache-induced
    deviation at the terminal latent of each stage and restricts
    the maximum reuse interval to $L_{\max}=8$.
    Inversion-stage errors are evaluated before denoising,
    while denoising-stage errors are evaluated at the final
    denoising latent.

    \item \textbf{Stage-Unrestricted:}
    Removes the maximum reuse-interval constraint and searches
    the complete feasible stage-specific graphs, while retaining
    the stage-terminal latent error objective.

    \item \textbf{LeMiCa-E2E:}
    Further incorporates downstream error propagation into the
    edge-cost evaluation. Inversion-segment perturbations are
    propagated through the remaining inversion and subsequent
    denoising steps, and their effects are measured at the final
    denoising latent. The complete feasible graphs and
    lexicographic minimax optimization are retained.
\end{itemize}

All three configurations use latent-space mean absolute deviation
(MAE) as their edge-cost measure. Stage-wise costs are combined
without cross-stage normalization, and each configuration
independently optimizes its stage allocation and refresh positions.
The comparison therefore evaluates three explicitly defined
dual-stage adaptations of LeMiCa rather than all possible
implementations of the original method.

\paragraph{Results and analysis.}
Table~\ref{tab:lemica_comparison} shows that strengthening
the LeMiCa-style planner improves reconstruction fidelity.
Removing the reuse-interval constraint reduces
LPIPS$_{\mathrm{All}}$ from 0.1103 to 0.1053
(paired improvement 0.00496, 95\% CI [0.00182, 0.00792]).
Further incorporating end-to-end error propagation reduces
LPIPS$_{\mathrm{M}}$ from 0.0778 to 0.0699
(paired difference $-0.00789$, 95\% CI
[$-0.01275$, $-0.00332$]).
The additional mean reductions in LPIPS$_{\mathrm{All}}$
and final latent MAE from Stage-Unrestricted to LeMiCa-E2E
are not statistically significant.

Among the evaluated configurations, LeMiCa-E2E achieves
the lowest mean errors across all three fidelity metrics.
This demonstrates that more comprehensive downstream error
evaluation can improve the quality of outcome-aware planning.

However, these improvements incur substantial offline
calibration cost. LeMiCa-E2E requires 966,770 Transformer
evaluations, compared with only 3,850 for DARTCache,
corresponding to 251.1$\times$ as many offline calls.
Even the Stage-Unrestricted configuration requires 425,810
evaluations, substantially exceeding the cost of
trajectory-based TVE calibration.

\paragraph{Discussion.}
These results highlight the trade-off between
outcome-aware graph planning and trajectory-statistics-based
scheduling. More exhaustive evaluation of cache-induced
errors can achieve higher reconstruction fidelity, but
requires substantially greater offline computation.
DARTCache instead constructs its schedules directly from
temporal variation profiles without candidate-level replay,
achieving competitive fidelity at a fraction of the
calibration cost.

\subsubsection{Calibration Cost--Quality Trade-off}
\label{app:calibration_cost_quality}

We vary the number of calibration examples $n\in\{4,16,70\}$ for
Stage-Unrestricted, LeMiCa-E2E, and DARTCache. Each method selects its schedule
using only the corresponding calibration subset, and every selected schedule
is evaluated on the same disjoint set of 630 held-out edits.

\begin{table*}[t]
\centering
\caption{Sensitivity to calibration set size at $B=20$, evaluated on a common
630-case held-out set. The three fidelity metrics are lower-is-better; offline
calls count all calibration Transformer evaluations.}
\label{tab:lemica_calibration_size}
\small
\setlength{\tabcolsep}{7pt}
\begin{tabular}{lcccccc}
\hline
Method & $n$ & $b_I/b_D$ & LPIPS$_\mathrm{All}$ & LPIPS$_\mathrm{M}$ & Final MAE & Offline calls \\
\hline
Stage-Unrestricted & 4  & 5/15 & 0.1079 & 0.0780 & 0.10745 & 24,332 \\
                   & 16 & 5/15 & 0.1057 & 0.0778 & 0.10711 & 97,328 \\
                   & 70 & 5/15 & 0.1053 & 0.0778 & 0.10687 & 425,810 \\
LeMiCa-E2E         & 4  & 8/12 & 0.1056 & 0.0734 & 0.10623 & 55,244 \\
                   & 16 & 7/13 & 0.1041 & 0.0707 & 0.10497 & 220,976 \\
                   & 70 & 7/13 & \textbf{0.1036} & \textbf{0.0699} & \textbf{0.10453} & 966,770 \\
DARTCache          & 4  & 5/15 & 0.1084 & 0.0785 & 0.10994 & \textbf{220} \\
                   & 16 & 6/14 & 0.1073 & 0.0784 & 0.10719 & \textbf{880} \\
                   & 70 & 6/14 & 0.1071 & 0.0777 & 0.10669 & \textbf{3,850} \\
\hline
\end{tabular}
\end{table*}

\paragraph{Observed trend.}
In Table~\ref{tab:lemica_calibration_size}, the reported mean
LPIPS$_\mathrm{All}$, LPIPS$_\mathrm{M}$, and final latent MAE of both
full-graph LeMiCa-style variants are non-increasing across the evaluated
calibration sizes. LeMiCa-E2E attains its lowest observed means at $n=70$.
This describes these evaluated calibration subsets and does not imply a
general monotonicity guarantee.

\paragraph{Cost--quality interpretation.}
Even with only four calibration cases, LeMiCa-E2E requires 55,244 offline
Transformer evaluations, or 14.35$\times$ the 3,850 evaluations required by
DARTCache using all 70 calibration examples. Stage-Unrestricted at $n=4$
requires 24,332 evaluations, or 6.32$\times$ the same DARTCache reference.
Reducing the calibration set therefore decreases the cost of the evaluated
full-graph planners, but does not eliminate the gap in this setting. This
comparison characterizes these exact full-graph adaptations, not every
possible approximation to LeMiCa.

\paragraph{Summary.}
Together, the results show that a more flexible outcome-aware search can
achieve modestly better mean fidelity by expending substantially more offline
computation. In contrast, DARTCache derives both placement and stage allocation
from schedule-independent temporal variation profiles without candidate-level
replay, offering competitive fidelity with a low calibration cost.

\subsection{Calibration Robustness and Transfer}
\label{app:calibration_transfer}

We evaluate the sensitivity of DARTCache to both calibration-set composition
and editing-category coverage.
First, starting from the fixed 70-case calibration pool, we construct five
bootstrap sets by sampling 70 cases with replacement.
Each bootstrap profile independently determines the stage allocation and
refresh schedules at $B=20$, while evaluation is always performed on the same
630 cases.
Second, we conduct leave-one-category-out (LOCO) calibration over the ten
PIE-Bench editing categories: for each category, all corresponding examples
are removed from calibration, the TVE profiles and schedule are recomputed,
and the resulting schedule is evaluated only on that held-out category.

\begin{table*}[t]
\centering

% ================= Left: Bootstrap =================
\begin{minipage}[t]{0.48\textwidth}
    \vspace{0pt}
    \centering

    \captionof{table}{
    \textbf{Bootstrap calibration robustness.}
    }
    \label{tab:calibration_bootstrap}

    \vspace{1mm}

    \resizebox{\linewidth}{!}{
    \begin{tabular}{lccc}
    \toprule
    Calibration
    & $b_I/b_D$
    & PSNR$_{\rm All}\uparrow$
    & LPIPS$_{\rm All}\downarrow$ \\
    \midrule
    Default     & 6/14 & 26.8982 & 0.1071 \\
    Bootstrap 1 & 5/15 & 26.6293 & 0.1125 \\
    Bootstrap 2 & 6/14 & 26.6723 & 0.1094 \\
    Bootstrap 3 & 6/14 & 26.8267 & 0.1079 \\
    Bootstrap 4 & 6/14 & 26.9460 & 0.1067 \\
    Bootstrap 5 & 6/14 & 26.6863 & 0.1096 \\
    \midrule
    Mean & -- & 26.7521 & 0.1092 \\
    Std. & -- & 0.1313 & 0.0022 \\
    \bottomrule
    \end{tabular}}
\end{minipage}
\hfill
% ================= Right: Category Transfer =================
\begin{minipage}[t]{0.46\textwidth}
    \vspace{0pt}
    \centering

    \captionof{table}{
    \textbf{Leave-one-category-out transfer.}
    $\Delta$ denotes LOCO minus default calibration.
    }
    \label{tab:category_transfer}

    \vspace{1mm}

    \resizebox{\linewidth}{!}{
    \begin{tabular}{lccc}
    \toprule
    Category
    & Eval.
    & $\Delta$ LPIPS$_{\rm All}\downarrow$
    & $\Delta$ PSNR$_{\rm All}\uparrow$ \\
    \midrule
    Random
    & 123 & 0.0000 & 0.0000 \\

    Change Object
    & 73 & $-0.0013$ & $-0.1521$ \\

    Add Object
    & 73 & 0.0000 & 0.0000 \\

    Delete Object
    & 72 & $-0.0004$ & $+0.0290$ \\

    Attribute Content
    & 36 & 0.0000 & 0.0000 \\

    Attribute Pose
    & 35 & $+0.0025$ & $+0.2195$ \\

    Attribute Color
    & 33 & $+0.0055$ & $-0.4153$ \\

    Attribute Material
    & 36 & $+0.0036$ & $-0.1280$ \\

    Change Background
    & 73 & 0.0000 & 0.0000 \\

    Change Style
    & 76 & 0.0000 & 0.0000 \\
    \midrule
    Mean
    & -- & $+0.0010$ & $-0.0447$ \\
    \bottomrule
    \end{tabular}}
\end{minipage}
\vspace{-1em}
\end{table*}

As shown in Table~\ref{tab:calibration_bootstrap}, DARTCache is stable under
bootstrap resampling.
Four of the five runs recover the default $6/14$ allocation, with only one
selecting the neighboring $5/15$ split, while the standard deviation of
LPIPS$_{\rm All}$ remains only $0.0022$.
Table~\ref{tab:category_transfer} further shows that the learned temporal
profiles transfer well across editing categories.
All ten LOCO calibrations retain the same $6/14$ stage allocation, and five
recover exactly the default refresh schedule.
The mean change in LPIPS$_{\rm All}$ is only $+0.0010$, with a median of zero;
the largest degradation is $+0.0055$ for Attribute Color.
These results support stability to bootstrap resampling of the
calibration pool and omission of individual editing categories
within PIE-Bench.
They do not establish robustness to cross-dataset distribution shift.

\subsection{Generalization Study}
\label{app:additional_comparisons}

We investigate whether the temporal variation patterns and the TVE-based
planning principle extend beyond the original PIE-Bench evaluation. Our
analysis considers (i) temporal variation structure across datasets and
editing pipelines, (ii) the predictive ability of the TVE objective,
(iii) the fidelity gains of the resulting schedules, and (iv) transfer
without target-dataset recalibration. We examine FLUX.1-dev with
RF-Inversion and OT-RF, as well as Stable Diffusion v1.5 with the
U-Net-based MasaCtrl and EDICT editors.

\subsubsection{Temporal Variation Regularities Across Settings}
\label{app:generalization_profiles}

\paragraph{Cross-dataset consistency.}
We independently estimate temporal variation profiles for FLUX.1-dev with
RF-Inversion from 70 PIE-Bench calibration cases and 50 MagicBrush
calibration sessions. The stage-normalized profiles exhibit Spearman
correlations of 0.9515 for inversion and 0.9719 for denoising. The ratio
of total denoising to inversion variation is also similar across the
two datasets (3.98 on PIE-Bench versus 3.84 on MagicBrush). Under the
same online budget $B=20$, both independently calibrated profiles select
a 6/14 inversion--denoising allocation. These observations indicate that
the relative temporal variation structure can remain stable across the
evaluated datasets for a fixed host pipeline.

\paragraph{Host-dependent structure.}
To examine variation beyond a single Transformer editor, we additionally
analyze archived ten-case profiles from four host configurations:
FLUX.1-dev with RF-Inversion or OT-RF, and SD1.5 with MasaCtrl or
EDICT. The detailed profile shapes need not agree, even for a shared
backbone: the inversion-profile Spearman correlation between MasaCtrl
and EDICT is $-0.5738$, and the denoising-profile correlation between
RF-Inversion and OT-RF is $-0.0353$. Nevertheless, the profiles are
consistently nonuniform: the 20\% highest-variation intervals account
for approximately 36\%--58\% of total variation across the measured
stage profiles. Thus, DARTCache does not assume a universal profile
shape. Instead, it uses host-specific calibration to adapt refresh
placement and stage allocation to the observed temporal dynamics.

\subsubsection{Cross-Setting TVE Objective Predictiveness}
\label{app:generalization_objective}

We next test whether Quadratic TVE remains informative about actual
cache-induced fidelity degradation beyond PIE-Bench. We extend the
original schedule-ranking analysis to 200 candidate schedules on
50 held-out MagicBrush edits and 30 candidate schedules on 30 SD1.5/EDICT
cases. Each experiment uses independently calibrated profiles. Stage
allocations are fixed to 10/10 on MagicBrush and 15/17 on EDICT, so this
comparison isolates refresh-placement ranking. The PIE-Bench values are
from the original fixed-10/10 objective-ranking experiment. All
objectives rank the same candidate schedules within each setting.

\begin{table*}[t]
\centering
\caption{Spearman correlation between offline scheduling objectives and
empirical LPIPS degradation across settings. Larger is better. Candidate
pools and evaluation sizes differ between settings; comparisons of
objective quality are therefore made within each setting.}
\label{tab:generalization_objectives}
\small
\setlength{\tabcolsep}{9pt}
\begin{tabular}{lccc}
\hline
Objective & PIE-Bench & MagicBrush & SD1.5 / EDICT \\
\hline
Endpoint       & 0.6433 & 0.5355 & 0.6609 \\
Integrated     & 0.7695 & 0.7266 & 0.7070 \\
Lexi-Minimax   & 0.9316 & 0.6428 & 0.4843 \\
\textbf{Quadratic TVE} & \textbf{0.9637} & \textbf{0.8624} & \textbf{0.8061} \\
\hline
\end{tabular}
\end{table*}

As shown in Table~\ref{tab:generalization_objectives}, Quadratic TVE
achieves the highest observed ranking correlation among the four
objectives in each evaluated setting. It also yields the lowest
reported Top-1 LPIPS regret on MagicBrush (0.0094) and EDICT (0.00307).
On EDICT, its correlation is 0.8061 (95\% CI [0.7374, 0.8661]), compared
with 0.7070 (95\% CI [0.6209, 0.7722]) for Integrated. We interpret this
as an observed advantage, not as statistically established superiority.
Because the schedule pools and evaluation sizes differ across settings,
these results support within-setting predictive usefulness rather than
a controlled comparison of architecture-induced differences.

\subsubsection{Planning Effectiveness on MagicBrush}
\label{app:generalization_magicbrush}

We evaluate the practical effect of TVE-based planning on MagicBrush,
using 50 calibration sessions and 450 session-disjoint held-out edits.
Both FLUX.1-dev editors, RF-Inversion and OT-RF, use the original TVE
formulation and a shared online budget of $B=20$ fresh Transformer
evaluations. We independently calibrate each host and compare a 2$\times$2
factorial design: equal versus TVE-selected stage allocation, crossed
with uniform versus TVE-guided refresh placement. Fidelity is measured
against each host's full-computation editing output.

\begin{table*}[t]
\centering
\caption{MagicBrush component ablation on 450 session-disjoint held-out
edits ($B=20$). Entries are full-image LPIPS relative to the
corresponding full-inference output; lower is better.}
\label{tab:generalization_magicbrush_ablation}
\small
\setlength{\tabcolsep}{10pt}
\begin{tabular}{lcc}
\hline
Allocation + placement & RF-Inversion & OT-RF \\
\hline
Equal + Uniform        & 0.32024 & 0.35093 \\
TVE + Uniform          & 0.18531 & 0.28883 \\
Equal + TVE            & 0.13061 & 0.20776 \\
\textbf{TVE + TVE (DARTCache)} & \textbf{0.08888} & \textbf{0.19919} \\
\hline
\end{tabular}
\end{table*}

Table~\ref{tab:generalization_magicbrush_ablation} shows that the
complete TVE-guided configuration obtains the lowest mean full-image
LPIPS on both hosts. Under a fixed TVE-selected allocation, replacing
uniform placement with TVE placement improves fidelity on both
RF-Inversion (0.18531 to 0.08888) and OT-RF (0.28883 to 0.19919).
With TVE placement fixed, the additional allocation benefit is
host-dependent: LPIPS decreases from 0.13061 to 0.08888 on RF-Inversion,
but only from 0.20776 to 0.19919 on OT-RF. Thus, refresh placement
provides consistent mean improvements in these experiments, whereas
the marginal benefit of stage allocation varies with the editing host.

On a fixed ten-case timing subset, DARTCache achieves 2.56$\times$ and
2.72$\times$ end-to-end speedups on RF-Inversion and OT-RF, respectively.
Compared with EEdit SLoC+ISS under its native configuration, DARTCache
also has lower LPIPS (0.08888 versus 0.11421 on RF-Inversion; 0.19919
versus 0.35138 on OT-RF) and higher measured speedups (2.56$\times$
versus 2.28$\times$; 2.72$\times$ versus 2.35$\times$). This comparison
uses the respective native configurations and does not assume matched
fresh-evaluation budgets.

\subsubsection{Stage Allocation under Consistent TVE Placement}
\label{sec:stage_allocation_consistent_placement}

\paragraph{Experimental setup.}
We sweep stage allocations across 11 host--budget settings. For every split, refresh positions are reconstructed using the same TVE-guided placement procedure, while TVE selects the allocation solely from frozen calibration profiles. RF-Inversion and native OT-RF use 50 calibration and 450 held-out MagicBrush cases. The U-Net experiments use the same host-specific evaluation protocols as the U-Net component ablations. Fidelity is measured against same-host full-inference outputs. We compare Equal Allocation, TVE-selected allocation, and a retrospective LPIPS oracle restricted to the evaluated splits.

\begin{table}[htbp]
\centering
\small
\setlength{\tabcolsep}{5pt}
\caption{Stage allocation under a common TVE placement procedure. Equal, TVE, and Oracle report mean LPIPS ($\downarrow$). Budgets are host-specific; EDICT counts logical anchors, corresponding to $4B$ batch-1 U-Net calls.}
\label{tab:stage_allocation_summary}
\begin{tabular}{lc c rrr}
\toprule
Host & $B$ & TVE I/D & Equal & TVE & Oracle \\
\midrule
RF-Inversion & 12 & 4/8 & 0.3227 & 0.2294 & 0.2294 \\
RF-Inversion & 20 & 6/14 & 0.1306 & 0.0889 & 0.0889 \\
RF-Inversion & 28 & 9/19 & 0.0825 & 0.0545 & 0.0464 \\
\midrule
Native OT-RF & 12 & 4/8 & 0.4150 & 0.3485 & 0.3333 \\
Native OT-RF & 20 & 8/12 & 0.2078 & 0.1992 & 0.1959 \\
Native OT-RF & 28 & 11/17 & 0.1707 & 0.1589 & 0.1543 \\
\midrule
EDICT & 16 & 8/8 & 0.3154 & 0.3154 & 0.3154 \\
EDICT & 32 & 15/17 & 0.1694 & 0.1517 & 0.1517 \\
EDICT & 48 & 27/21 & 0.0903 & 0.0821 & 0.0807 \\
\midrule
MasaCtrl & 20 & 14/6 & 0.6593 & 0.5850 & 0.5766 \\
MasaCtrl & 40 & 32/8 & 0.5307 & 0.3990 & 0.3163 \\

\bottomrule
\end{tabular}
\end{table}

\paragraph{Results.}
Table~\ref{tab:stage_allocation_summary} shows lower mean LPIPS with TVE allocation in 10 settings and a tie in one. Reductions are 28.9\%--33.9\% on RF-Inversion and 4.1\%--16.0\% on OT-RF; all six paired 95\% bootstrap confidence intervals exclude zero. MasaCtrl improves by 11.3\% and 24.8\%, with both paired confidence intervals excluding zero. EDICT ties Equal at $B=16$, and its improvement at $B=32$ has a paired confidence interval crossing zero. TVE matches the evaluated oracle in four settings, while a substantial gap remains on MasaCtrl at $B=40$ (0.3990 versus 0.3163). Thus, allocation provides additional gains under TVE-guided placement, with host- and budget-dependent effects.

\subsubsection{Extension to U-Net-Based Editors}
\label{app:generalization_unet}

We further assess the same planning principle on the U-Net-based
MasaCtrl~\cite{cao2023masactrl} and EDICT~\cite{wallace2023edict}
editing pipelines using Stable Diffusion v1.5. In both cases, DARTCache
controls U-Net prediction refresh and reuse while leaving attention
control, latent updates, and other editor-specific operations unchanged.
Stage allocations are selected by minimizing
Eq.~\ref{eq:budget_allocation} over feasible splits, and all accelerated
outputs are compared with the corresponding full-inference host outputs.
We retain the original four-way component ablation in
Table~\ref{tab:unet_validation}.

\begin{wraptable}{r}{0.48\textwidth}
\centering

\caption{
\textbf{Extension to U-Net editing pipelines.}
Fidelity is measured against the corresponding Full inference outputs.
}
\label{tab:unet_validation}

\vspace{1mm}

\fontsize{7}{8}\selectfont
\renewcommand{\arraystretch}{0.85}
\setlength{\tabcolsep}{2.5pt}

\begin{tabular}{llccc}
\toprule
Pipeline
& Method
& Budget
& PSNR$\uparrow$
& LPIPS$\downarrow$
\\
\midrule

\multirow{4}{*}{MasaCtrl}
& Uniform+Equal
& 30+30
& 11.08
& 0.4866
\\

& TVE+Equal
& 30+30
& 11.99
& 0.4639
\\

& Uniform+Alloc.
& 40+20
& 19.87
& 0.1346
\\

& \textbf{TVE+Alloc.}
& \textbf{40+20}
& \textbf{28.84}
& \textbf{0.0365}
\\

\midrule

\multirow{4}{*}{EDICT}
& Uniform+Equal
& 16+16
& 23.09
& 0.2326
\\

& TVE+Equal
& 16+16
& 24.43
& 0.1694
\\

& Uniform+Alloc.
& 15+17
& 23.29
& 0.2273
\\

& \textbf{TVE+Alloc.}
& \textbf{15+17}
& \textbf{25.12}
& \textbf{0.1517}
\\

\bottomrule
\end{tabular}

\vspace{-0.5\baselineskip}
\end{wraptable}

Under the TVE-selected stage allocations, switching from uniform to
TVE-guided refresh placement reduces LPIPS from 0.1346 to 0.0365 on
MasaCtrl and from 0.2273 to 0.1517 on EDICT, corresponding to
reductions of 72.9\% and 33.3\%, respectively. With TVE placement fixed,
changing from equal to TVE-selected allocation further reduces LPIPS
from 0.4639 to 0.0365 on MasaCtrl and from 0.1694 to 0.1517 on EDICT.
These results support the applicability of the scheduling principle to
the evaluated U-Net editors, while again showing that the relative
contributions of allocation and placement depend on the host.

\subsubsection{Frozen-Schedule Transfer Across Datasets}
\label{app:generalization_transfer}

Finally, we test whether the PIE-Bench-calibrated RF-Inversion schedule
can be applied to MagicBrush without target-dataset recalibration. We
apply the frozen PIE-Bench schedule to all 450 held-out MagicBrush edits
and compare it with a schedule independently calibrated on MagicBrush.
Both schedules use a 6/14 stage allocation and differ at four refresh
positions, so this experiment primarily tests cross-dataset
refresh-placement transfer.

The frozen schedule yields LPIPS$_\mathrm{All}=0.08947$, compared with
0.08889 for MagicBrush recalibration and 0.32024 for equal-allocation
uniform scheduling. The paired frozen-minus-recalibrated LPIPS
difference is $+0.00058$ (95\% CI [$-0.00077$, $+0.00194$]).
Nevertheless, the frozen schedule incurs a small but detectable
masked-PSNR reduction of $-0.1645$ dB (95\% CI
[$-0.2847$, $-0.0421$]), and individual edits may exhibit larger
errors. The results therefore support practical schedule transfer in
this evaluated cross-dataset setting, but do not establish statistical
equivalence or universally lossless transfer.

\paragraph{Summary.}
Across the evaluated datasets and editing frameworks, temporal
prediction variation is consistently nonuniform but its detailed
structure depends on the host pipeline. Quadratic TVE remains useful
for ranking candidate refresh schedules, and its planning decisions
improve mean fidelity in the evaluated Transformer and U-Net editors.
These findings support host-adaptive, calibration-efficient planning
without assuming a universal temporal profile or cross-model schedule
transferability.

\section{Additional Qualitative Results}
The following examples are drawn from the held-out PIE-Bench evaluation split.
We first compare DARTCache with the full RF-Inversion host and representative acceleration baselines to assess fidelity preservation under caching.
We further provide cross-method comparisons with representative standalone editing methods, including EEdit, Stable Flow, FlowEdit, and UniEdit-Flow.
DARTCache uses RF-Inversion as its host pipeline in these visualizations.
\begin{figure*}[p]
\centering
\renewcommand{\arraystretch}{0.8}
\setlength{\abovecaptionskip}{3pt}
\setlength{\belowcaptionskip}{0pt}
\begin{tabular}{@{}c@{\hspace{0.01\textwidth}}c@{}}

% ==================== Column names ====================
\begin{minipage}{0.49\textwidth}
\centering
\makebox[0.325\linewidth][c]{\scriptsize Source}%
\hfill
\makebox[0.325\linewidth][c]{\scriptsize Full}%
\hfill
\makebox[0.325\linewidth][c]{\scriptsize\textbf{DARTCache $2.8\times$}}
\end{minipage}
&
\begin{minipage}{0.49\textwidth}
\centering
\makebox[0.325\linewidth][c]{\scriptsize Source}%
\hfill
\makebox[0.325\linewidth][c]{\scriptsize Full}%
\hfill
\makebox[0.325\linewidth][c]{\scriptsize\textbf{DARTCache $2.8\times$}}
\end{minipage}
\\[0.5mm]

% ==================== Row 1 ====================
\begin{minipage}[t]{0.49\textwidth}
\vspace{0pt}\centering
\includegraphics[width=0.325\linewidth]{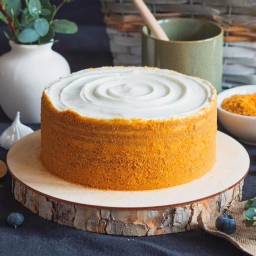}\hfill
\includegraphics[width=0.325\linewidth]{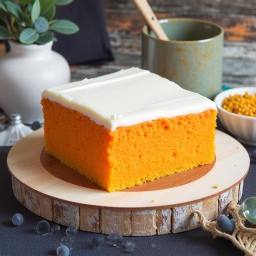}\hfill
\includegraphics[width=0.325\linewidth]{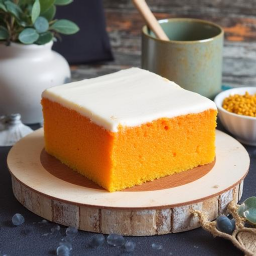}
\par\vspace{0.3mm}
{\scriptsize\itshape
a \deltext{round} \addtext{square} cake with orange frosting on a wooden plate\par}
\end{minipage}
&
\begin{minipage}[t]{0.49\textwidth}
\vspace{0pt}\centering
\includegraphics[width=0.325\linewidth]{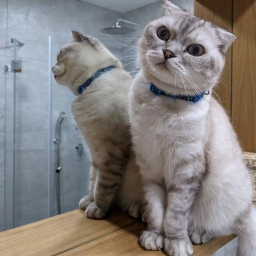}\hfill
\includegraphics[width=0.325\linewidth]{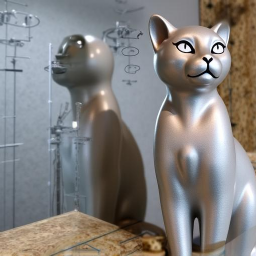}\hfill
\includegraphics[width=0.325\linewidth]{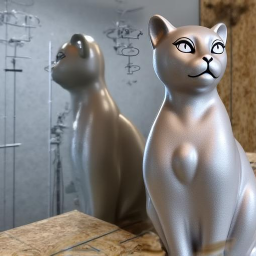}
\par\vspace{0.3mm}
{\scriptsize\itshape
a \deltext{cat} \addtext{silver cat sculpture} sitting next to a mirror\par}
\end{minipage}
\\[0.2mm]

% ==================== Row 2 ====================
\begin{minipage}[t]{0.49\textwidth}
\vspace{0pt}\centering
\includegraphics[width=0.325\linewidth]{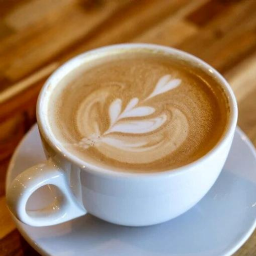}\hfill
\includegraphics[width=0.325\linewidth]{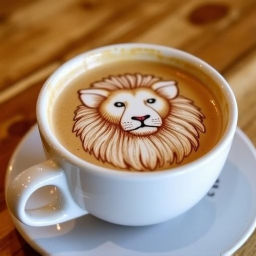}\hfill
\includegraphics[width=0.325\linewidth]{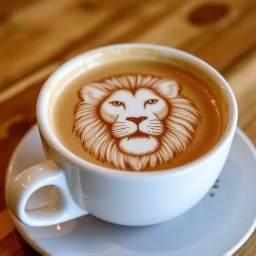}
\par\vspace{0.3mm}
{\scriptsize\itshape
a cup of coffee with drawing of \deltext{tulip} \addtext{lion} putted on the wooden table\par}
\end{minipage}
&
\begin{minipage}[t]{0.49\textwidth}
\vspace{0pt}\centering
\includegraphics[width=0.325\linewidth]{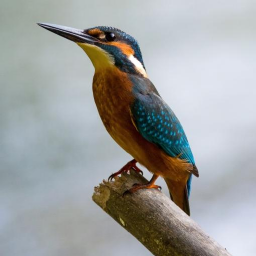}\hfill
\includegraphics[width=0.325\linewidth]{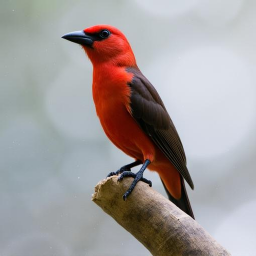}\hfill
\includegraphics[width=0.325\linewidth]{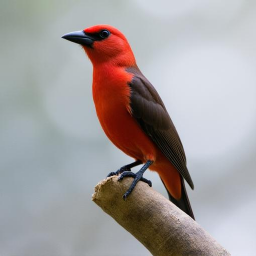}
\par\vspace{0.3mm}
{\scriptsize\itshape
a \deltext{colorful} \addtext{red} bird standing on a branch\par}
\end{minipage}
\\[0.2mm]

% ==================== Row 3 ====================
\begin{minipage}[t]{0.49\textwidth}
\vspace{0pt}\centering
\includegraphics[width=0.325\linewidth]{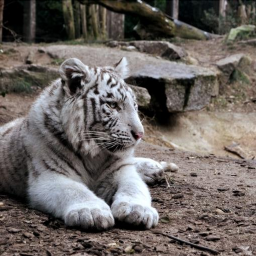}\hfill
\includegraphics[width=0.325\linewidth]{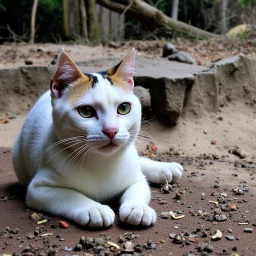}\hfill
\includegraphics[width=0.325\linewidth]{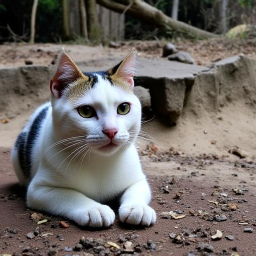}
\par\vspace{0.3mm}
{\scriptsize\itshape
white \deltext{tiger} \addtext{cat} on brown ground\par}
\end{minipage}
&
\begin{minipage}[t]{0.49\textwidth}
\vspace{0pt}\centering
\includegraphics[width=0.325\linewidth]{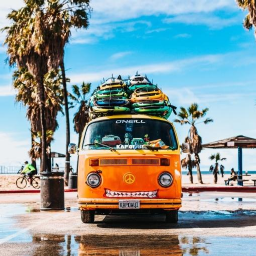}\hfill
\includegraphics[width=0.325\linewidth]{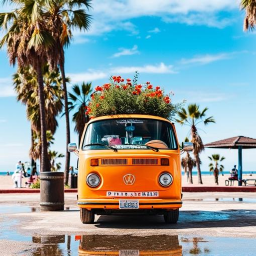}\hfill
\includegraphics[width=0.325\linewidth]{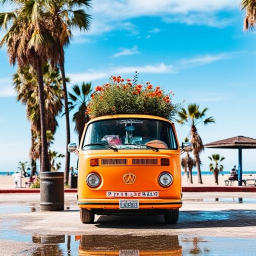}
\par\vspace{0.3mm}
{\scriptsize\itshape
an orange van with \deltext{surfboards} \addtext{flowers} on top\par}
\end{minipage}
\\[0.2mm]

% ==================== Row 4 ====================
\begin{minipage}[t]{0.49\textwidth}
\vspace{0pt}\centering
\includegraphics[width=0.325\linewidth]{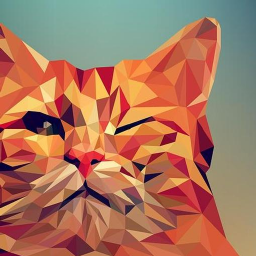}\hfill
\includegraphics[width=0.325\linewidth]{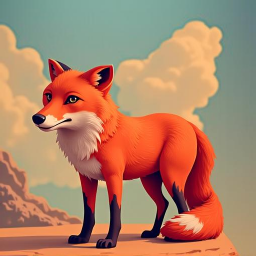}\hfill
\includegraphics[width=0.325\linewidth]{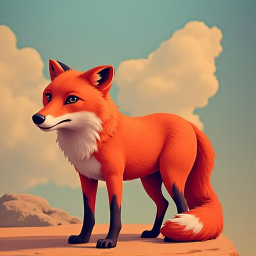}
\par\vspace{0.3mm}
{\scriptsize\itshape
a \deltext{cat} \addtext{fox} is shown in a low polygonal style\par}
\end{minipage}
&
\begin{minipage}[t]{0.49\textwidth}
\vspace{0pt}\centering
\includegraphics[width=0.325\linewidth]{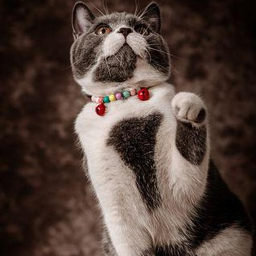}\hfill
\includegraphics[width=0.325\linewidth]{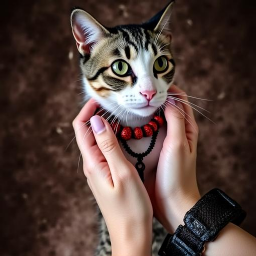}\hfill
\includegraphics[width=0.325\linewidth]{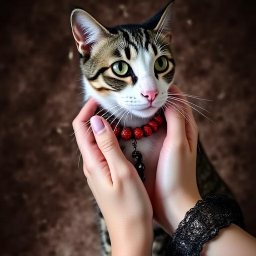}
\par\vspace{0.3mm}
{\scriptsize\itshape
a cat sitting with beads collar \addtext{putting hands down}\par}
\end{minipage}
\\[0.2mm]

% ==================== Row 5 ====================
\begin{minipage}[t]{0.49\textwidth}
\vspace{0pt}\centering
\includegraphics[width=0.325\linewidth]{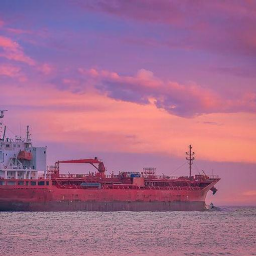}\hfill
\includegraphics[width=0.325\linewidth]{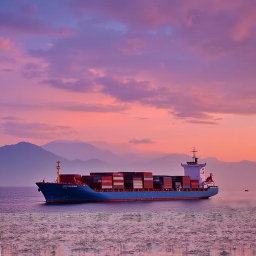}\hfill
\includegraphics[width=0.325\linewidth]{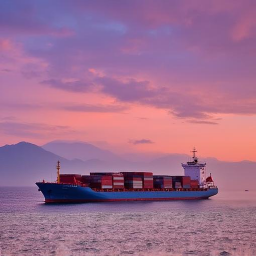}
\par\vspace{0.3mm}
{\scriptsize\itshape
a \deltext{large red} \addtext{small blue} cargo ship in the ocean at sunset\par}
\end{minipage}
&
\begin{minipage}[t]{0.49\textwidth}
\vspace{0pt}\centering
\includegraphics[width=0.325\linewidth]{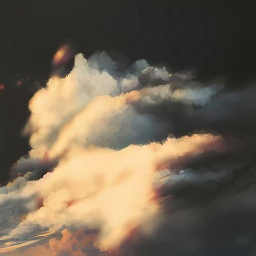}\hfill
\includegraphics[width=0.325\linewidth]{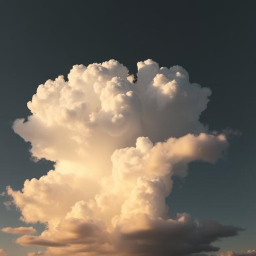}\hfill
\includegraphics[width=0.325\linewidth]{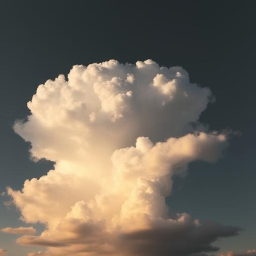}
\par\vspace{0.3mm}
{\scriptsize\itshape
\deltext{painting} \addtext{photo} of clouds in the sky\par}
\end{minipage}
\\[0.2mm]

% ==================== Row 6 ====================
\begin{minipage}[t]{0.49\textwidth}
\vspace{0pt}\centering
\includegraphics[width=0.325\linewidth]{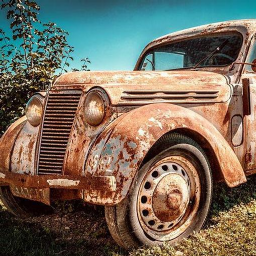}\hfill
\includegraphics[width=0.325\linewidth]{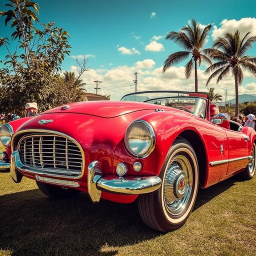}\hfill
\includegraphics[width=0.325\linewidth]{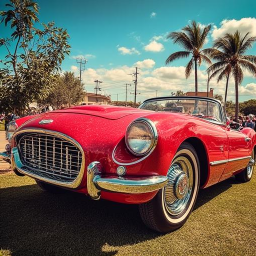}
\par\vspace{0.3mm}
{\scriptsize\itshape
\deltext{rusty} \addtext{shiny} car by jill kaufman\par}
\end{minipage}
&
\begin{minipage}[t]{0.49\textwidth}
\vspace{0pt}\centering
\includegraphics[width=0.325\linewidth]{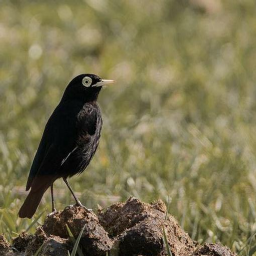}\hfill
\includegraphics[width=0.325\linewidth]{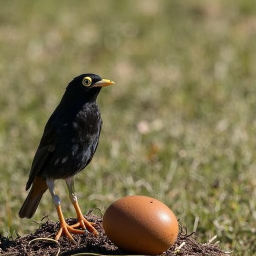}\hfill
\includegraphics[width=0.325\linewidth]{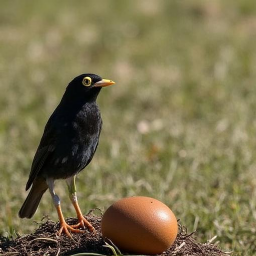}
\par\vspace{0.3mm}
{\scriptsize\itshape
a bird standing on \deltext{clods} \addtext{eggs}\par}
\end{minipage}
\\[0.2mm]

% ==================== Row 7 ====================
\begin{minipage}[t]{0.49\textwidth}
\vspace{0pt}\centering
\includegraphics[width=0.325\linewidth]{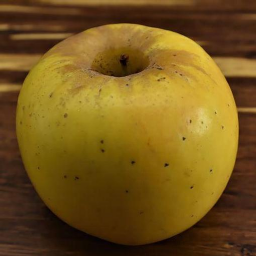}\hfill
\includegraphics[width=0.325\linewidth]{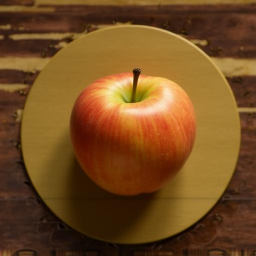}\hfill
\includegraphics[width=0.325\linewidth]{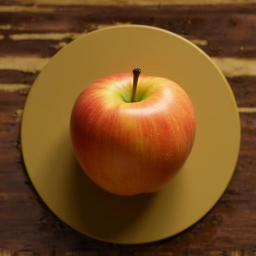}
\par\vspace{0.3mm}
{\scriptsize\itshape
a \deltext{yellow} \addtext{red} apple sitting on top of a wooden table\par}
\end{minipage}
&
\begin{minipage}[t]{0.49\textwidth}
\vspace{0pt}\centering
\includegraphics[width=0.325\linewidth]{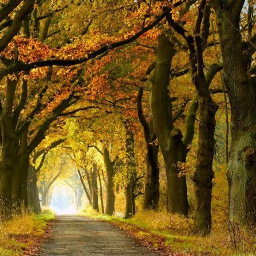}\hfill
\includegraphics[width=0.325\linewidth]{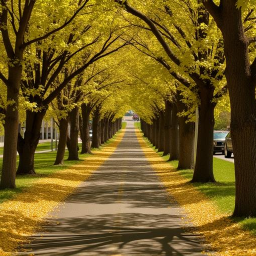}\hfill
\includegraphics[width=0.325\linewidth]{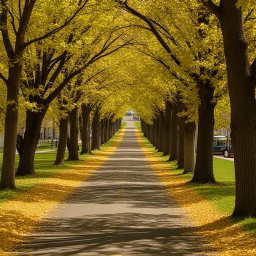}
\par\vspace{0.3mm}
{\scriptsize\itshape
a mid \deltext{autumn} \addtext{spring} road lined with trees and leaves\par}
\end{minipage}
\\[0.2mm]

% ==================== Row 8 ====================
\begin{minipage}[t]{0.49\textwidth}
\vspace{0pt}\centering
\includegraphics[width=0.325\linewidth]{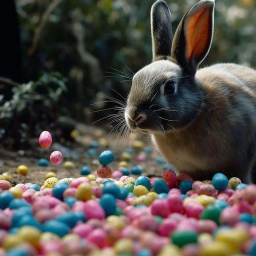}\hfill
\includegraphics[width=0.325\linewidth]{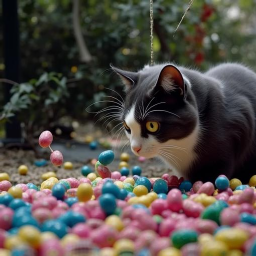}\hfill
\includegraphics[width=0.325\linewidth]{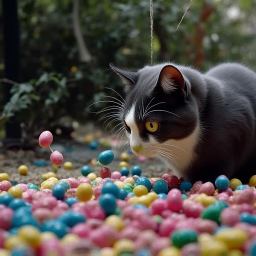}
\par\vspace{0.3mm}
{\scriptsize\itshape
a \deltext{rabbit} \addtext{cat} is sitting in a pile of colorful eggs\par}
\end{minipage}
&
\begin{minipage}[t]{0.49\textwidth}
\vspace{0pt}\centering
\includegraphics[width=0.325\linewidth]{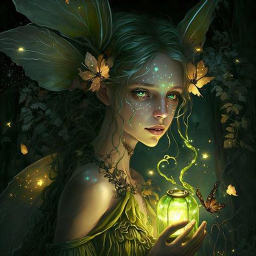}\hfill
\includegraphics[width=0.325\linewidth]{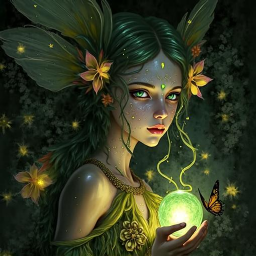}\hfill
\includegraphics[width=0.325\linewidth]{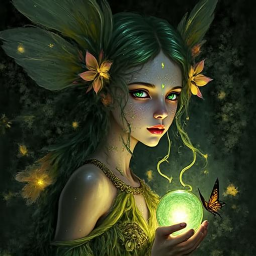}
\par\vspace{0.3mm}
{\scriptsize\itshape
a fairy with green wings holding a
\deltext{glowing jar} \addtext{crystal ball}\par}
\end{minipage}
\end{tabular}

\label{fig:edit_results}

\end{figure*}
% ============================================================
% Page 1
% ============================================================
\begin{figure*}[p]
\centering
\begin{minipage}[c][0.92\textheight][s]{\textwidth}
\centering

% ============================================================
% Method names -- shown once per page
% ============================================================
\makebox[0.18\linewidth][c]{\fontsize{7}{7.7}\selectfont Full}\hfill
\makebox[0.18\linewidth][c]{\fontsize{7}{7.7}\selectfont\textbf{DARTCache~2.8$\times$}}\hfill
\makebox[0.18\linewidth][c]{\fontsize{7}{7.7}\selectfont EEdit~2.45$\times$}\hfill
\makebox[0.18\linewidth][c]{\fontsize{7}{7.7}\selectfont SenCache~2.28$\times$}\hfill
\makebox[0.18\linewidth][c]{\fontsize{7}{7.7}\selectfont SeaCache~2.45$\times$}

\vspace{0.6mm}

% ============================================================
% Row 1: Case 000
% ============================================================
\begin{minipage}[t]{\textwidth}
\centering
\includegraphics[width=0.18\linewidth]{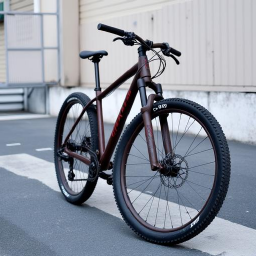}\hfill
\includegraphics[width=0.18\linewidth]{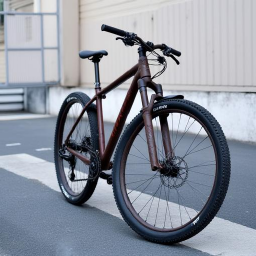}\hfill
\includegraphics[width=0.18\linewidth]{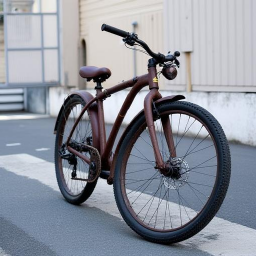}\hfill
\includegraphics[width=0.18\linewidth]{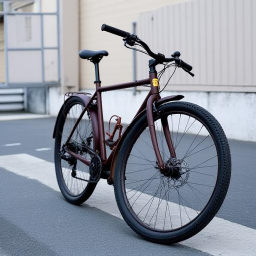}\hfill
\includegraphics[width=0.18\linewidth]{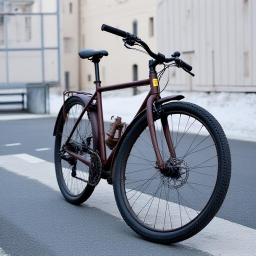}

\vspace{0.5mm}

{\scriptsize\itshape
A slanted \deltext{mountain bicycle} \addtext{rusty mountain bicycle} on the road in front of a building.}
\end{minipage}

\vfill

% ============================================================
% Row 2: Case 113
% ============================================================
\begin{minipage}[t]{\textwidth}
\centering
\includegraphics[width=0.18\linewidth]{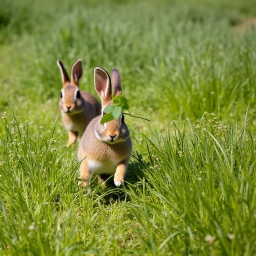}\hfill
\includegraphics[width=0.18\linewidth]{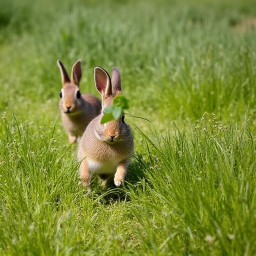}\hfill
\includegraphics[width=0.18\linewidth]{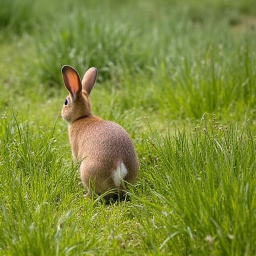}\hfill
\includegraphics[width=0.18\linewidth]{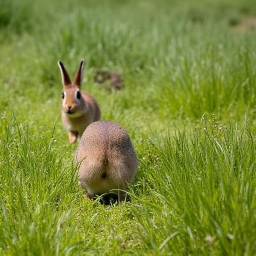}\hfill
\includegraphics[width=0.18\linewidth]{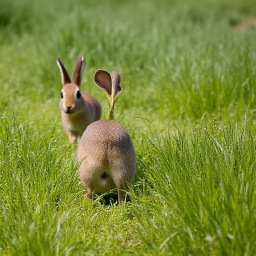}

\vspace{0.5mm}

{\scriptsize\itshape
\deltext{Dogs} \addtext{Rabbits} running in the grass.}
\end{minipage}

\vfill

% ============================================================
% Row 3: Case 121
% ============================================================
\begin{minipage}[t]{\textwidth}
\centering
\includegraphics[width=0.18\linewidth]{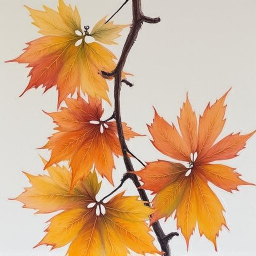}\hfill
\includegraphics[width=0.18\linewidth]{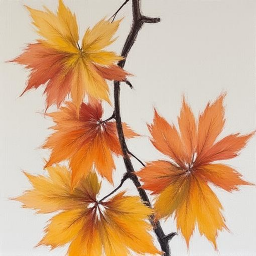}\hfill
\includegraphics[width=0.18\linewidth]{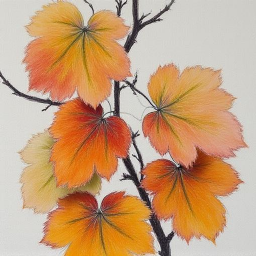}\hfill
\includegraphics[width=0.18\linewidth]{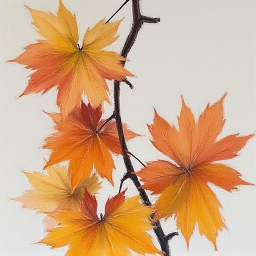}\hfill
\includegraphics[width=0.18\linewidth]{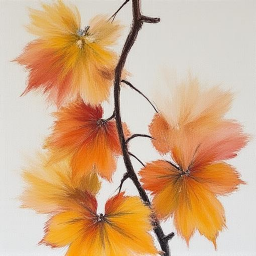}

\vspace{0.5mm}

{\scriptsize\itshape
\deltext{Watercolor} \addtext{Oil painting} of leaves on a branch.}
\end{minipage}

\vfill

% ============================================================
% Row 4: Case 123
% ============================================================
\begin{minipage}[t]{\textwidth}
\centering
\includegraphics[width=0.18\linewidth]{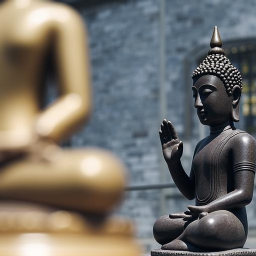}\hfill
\includegraphics[width=0.18\linewidth]{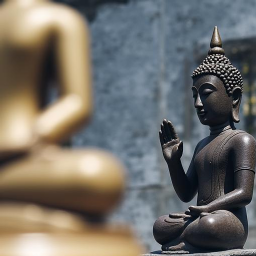}\hfill
\includegraphics[width=0.18\linewidth]{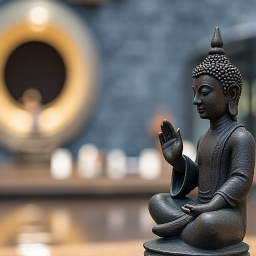}\hfill
\includegraphics[width=0.18\linewidth]{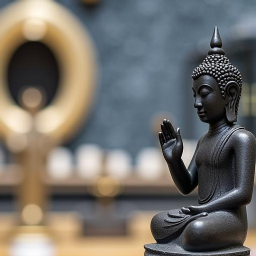}\hfill
\includegraphics[width=0.18\linewidth]{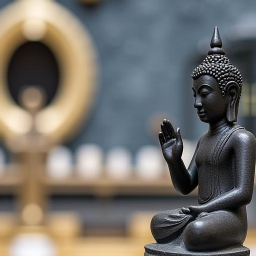}

\vspace{0.5mm}

{\scriptsize\itshape
A \deltext{gold} \addtext{stone} Buddha statue in the temple.}
\end{minipage}

\vfill

% ============================================================
% Row 5: Case 156
% ============================================================
\begin{minipage}[t]{\textwidth}
\centering
\includegraphics[width=0.18\linewidth]{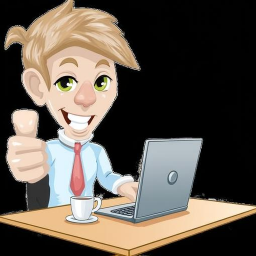}\hfill
\includegraphics[width=0.18\linewidth]{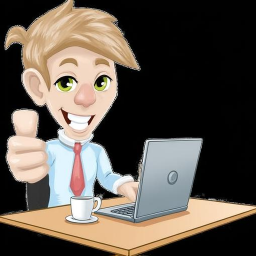}\hfill
\includegraphics[width=0.18\linewidth]{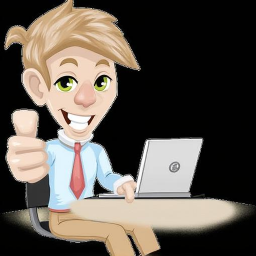}\hfill
\includegraphics[width=0.18\linewidth]{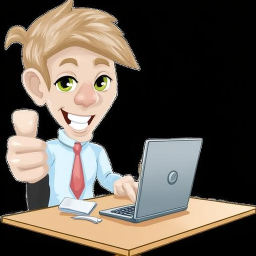}\hfill
\includegraphics[width=0.18\linewidth]{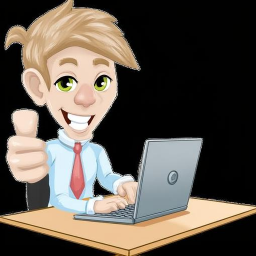}

\vspace{0.5mm}

{\scriptsize\itshape
A cartoon man sitting at a desk with a \deltext{laptop} \addtext{notebook}.}
\end{minipage}

\vfill

% ============================================================
% Row 6: Case 294
% ============================================================
\begin{minipage}[t]{\textwidth}
\centering
\includegraphics[width=0.18\linewidth]{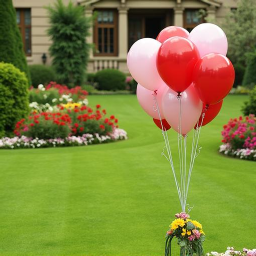}\hfill
\includegraphics[width=0.18\linewidth]{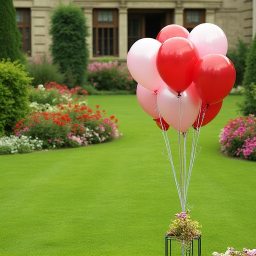}\hfill
\includegraphics[width=0.18\linewidth]{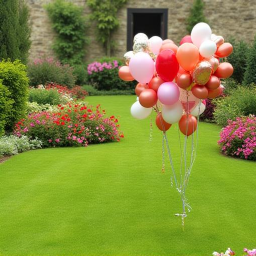}\hfill
\includegraphics[width=0.18\linewidth]{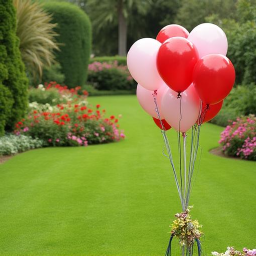}\hfill
\includegraphics[width=0.18\linewidth]{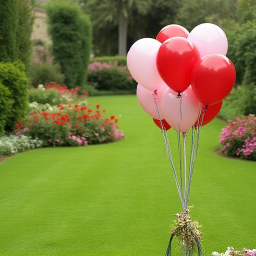}

\vspace{0.5mm}

{\scriptsize\itshape
\deltext{A beautiful garden} \addtext{A beautiful garden with balloons}.}
\end{minipage}

\end{minipage}
\end{figure*}

\clearpage

% ============================================================
% Page 2
% ============================================================
\begin{figure*}[p]
\centering
\begin{minipage}[c][0.92\textheight][s]{\textwidth}
\centering

% ============================================================
% Method names -- shown once per page
% ============================================================
\makebox[0.18\linewidth][c]{\fontsize{7}{7.7}\selectfont Full}\hfill
\makebox[0.18\linewidth][c]{\fontsize{7}{7.7}\selectfont\textbf{DARTCache~2.8$\times$}}\hfill
\makebox[0.18\linewidth][c]{\fontsize{7}{7.7}\selectfont EEdit~2.45$\times$}\hfill
\makebox[0.18\linewidth][c]{\fontsize{7}{7.7}\selectfont SenCache~2.28$\times$}\hfill
\makebox[0.18\linewidth][c]{\fontsize{7}{7.7}\selectfont SeaCache~2.45$\times$}

\vspace{0.6mm}

% ============================================================
% Row 1: Case 368
% ============================================================
\begin{minipage}[t]{\textwidth}
\centering
\includegraphics[width=0.18\linewidth]{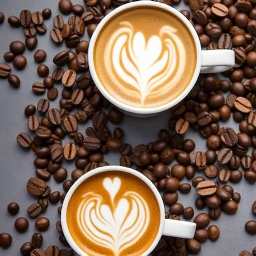}\hfill
\includegraphics[width=0.18\linewidth]{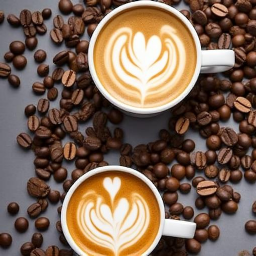}\hfill
\includegraphics[width=0.18\linewidth]{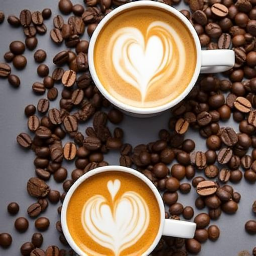}\hfill
\includegraphics[width=0.18\linewidth]{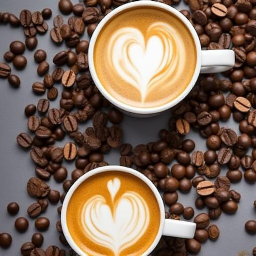}\hfill
\includegraphics[width=0.18\linewidth]{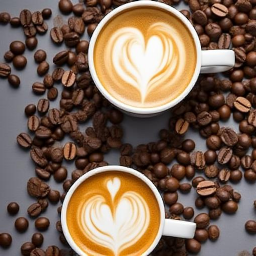}

\vspace{0.5mm}

{\scriptsize\itshape
\deltext{Two cups of coffee with a leaf design on the top} \addtext{Two cups of coffee}, coffee beans.}
\end{minipage}

\vfill

% ============================================================
% Row 2: Case 507
% ============================================================
\begin{minipage}[t]{\textwidth}
\centering
\includegraphics[width=0.18\linewidth]{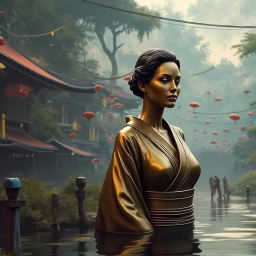}\hfill
\includegraphics[width=0.18\linewidth]{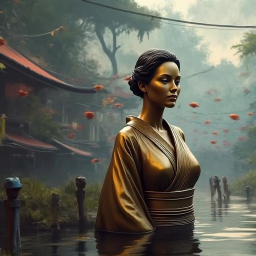}\hfill
\includegraphics[width=0.18\linewidth]{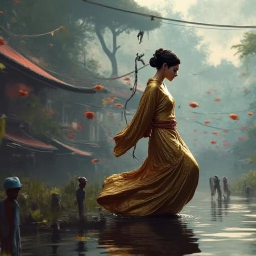}\hfill
\includegraphics[width=0.18\linewidth]{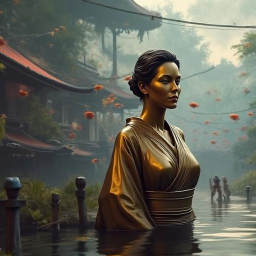}\hfill
\includegraphics[width=0.18\linewidth]{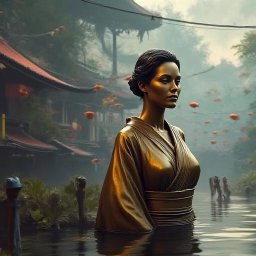}

\vspace{0.5mm}

{\scriptsize\itshape
A \deltext{woman} \addtext{golden woman sculpture} in a kimono standing in a river.}
\end{minipage}

\vfill

% ============================================================
% Row 3: Case 564
% ============================================================
\begin{minipage}[t]{\textwidth}
\centering
\includegraphics[width=0.18\linewidth]{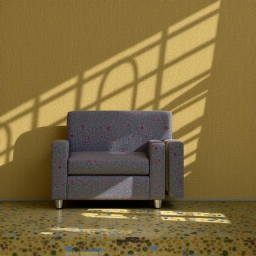}\hfill
\includegraphics[width=0.18\linewidth]{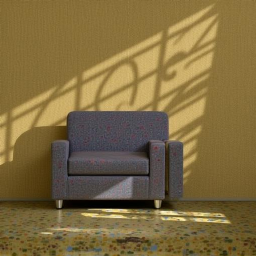}\hfill
\includegraphics[width=0.18\linewidth]{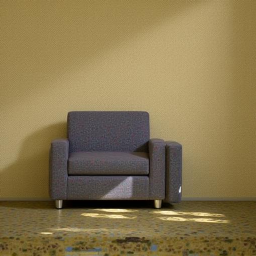}\hfill
\includegraphics[width=0.18\linewidth]{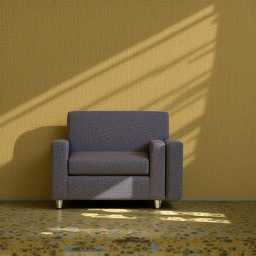}\hfill
\includegraphics[width=0.18\linewidth]{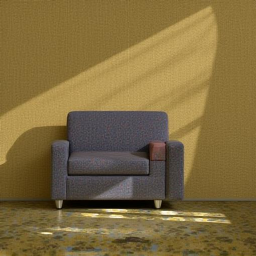}

\vspace{0.5mm}

{\scriptsize\itshape
A chair sits in front of a wall with a \deltext{floral} \addtext{spot} pattern.}
\end{minipage}

\vfill

% ============================================================
% Row 4: Case 578
% ============================================================
\begin{minipage}[t]{\textwidth}
\centering
\includegraphics[width=0.18\linewidth]{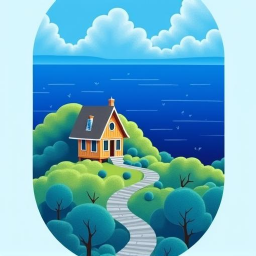}\hfill
\includegraphics[width=0.18\linewidth]{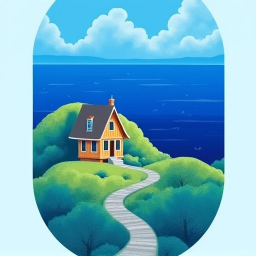}\hfill
\includegraphics[width=0.18\linewidth]{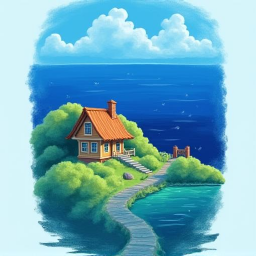}\hfill
\includegraphics[width=0.18\linewidth]{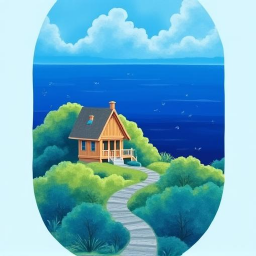}\hfill
\includegraphics[width=0.18\linewidth]{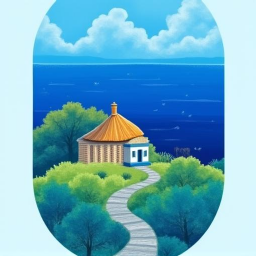}

\vspace{0.5mm}

{\scriptsize\itshape
A blue and green illustration of a house in a \deltext{hill} \addtext{sea}.}
\end{minipage}

\vfill

% ============================================================
% Row 5: Case 593
% ============================================================
\begin{minipage}[t]{\textwidth}
\centering
\includegraphics[width=0.18\linewidth]{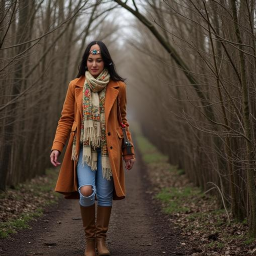}\hfill
\includegraphics[width=0.18\linewidth]{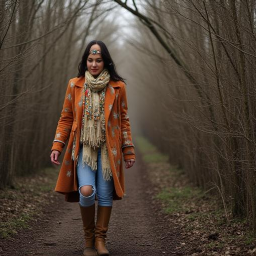}\hfill
\includegraphics[width=0.18\linewidth]{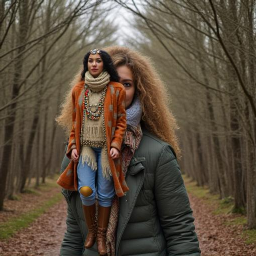}\hfill
\includegraphics[width=0.18\linewidth]{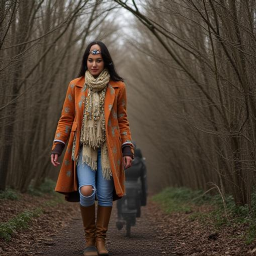}\hfill
\includegraphics[width=0.18\linewidth]{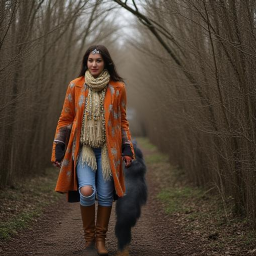}

\vspace{0.5mm}

{\scriptsize\itshape
A woman in a scarf and coat walking down a \deltext{cobblestone street} \addtext{thick forest}.}
\end{minipage}

\vfill

% ============================================================
% Row 6: Case 601
% ============================================================
\begin{minipage}[t]{\textwidth}
\centering
\includegraphics[width=0.18\linewidth]{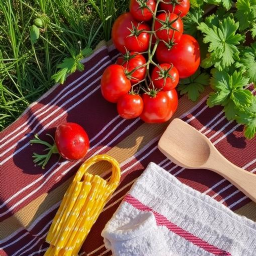}\hfill
\includegraphics[width=0.18\linewidth]{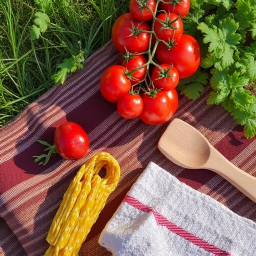}\hfill
\includegraphics[width=0.18\linewidth]{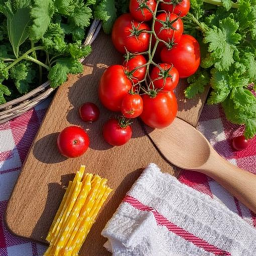}\hfill
\includegraphics[width=0.18\linewidth]{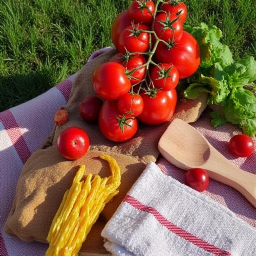}\hfill
\includegraphics[width=0.18\linewidth]{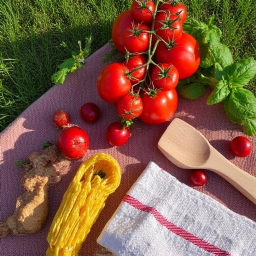}

\vspace{0.5mm}

{\scriptsize\itshape
Italian food ingredients on a \deltext{wooden table} \addtext{picnic blanket}.}
\end{minipage}

\end{minipage}
\end{figure*}
% Compact two-page layout: 8 cases per page, 6 methods per row.
% Requires the original image PDFs and existing deltext/addtext definitions.
% Requires: \usepackage{graphicx}
% This snippet also assumes that \deltext and \addtext are defined.

% ============================================================
% Page 1
% ============================================================
\begin{figure*}[p]
\centering
\begin{minipage}{\textwidth}
\centering

% Method names -- shown once per page
\makebox[0.164\linewidth][c]{\fontsize{9}{10}\selectfont Source}\hfill%
\makebox[0.164\linewidth][c]{\fontsize{9}{10}\selectfont\textbf{DARTCache}}\hfill%
\makebox[0.164\linewidth][c]{\fontsize{9}{10}\selectfont EEdit}\hfill%
\makebox[0.164\linewidth][c]{\fontsize{9}{10}\selectfont StableFlow}\hfill%
\makebox[0.164\linewidth][c]{\fontsize{9}{10}\selectfont FlowEdit}\hfill%
\makebox[0.164\linewidth][c]{\fontsize{9}{10}\selectfont UniEdit-Flow}

\par\vspace{0.6mm}

% Case 924000000006
\begin{minipage}[t]{\textwidth}
\centering
\includegraphics[width=0.164\linewidth,height=0.100\textheight,keepaspectratio]{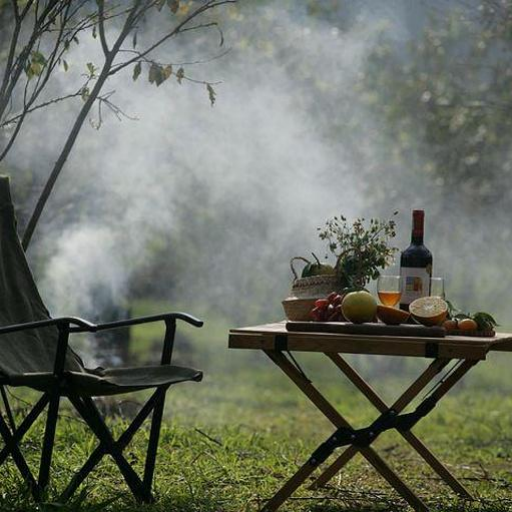}\hfill%
\includegraphics[width=0.164\linewidth,height=0.100\textheight,keepaspectratio]{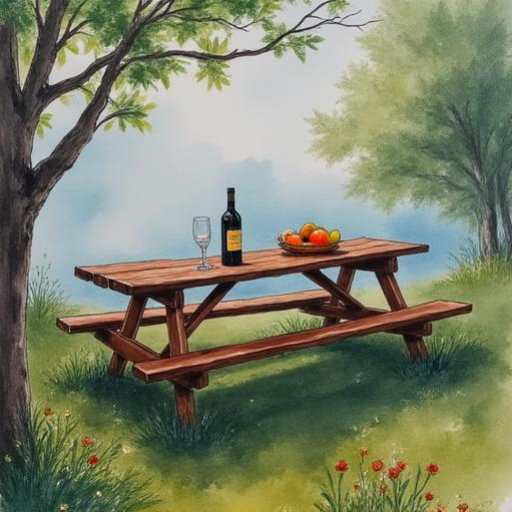}\hfill%
\includegraphics[width=0.164\linewidth,height=0.100\textheight,keepaspectratio]{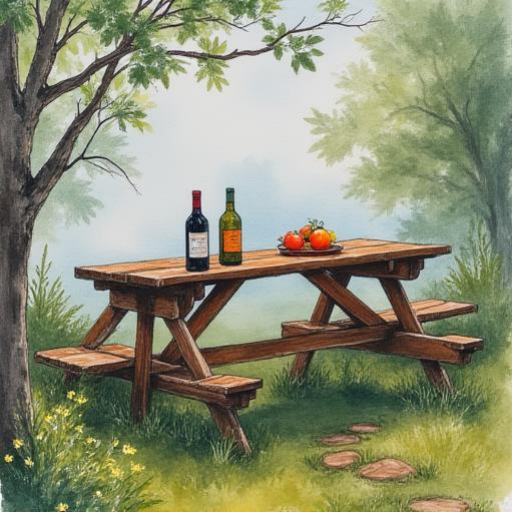}\hfill%
\includegraphics[width=0.164\linewidth,height=0.100\textheight,keepaspectratio]{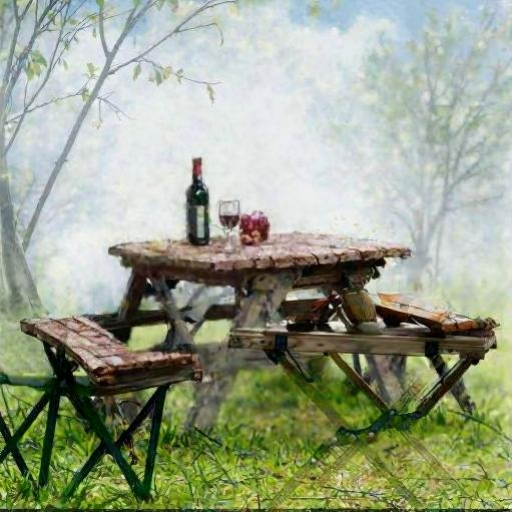}\hfill%
\includegraphics[width=0.164\linewidth,height=0.100\textheight,keepaspectratio]{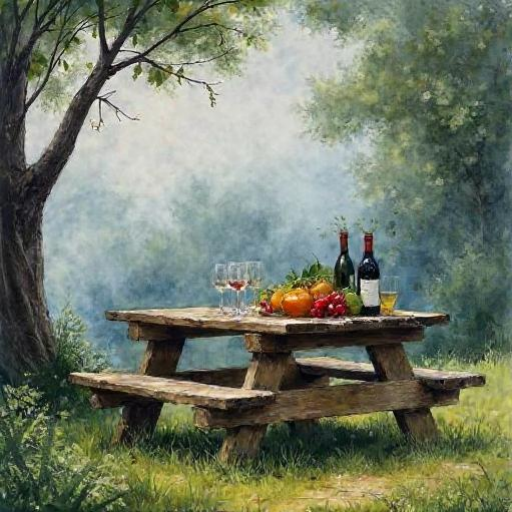}\hfill%
\includegraphics[width=0.164\linewidth,height=0.100\textheight,keepaspectratio]{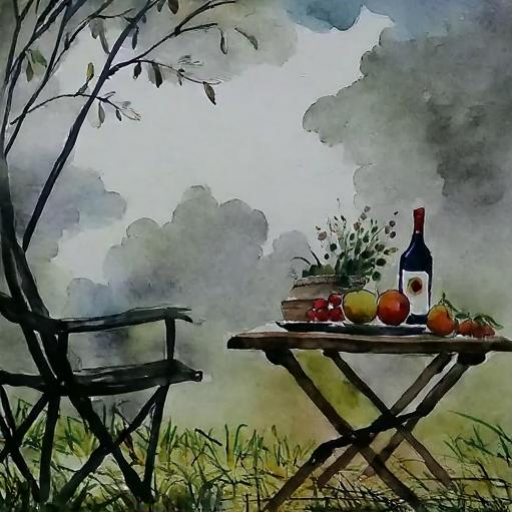}

\par\vspace{0.4mm}

{\fontsize{9}{10}\selectfont\itshape
\addtext{Watercolor of} a picnic table with a bottle of wine and fruit on it.\par}
\end{minipage}

\par\vspace{1mm}

% Case 211000000004
\begin{minipage}[t]{\textwidth}
\centering
\includegraphics[width=0.164\linewidth,height=0.100\textheight,keepaspectratio]{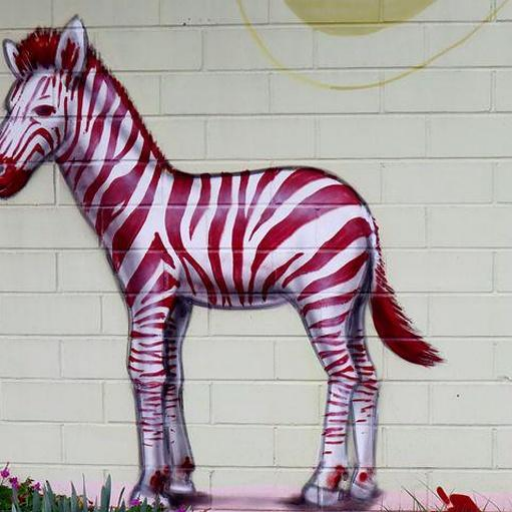}\hfill%
\includegraphics[width=0.164\linewidth,height=0.100\textheight,keepaspectratio]{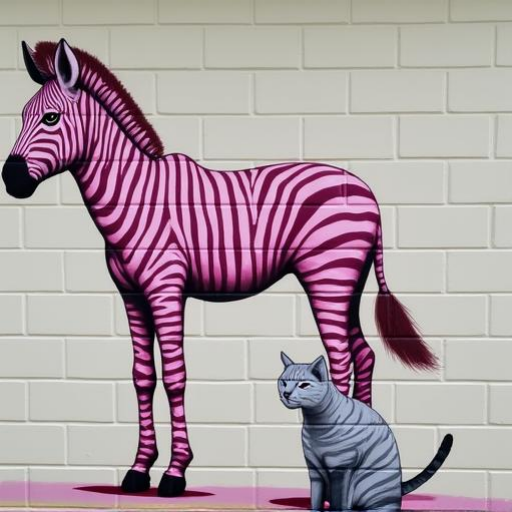}\hfill%
\includegraphics[width=0.164\linewidth,height=0.100\textheight,keepaspectratio]{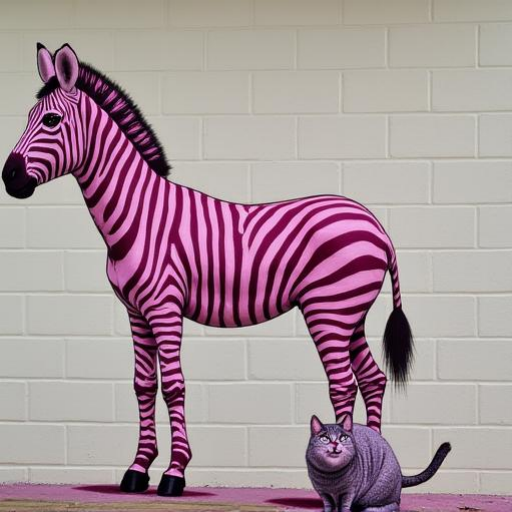}\hfill%
\includegraphics[width=0.164\linewidth,height=0.100\textheight,keepaspectratio]{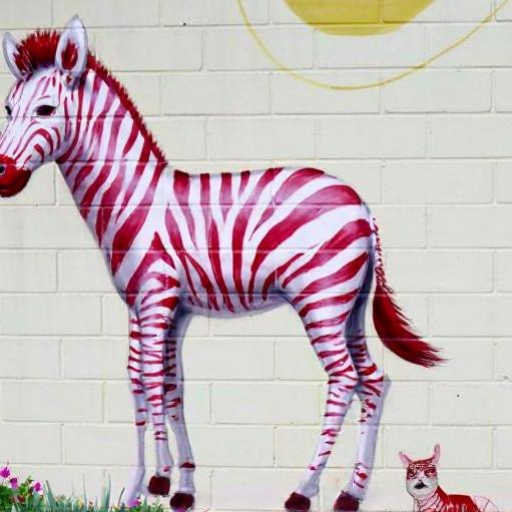}\hfill%
\includegraphics[width=0.164\linewidth,height=0.100\textheight,keepaspectratio]{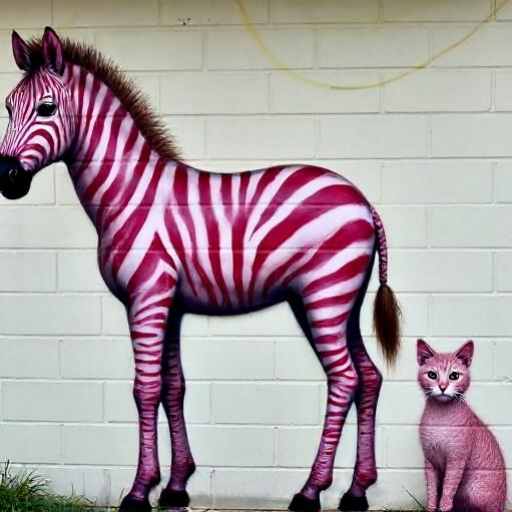}\hfill%
\includegraphics[width=0.164\linewidth,height=0.100\textheight,keepaspectratio]{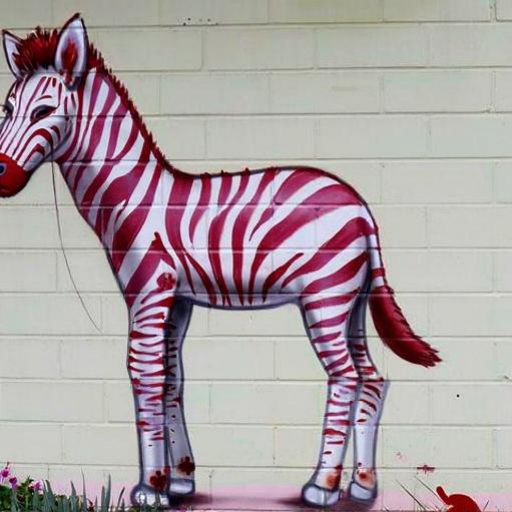}

\par\vspace{0.4mm}

{\fontsize{9}{10}\selectfont\itshape
A pink zebra \addtext{and a cat} painted on a wall.\par}
\end{minipage}

\par\vspace{1mm}

% Case 213000000009
\begin{minipage}[t]{\textwidth}
\centering
\includegraphics[width=0.164\linewidth,height=0.100\textheight,keepaspectratio]{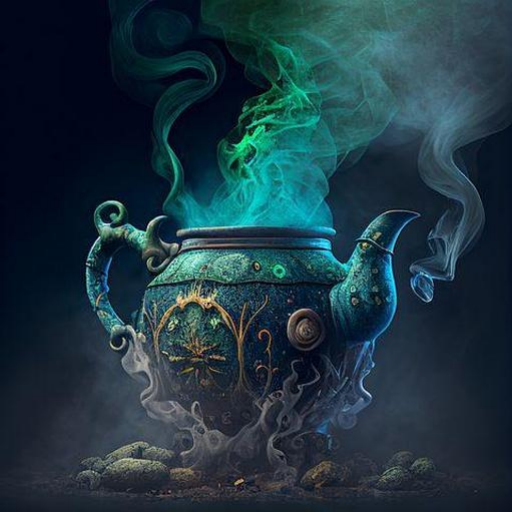}\hfill%
\includegraphics[width=0.164\linewidth,height=0.100\textheight,keepaspectratio]{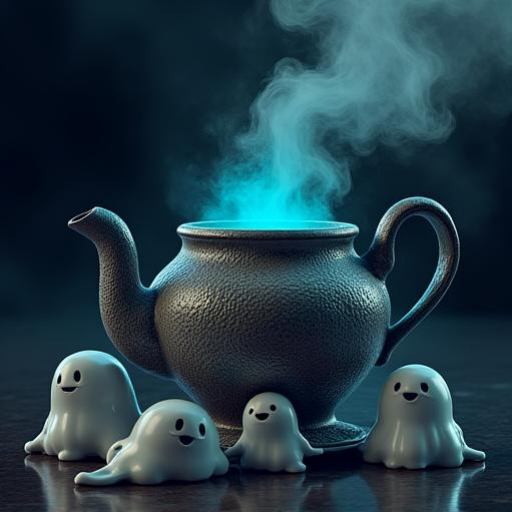}\hfill%
\includegraphics[width=0.164\linewidth,height=0.100\textheight,keepaspectratio]{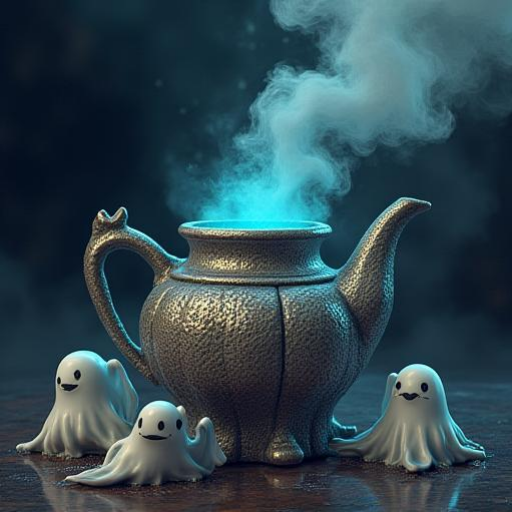}\hfill%
\includegraphics[width=0.164\linewidth,height=0.100\textheight,keepaspectratio]{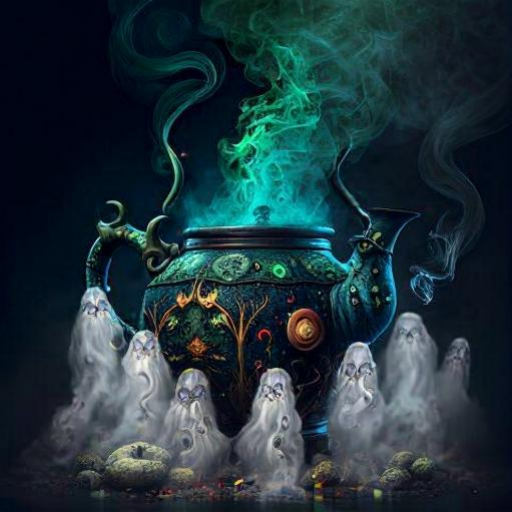}\hfill%
\includegraphics[width=0.164\linewidth,height=0.100\textheight,keepaspectratio]{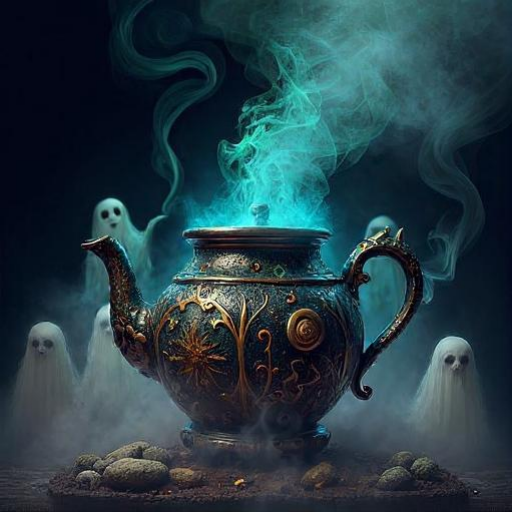}\hfill%
\includegraphics[width=0.164\linewidth,height=0.100\textheight,keepaspectratio]{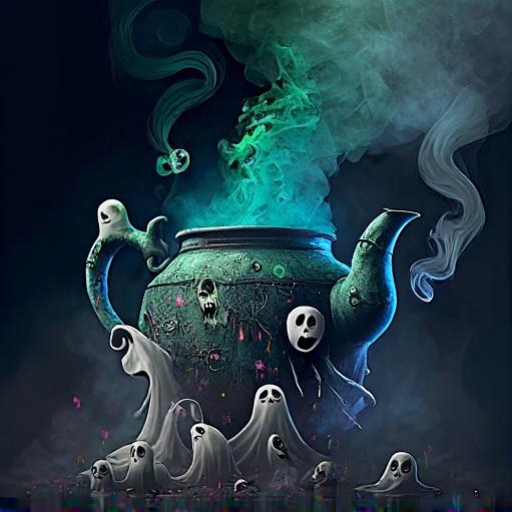}

\par\vspace{0.4mm}

{\fontsize{9}{10}\selectfont\itshape
A teapot \addtext{surrounded by ghosts} with smoke coming out of it.\par}
\end{minipage}

\par\vspace{1mm}

% Case 211000000000
\begin{minipage}[t]{\textwidth}
\centering
\includegraphics[width=0.164\linewidth,height=0.100\textheight,keepaspectratio]{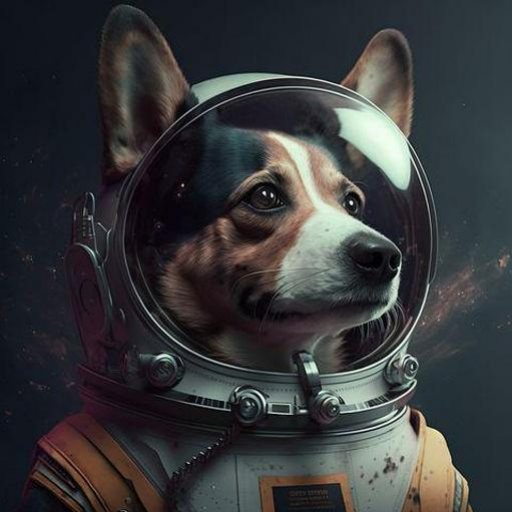}\hfill%
\includegraphics[width=0.164\linewidth,height=0.100\textheight,keepaspectratio]{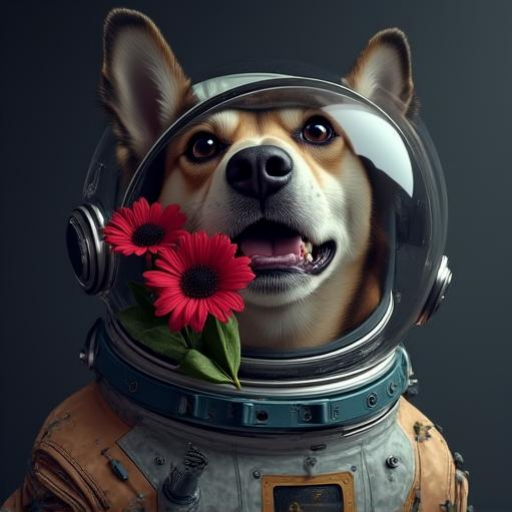}\hfill%
\includegraphics[width=0.164\linewidth,height=0.100\textheight,keepaspectratio]{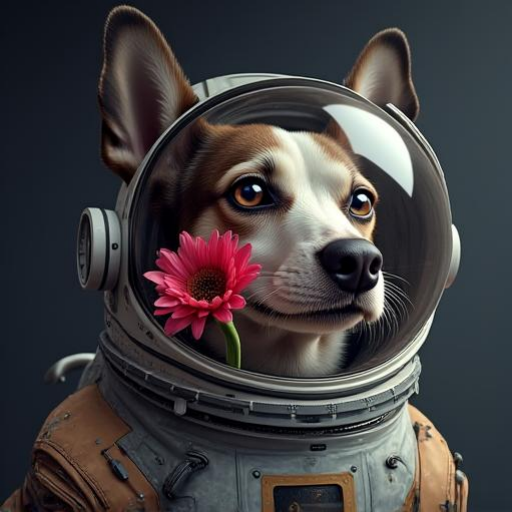}\hfill%
\includegraphics[width=0.164\linewidth,height=0.100\textheight,keepaspectratio]{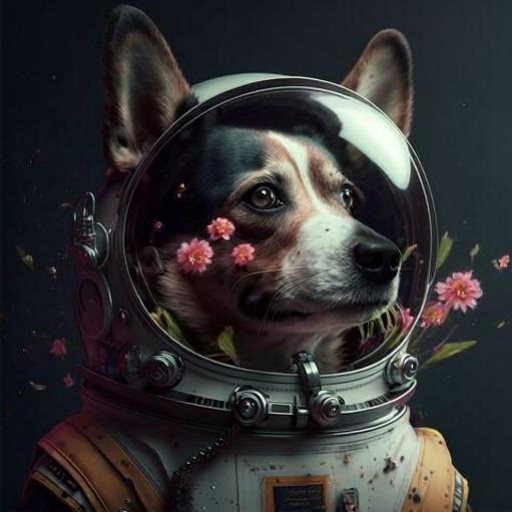}\hfill%
\includegraphics[width=0.164\linewidth,height=0.100\textheight,keepaspectratio]{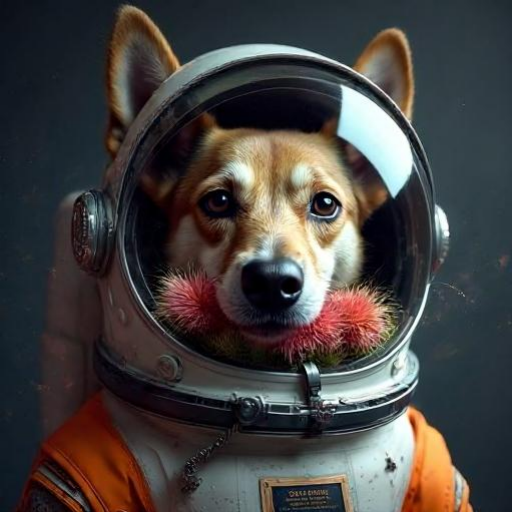}\hfill%
\includegraphics[width=0.164\linewidth,height=0.100\textheight,keepaspectratio]{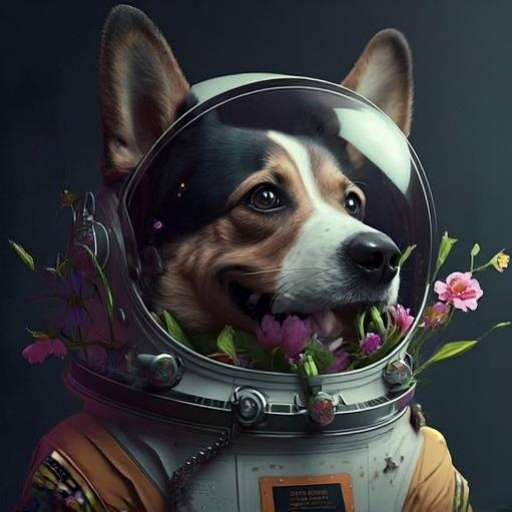}

\par\vspace{0.4mm}

{\fontsize{9}{10}\selectfont\itshape
A dog wearing a space suit \addtext{with flowers in its mouth}.\par}
\end{minipage}

\par\vspace{1mm}

% Case 123000000006
\begin{minipage}[t]{\textwidth}
\centering
\includegraphics[width=0.164\linewidth,height=0.100\textheight,keepaspectratio]{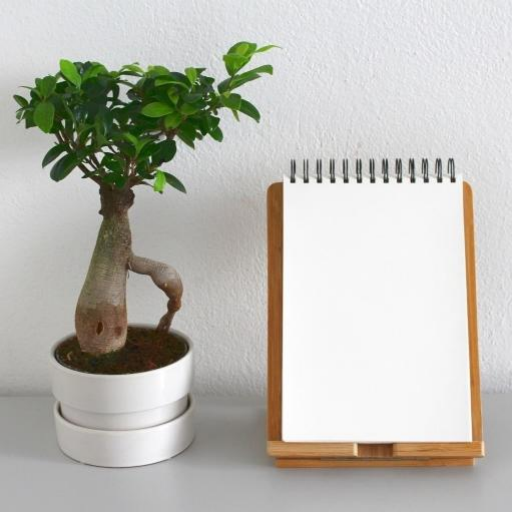}\hfill%
\includegraphics[width=0.164\linewidth,height=0.100\textheight,keepaspectratio]{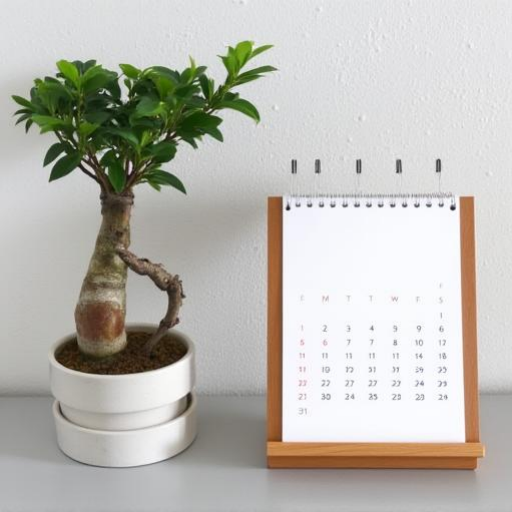}\hfill%
\includegraphics[width=0.164\linewidth,height=0.100\textheight,keepaspectratio]{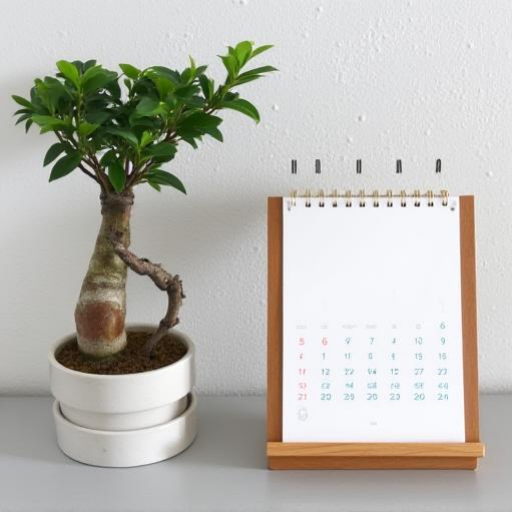}\hfill%
\includegraphics[width=0.164\linewidth,height=0.100\textheight,keepaspectratio]{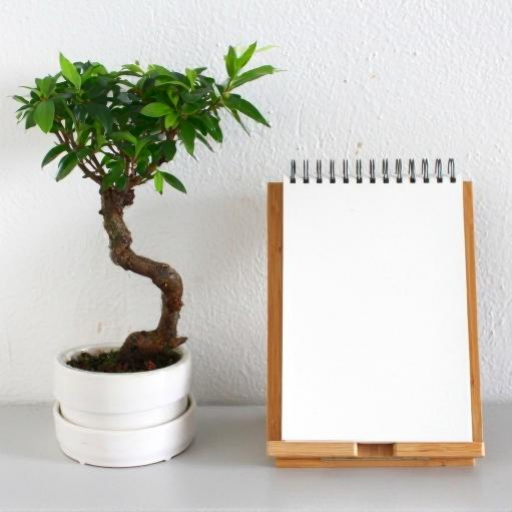}\hfill%
\includegraphics[width=0.164\linewidth,height=0.100\textheight,keepaspectratio]{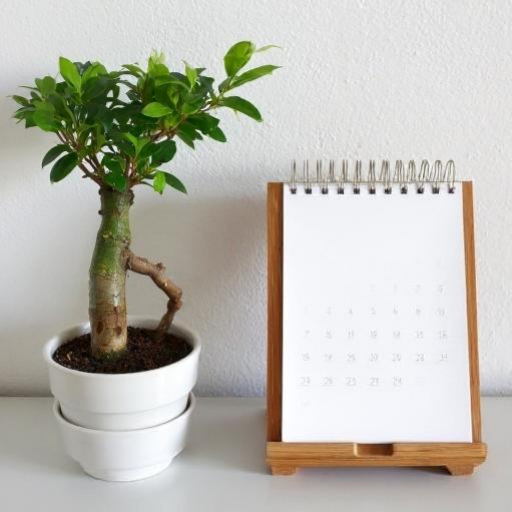}\hfill%
\includegraphics[width=0.164\linewidth,height=0.100\textheight,keepaspectratio]{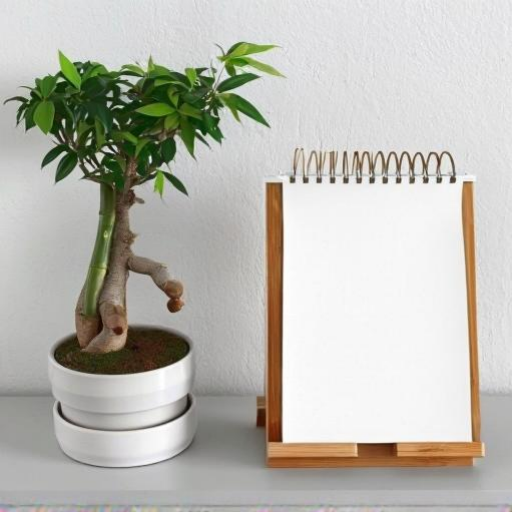}

\par\vspace{0.4mm}

{\fontsize{9}{10}\selectfont\itshape
Bamboo bonsai plant and \deltext{notebook} \addtext{calendar} on a white table.\par}
\end{minipage}

\par\vspace{1mm}

% Case 000000000020
\begin{minipage}[t]{\textwidth}
\centering
\includegraphics[width=0.164\linewidth,height=0.100\textheight,keepaspectratio]{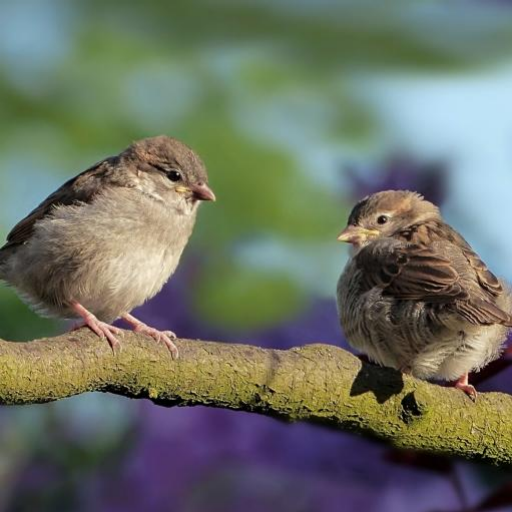}\hfill%
\includegraphics[width=0.164\linewidth,height=0.100\textheight,keepaspectratio]{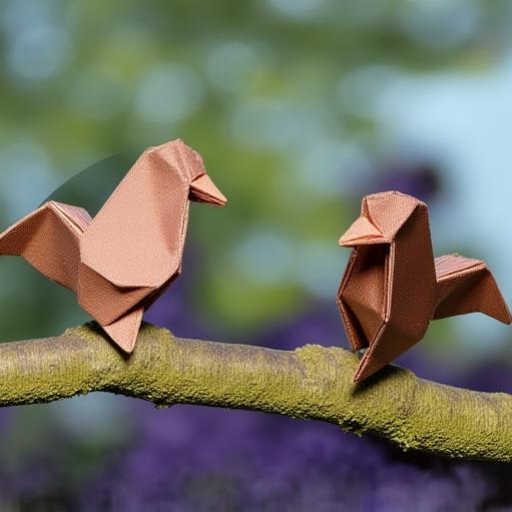}\hfill%
\includegraphics[width=0.164\linewidth,height=0.100\textheight,keepaspectratio]{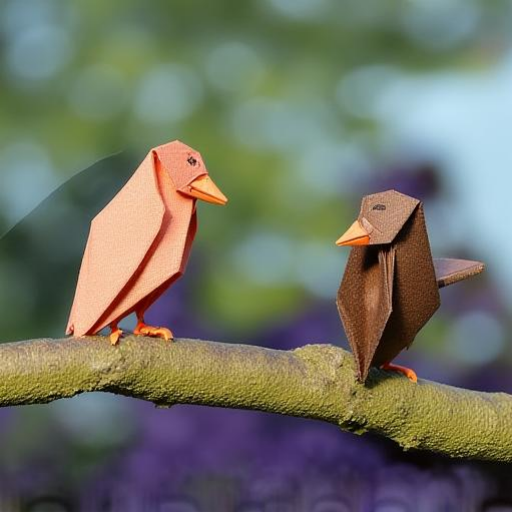}\hfill%
\includegraphics[width=0.164\linewidth,height=0.100\textheight,keepaspectratio]{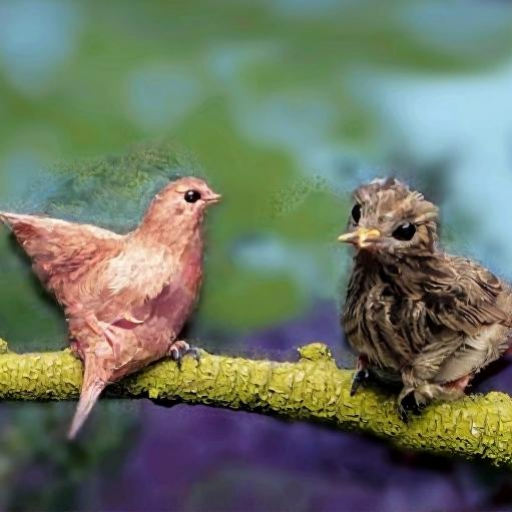}\hfill%
\includegraphics[width=0.164\linewidth,height=0.100\textheight,keepaspectratio]{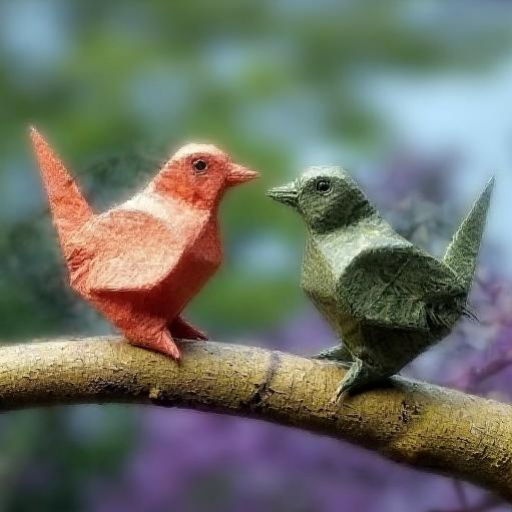}\hfill%
\includegraphics[width=0.164\linewidth,height=0.100\textheight,keepaspectratio]{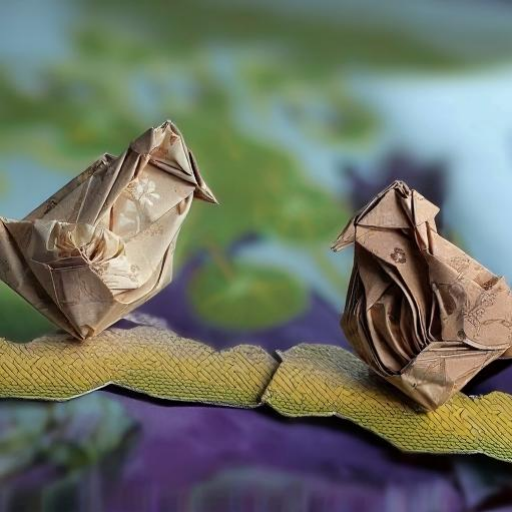}

\par\vspace{0.4mm}

{\fontsize{9}{10}\selectfont\itshape
Two \addtext{origami} birds sitting on a branch.\par}
\end{minipage}

\par\vspace{1mm}

% Case 000000000033
\begin{minipage}[t]{\textwidth}
\centering
\includegraphics[width=0.164\linewidth,height=0.100\textheight,keepaspectratio]{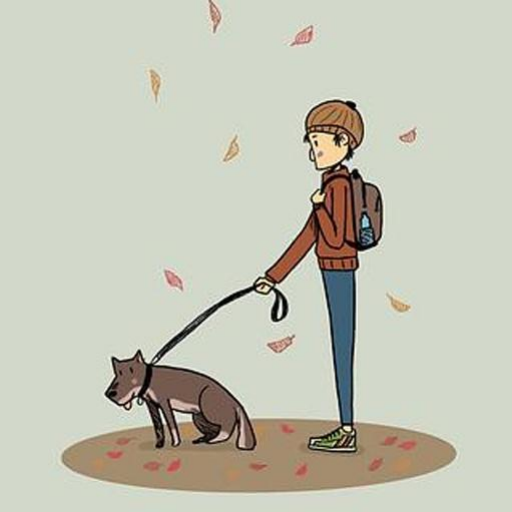}\hfill%
\includegraphics[width=0.164\linewidth,height=0.100\textheight,keepaspectratio]{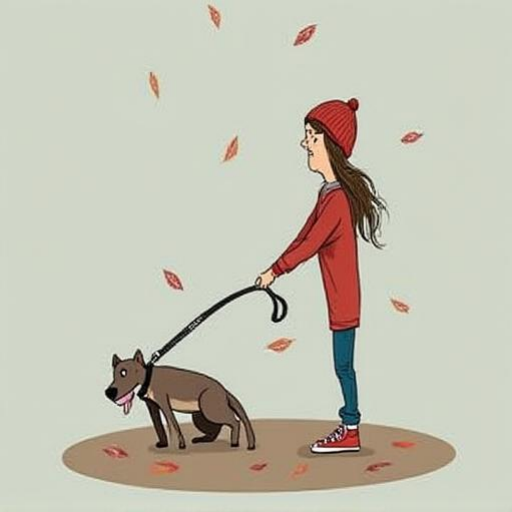}\hfill%
\includegraphics[width=0.164\linewidth,height=0.100\textheight,keepaspectratio]{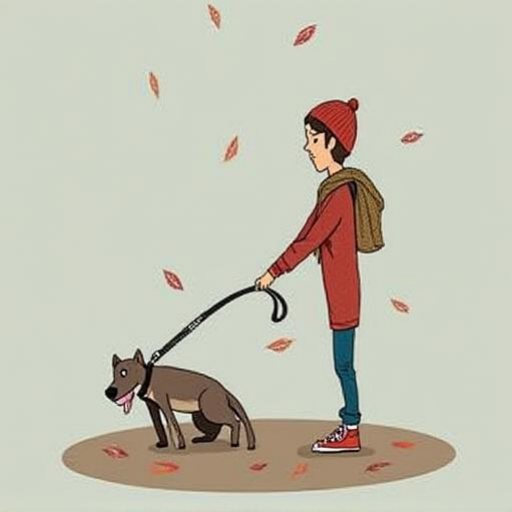}\hfill%
\includegraphics[width=0.164\linewidth,height=0.100\textheight,keepaspectratio]{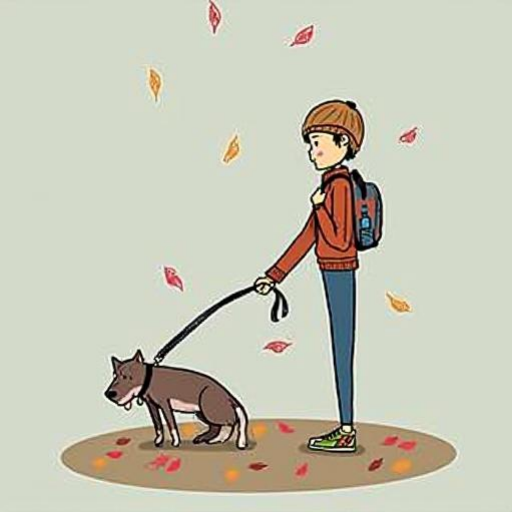}\hfill%
\includegraphics[width=0.164\linewidth,height=0.100\textheight,keepaspectratio]{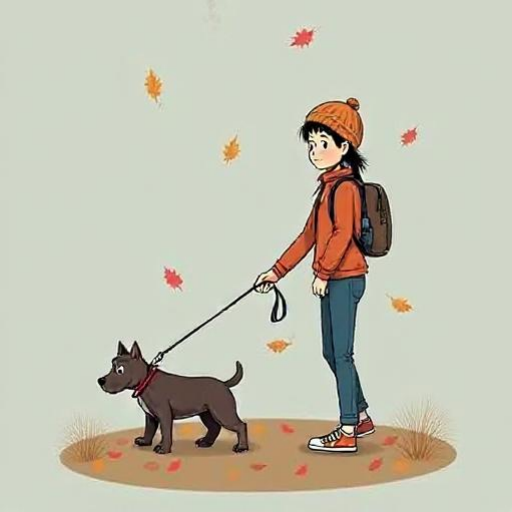}\hfill%
\includegraphics[width=0.164\linewidth,height=0.100\textheight,keepaspectratio]{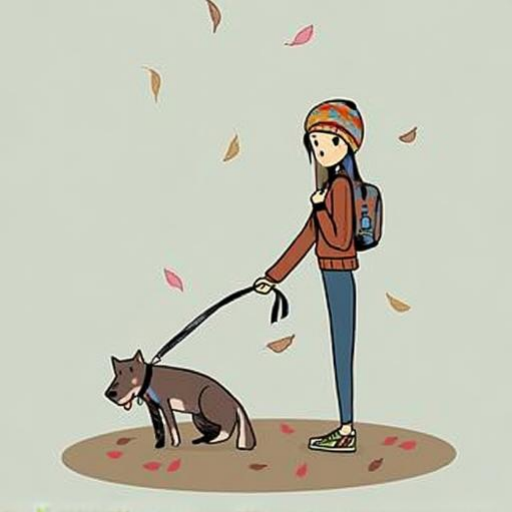}

\par\vspace{0.4mm}

{\fontsize{9}{10}\selectfont\itshape
A cartoon of a \deltext{boy} \addtext{girl} walking their dog in autumn.\par}
\end{minipage}

\par\vspace{1mm}

% Case 124000000003
\begin{minipage}[t]{\textwidth}
\centering
\includegraphics[width=0.164\linewidth,height=0.100\textheight,keepaspectratio]{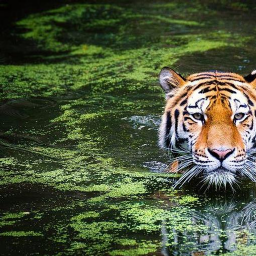}\hfill%
\includegraphics[width=0.164\linewidth,height=0.100\textheight,keepaspectratio]{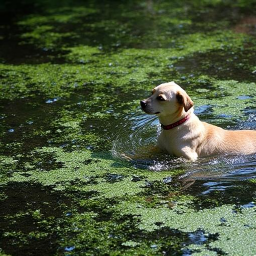}\hfill%
\includegraphics[width=0.164\linewidth,height=0.100\textheight,keepaspectratio]{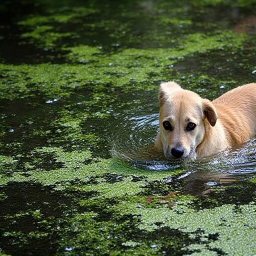}\hfill%
\includegraphics[width=0.164\linewidth,height=0.100\textheight,keepaspectratio]{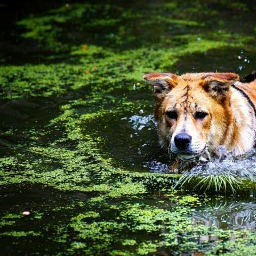}\hfill%
\includegraphics[width=0.164\linewidth,height=0.100\textheight,keepaspectratio]{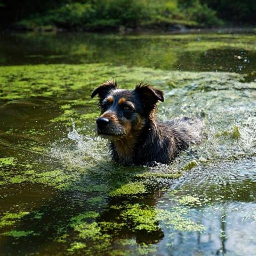}\hfill%
\includegraphics[width=0.164\linewidth,height=0.100\textheight,keepaspectratio]{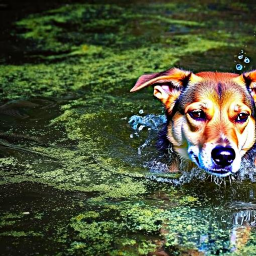}

\par\vspace{0.4mm}

{\fontsize{9}{10}\selectfont\itshape
A \deltext{tiger} \addtext{dog} swimming in a pond of green algae.\par}
\end{minipage}

\end{minipage}
\end{figure*}

\clearpage

% ============================================================
% Page 2
% ============================================================
\begin{figure*}[p]
\centering
\begin{minipage}{\textwidth}
\centering

% Method names -- shown once per page
\makebox[0.164\linewidth][c]{\fontsize{9}{10}\selectfont Source}\hfill%
\makebox[0.164\linewidth][c]{\fontsize{9}{10}\selectfont\textbf{DARTCache}}\hfill%
\makebox[0.164\linewidth][c]{\fontsize{9}{10}\selectfont EEdit}\hfill%
\makebox[0.164\linewidth][c]{\fontsize{9}{10}\selectfont StableFlow}\hfill%
\makebox[0.164\linewidth][c]{\fontsize{9}{10}\selectfont FlowEdit}\hfill%
\makebox[0.164\linewidth][c]{\fontsize{9}{10}\selectfont UniEdit-Flow}

\par\vspace{0.6mm}

% Case 000000000003
\begin{minipage}[t]{\textwidth}
\centering
\includegraphics[width=0.164\linewidth,height=0.100\textheight,keepaspectratio]{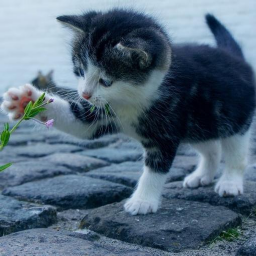}\hfill%
\includegraphics[width=0.164\linewidth,height=0.100\textheight,keepaspectratio]{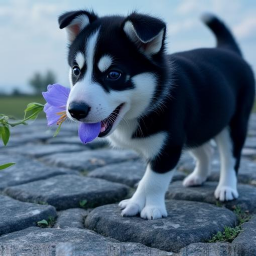}\hfill%
\includegraphics[width=0.164\linewidth,height=0.100\textheight,keepaspectratio]{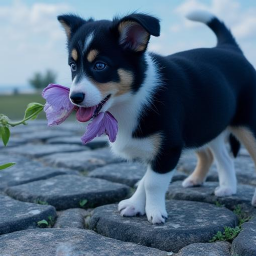}\hfill%
\includegraphics[width=0.164\linewidth,height=0.100\textheight,keepaspectratio]{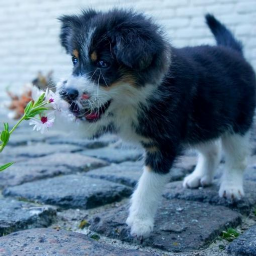}\hfill%
\includegraphics[width=0.164\linewidth,height=0.100\textheight,keepaspectratio]{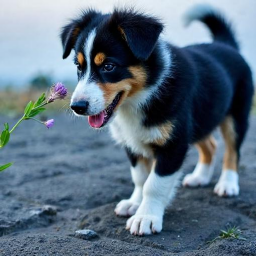}\hfill%
\includegraphics[width=0.164\linewidth,height=0.100\textheight,keepaspectratio]{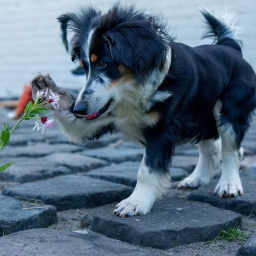}

\par\vspace{0.4mm}

{\fontsize{9}{10}\selectfont\itshape
Blue light, a black-and-white \deltext{cat} \addtext{dog} playing with a flower.\par}
\end{minipage}

\par\vspace{1mm}

% Case 000000000130
\begin{minipage}[t]{\textwidth}
\centering
\includegraphics[width=0.164\linewidth,height=0.100\textheight,keepaspectratio]{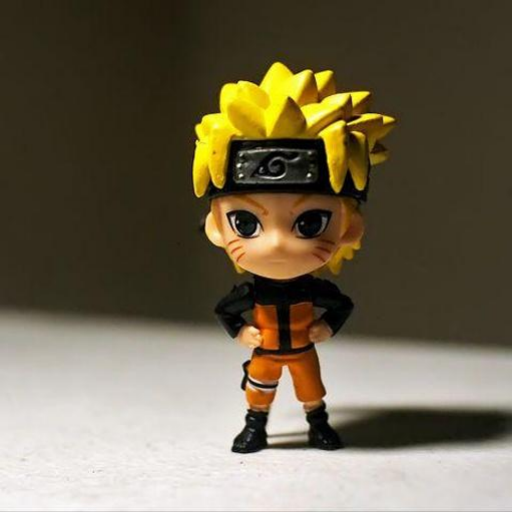}\hfill%
\includegraphics[width=0.164\linewidth,height=0.100\textheight,keepaspectratio]{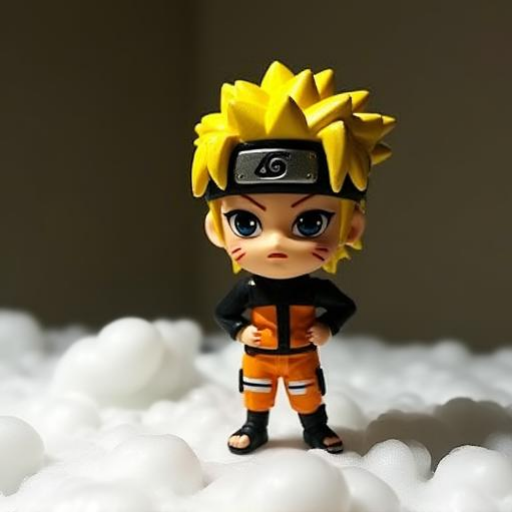}\hfill%
\includegraphics[width=0.164\linewidth,height=0.100\textheight,keepaspectratio]{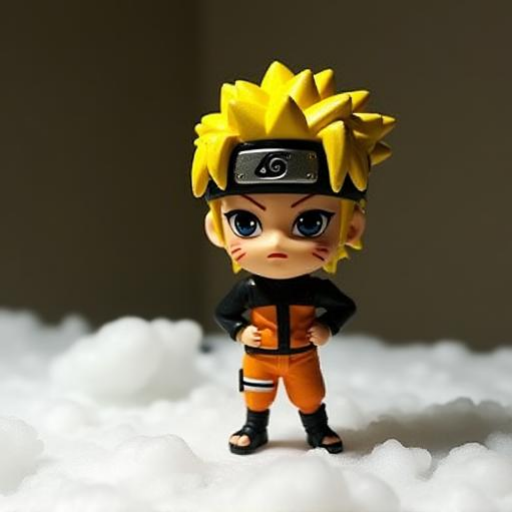}\hfill%
\includegraphics[width=0.164\linewidth,height=0.100\textheight,keepaspectratio]{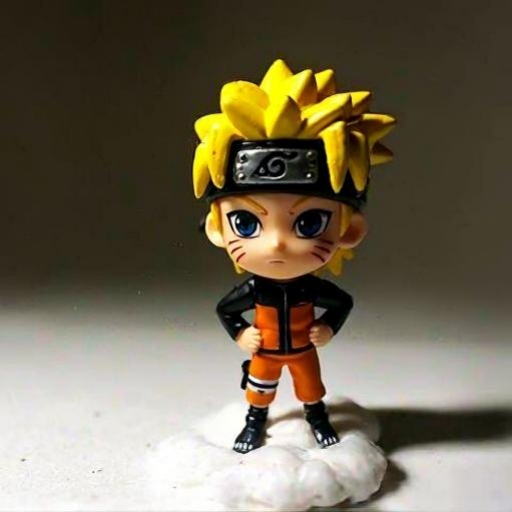}\hfill%
\includegraphics[width=0.164\linewidth,height=0.100\textheight,keepaspectratio]{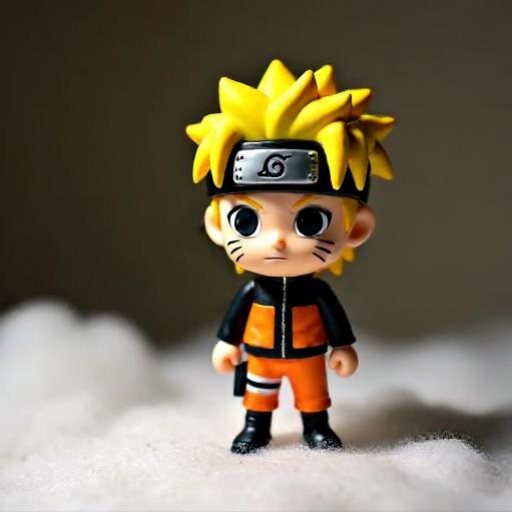}\hfill%
\includegraphics[width=0.164\linewidth,height=0.100\textheight,keepaspectratio]{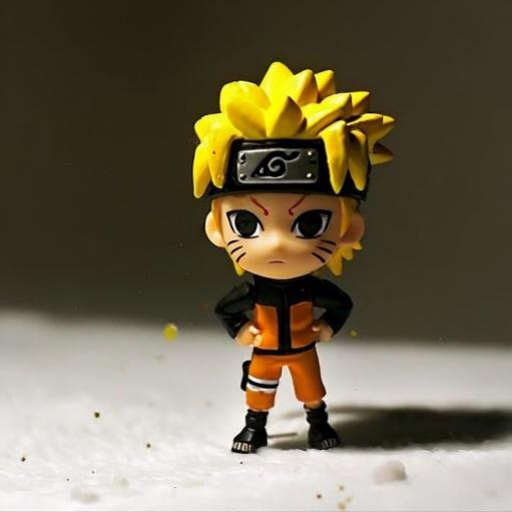}

\par\vspace{0.4mm}

{\fontsize{9}{10}\selectfont\itshape
A toy figure of Naruto standing on a \deltext{table} \addtext{cloud}.\par}
\end{minipage}

\par\vspace{1mm}

% Case 811000000008
\begin{minipage}[t]{\textwidth}
\centering
\includegraphics[width=0.164\linewidth,height=0.100\textheight,keepaspectratio]{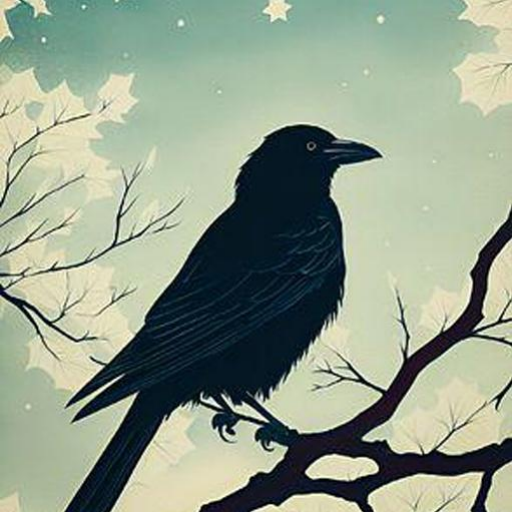}\hfill%
\includegraphics[width=0.164\linewidth,height=0.100\textheight,keepaspectratio]{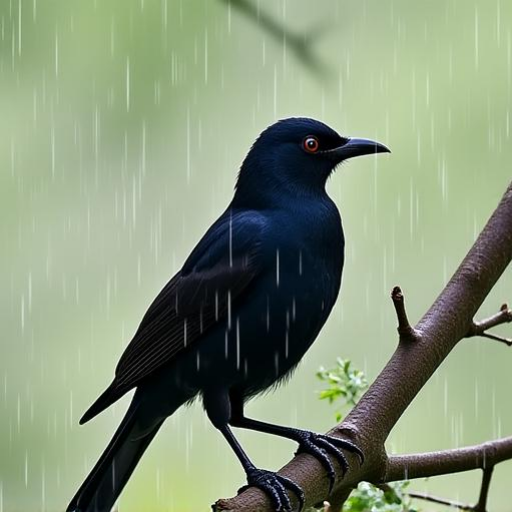}\hfill%
\includegraphics[width=0.164\linewidth,height=0.100\textheight,keepaspectratio]{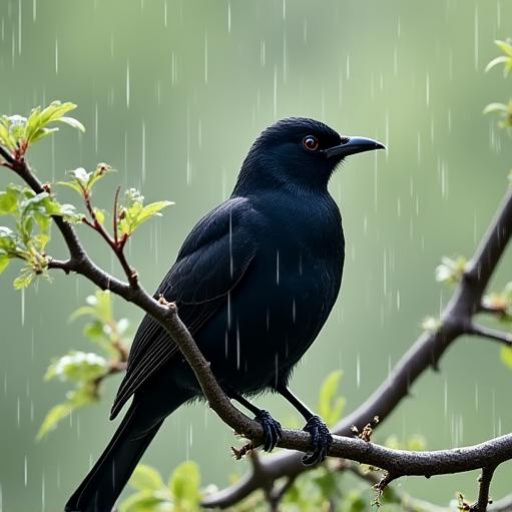}\hfill%
\includegraphics[width=0.164\linewidth,height=0.100\textheight,keepaspectratio]{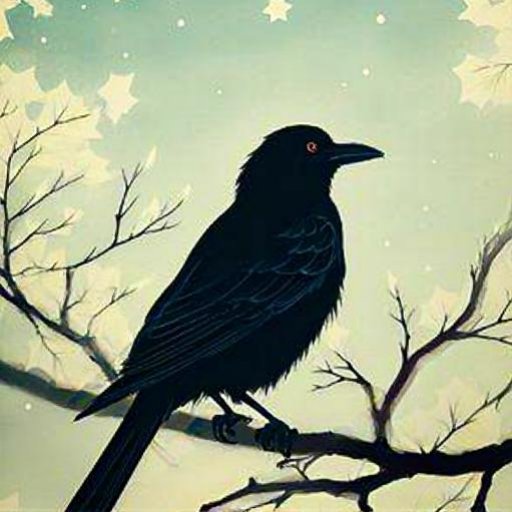}\hfill%
\includegraphics[width=0.164\linewidth,height=0.100\textheight,keepaspectratio]{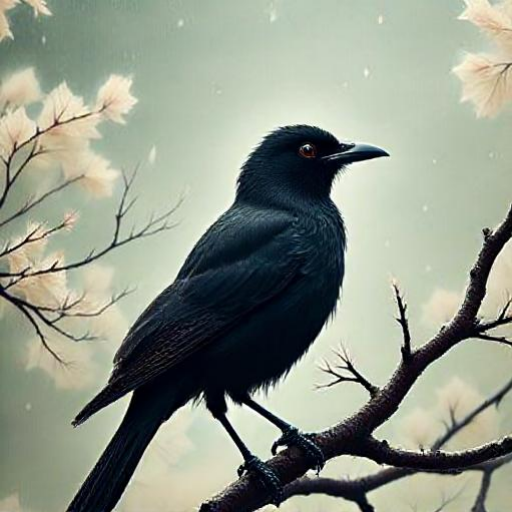}\hfill%
\includegraphics[width=0.164\linewidth,height=0.100\textheight,keepaspectratio]{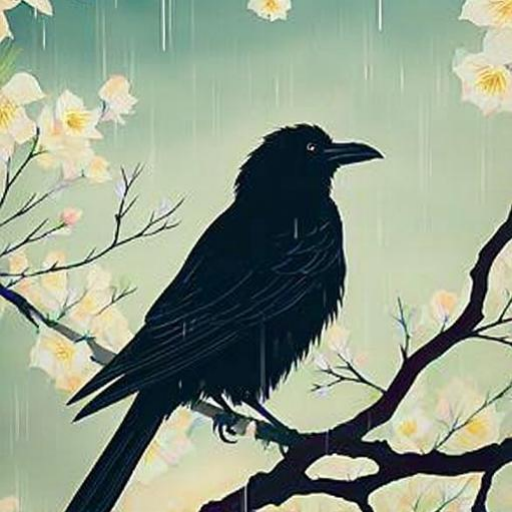}

\par\vspace{0.4mm}

{\fontsize{9}{10}\selectfont\itshape
A black bird sits on a branch \deltext{in the snow} \addtext{in the rain}.\par}
\end{minipage}

\par\vspace{1mm}

% Case 111000000001
\begin{minipage}[t]{\textwidth}
\centering
\includegraphics[width=0.164\linewidth,height=0.100\textheight,keepaspectratio]{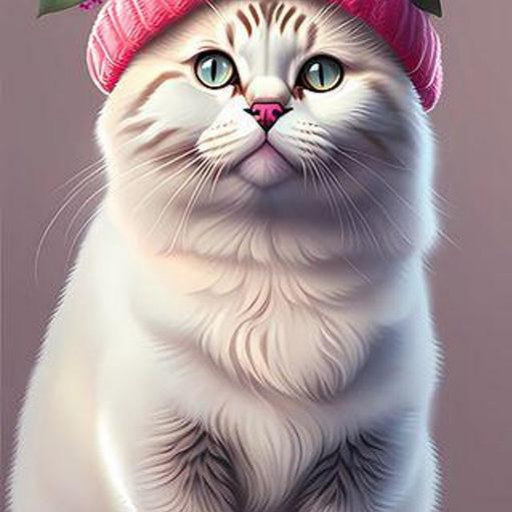}\hfill%
\includegraphics[width=0.164\linewidth,height=0.100\textheight,keepaspectratio]{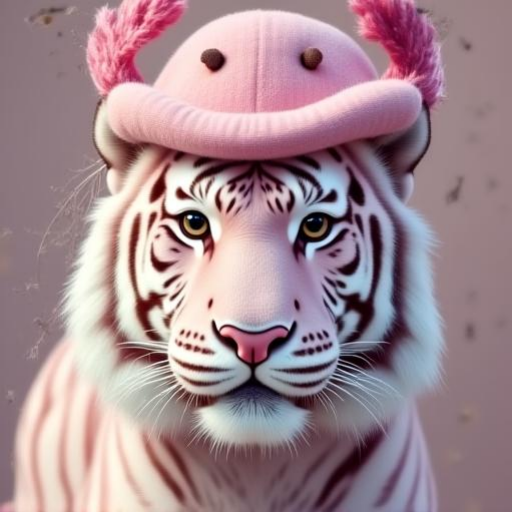}\hfill%
\includegraphics[width=0.164\linewidth,height=0.100\textheight,keepaspectratio]{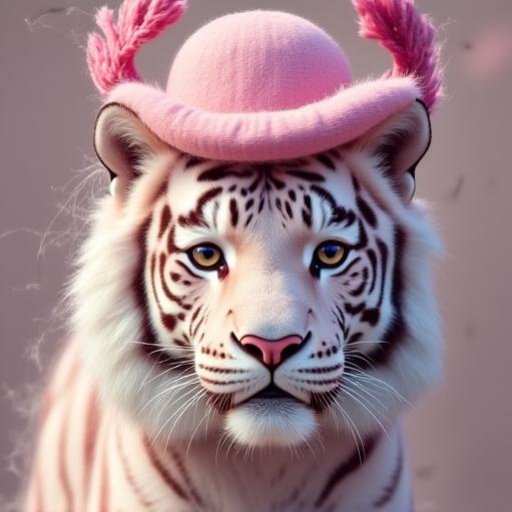}\hfill%
\includegraphics[width=0.164\linewidth,height=0.100\textheight,keepaspectratio]{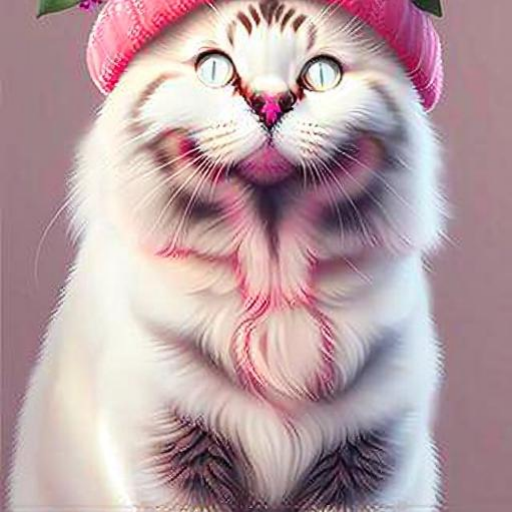}\hfill%
\includegraphics[width=0.164\linewidth,height=0.100\textheight,keepaspectratio]{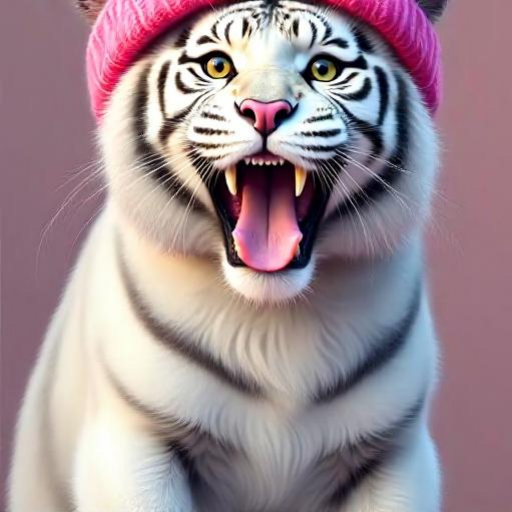}\hfill%
\includegraphics[width=0.164\linewidth,height=0.100\textheight,keepaspectratio]{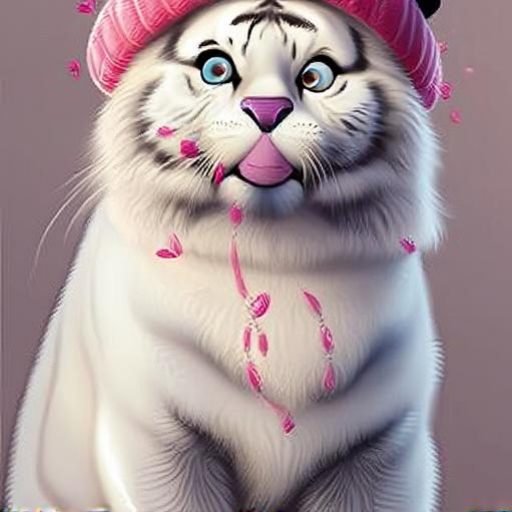}

\par\vspace{0.4mm}

{\fontsize{9}{10}\selectfont\itshape
A \deltext{cat} \addtext{tiger} wearing a pink hat.\par}
\end{minipage}

\par\vspace{1mm}

% Case 613000000002
\begin{minipage}[t]{\textwidth}
\centering
\includegraphics[width=0.164\linewidth,height=0.100\textheight,keepaspectratio]{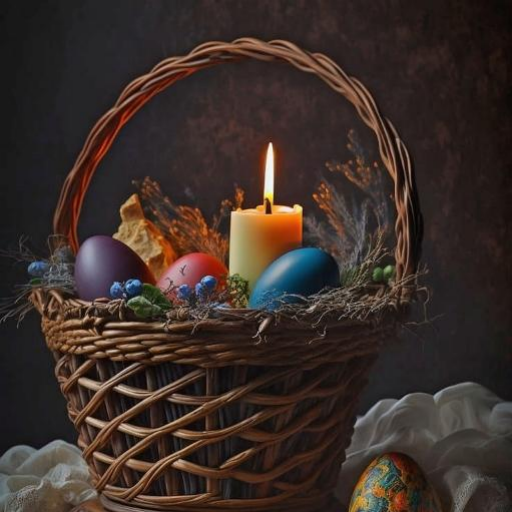}\hfill%
\includegraphics[width=0.164\linewidth,height=0.100\textheight,keepaspectratio]{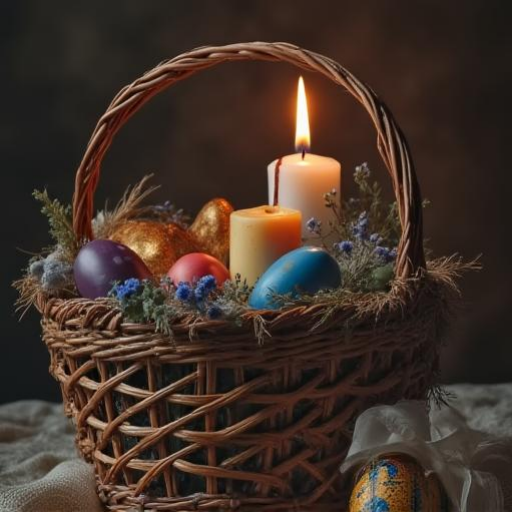}\hfill%
\includegraphics[width=0.164\linewidth,height=0.100\textheight,keepaspectratio]{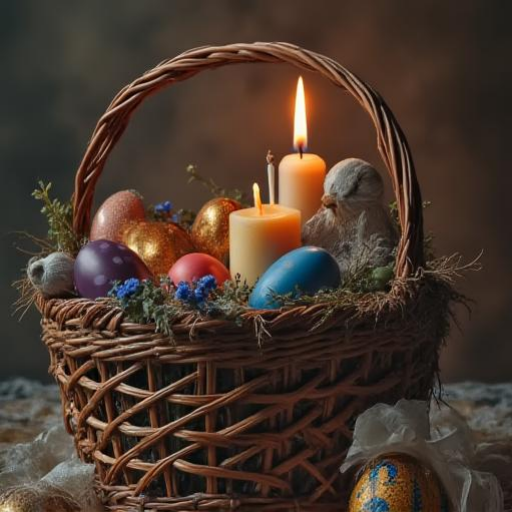}\hfill%
\includegraphics[width=0.164\linewidth,height=0.100\textheight,keepaspectratio]{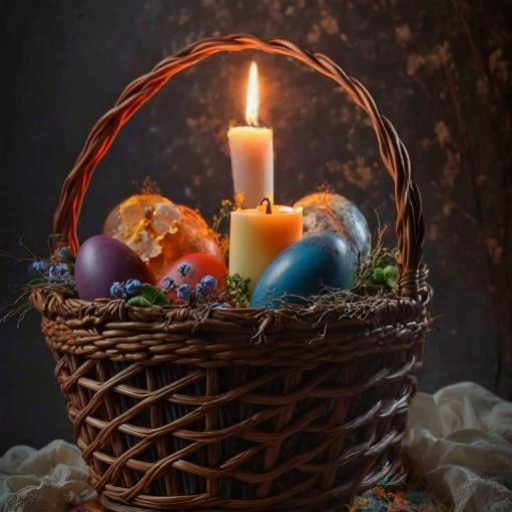}\hfill%
\includegraphics[width=0.164\linewidth,height=0.100\textheight,keepaspectratio]{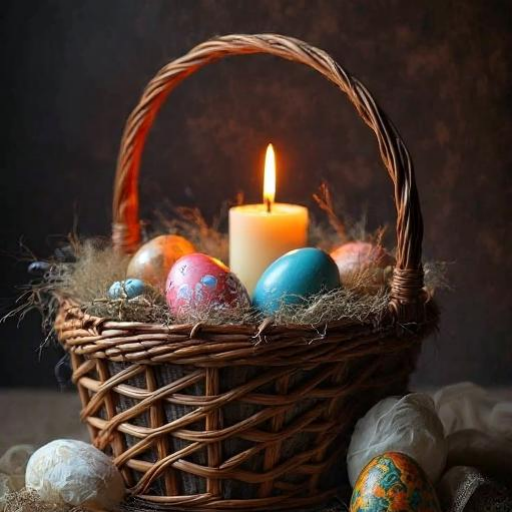}\hfill%
\includegraphics[width=0.164\linewidth,height=0.100\textheight,keepaspectratio]{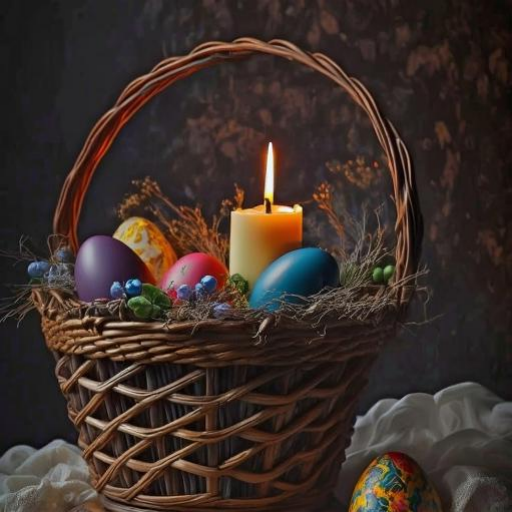}

\par\vspace{0.4mm}

{\fontsize{9}{10}\selectfont\itshape
Easter eggs, a candle, and a basket against a \deltext{dark} \addtext{bright} background.\par}
\end{minipage}

\par\vspace{1mm}

% Case 000000000132
\begin{minipage}[t]{\textwidth}
\centering
\includegraphics[width=0.164\linewidth,height=0.100\textheight,keepaspectratio]{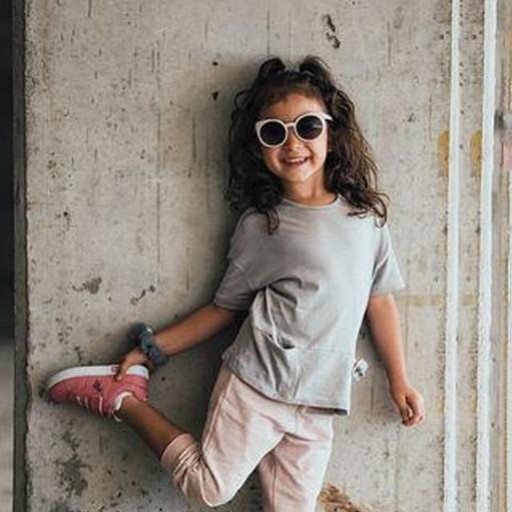}\hfill%
\includegraphics[width=0.164\linewidth,height=0.100\textheight,keepaspectratio]{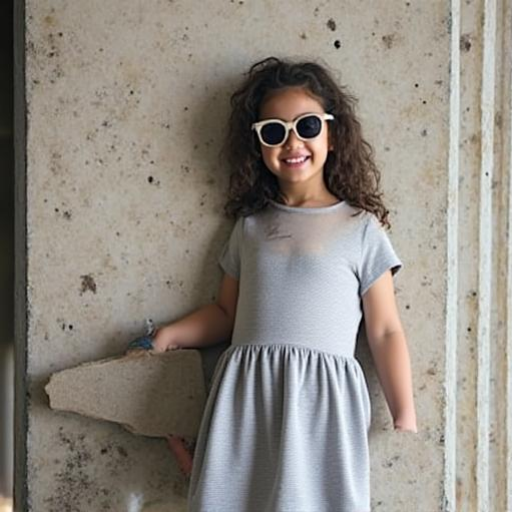}\hfill%
\includegraphics[width=0.164\linewidth,height=0.100\textheight,keepaspectratio]{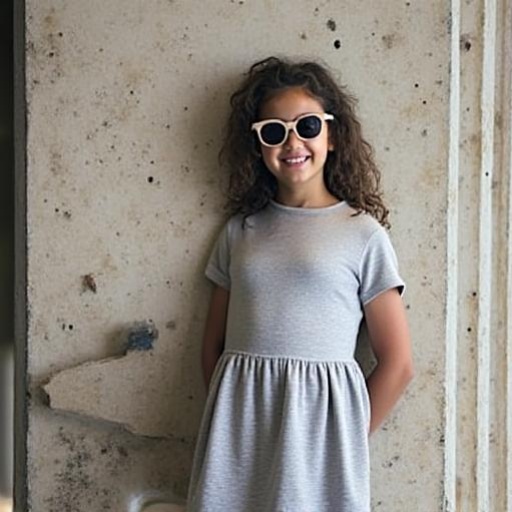}\hfill%
\includegraphics[width=0.164\linewidth,height=0.100\textheight,keepaspectratio]{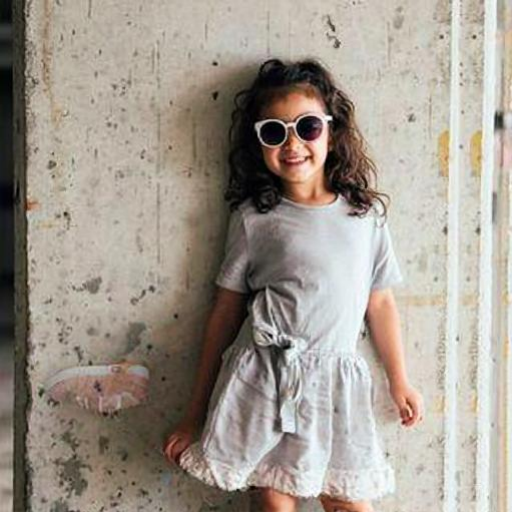}\hfill%
\includegraphics[width=0.164\linewidth,height=0.100\textheight,keepaspectratio]{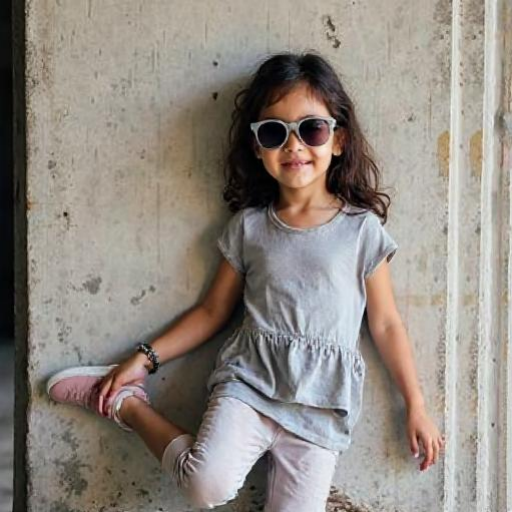}\hfill%
\includegraphics[width=0.164\linewidth,height=0.100\textheight,keepaspectratio]{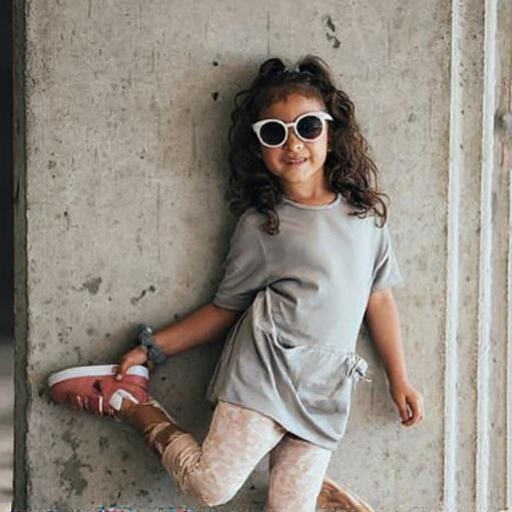}

\par\vspace{0.4mm}

{\fontsize{9}{10}\selectfont\itshape
A little girl wearing sunglasses and a gray \deltext{shirt} \addtext{dress} leaning against a wall.\par}
\end{minipage}

\par\vspace{1mm}

% Case 111000000003
\begin{minipage}[t]{\textwidth}
\centering
\includegraphics[width=0.164\linewidth,height=0.100\textheight,keepaspectratio]{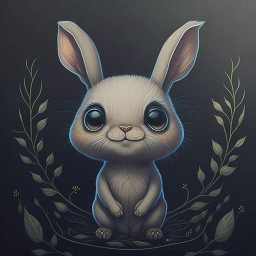}\hfill%
\includegraphics[width=0.164\linewidth,height=0.100\textheight,keepaspectratio]{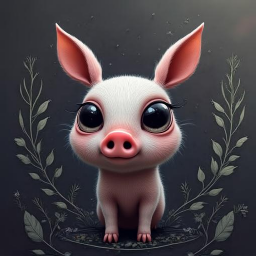}\hfill%
\includegraphics[width=0.164\linewidth,height=0.100\textheight,keepaspectratio]{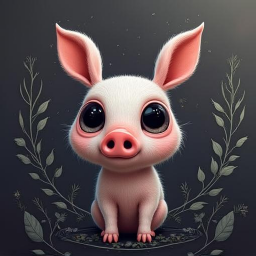}\hfill%
\includegraphics[width=0.164\linewidth,height=0.100\textheight,keepaspectratio]{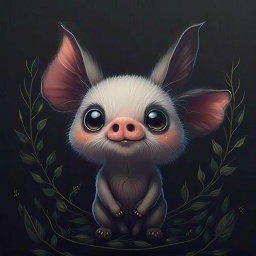}\hfill%
\includegraphics[width=0.164\linewidth,height=0.100\textheight,keepaspectratio]{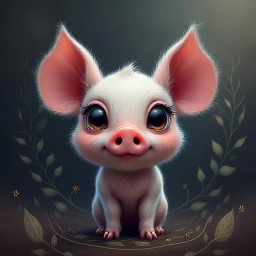}\hfill%
\includegraphics[width=0.164\linewidth,height=0.100\textheight,keepaspectratio]{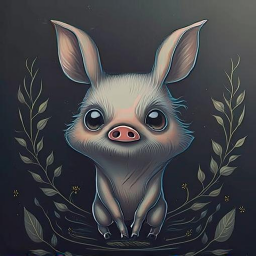}

\par\vspace{0.4mm}

{\fontsize{9}{10}\selectfont\itshape
A cute little \deltext{bunny} \addtext{pig} with big eyes.\par}
\end{minipage}

\par\vspace{1mm}

% Case 311000000005
\begin{minipage}[t]{\textwidth}
\centering
\includegraphics[width=0.164\linewidth,height=0.100\textheight,keepaspectratio]{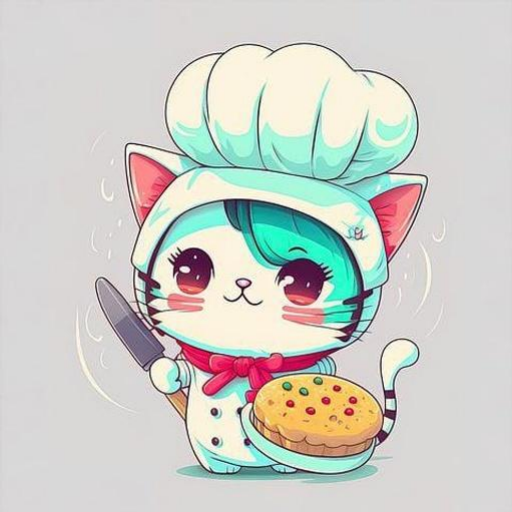}\hfill%
\includegraphics[width=0.164\linewidth,height=0.100\textheight,keepaspectratio]{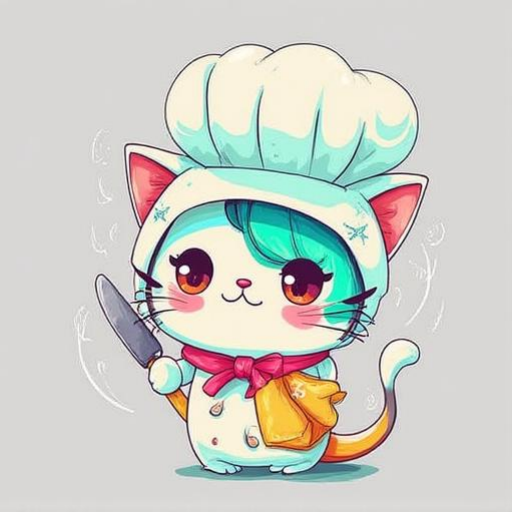}\hfill%
\includegraphics[width=0.164\linewidth,height=0.100\textheight,keepaspectratio]{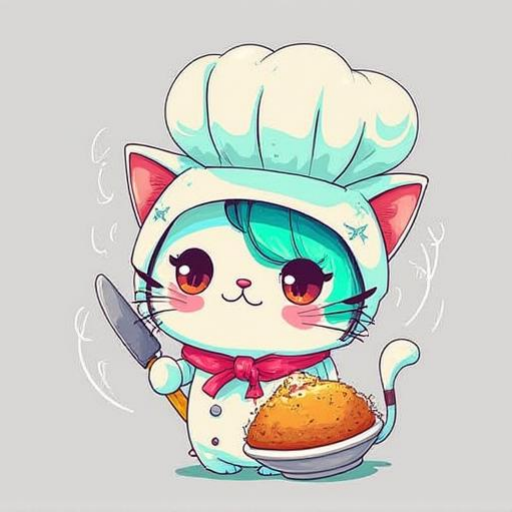}\hfill%
\includegraphics[width=0.164\linewidth,height=0.100\textheight,keepaspectratio]{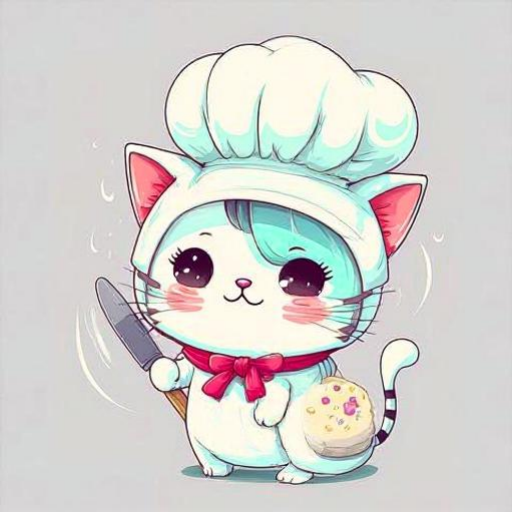}\hfill%
\includegraphics[width=0.164\linewidth,height=0.100\textheight,keepaspectratio]{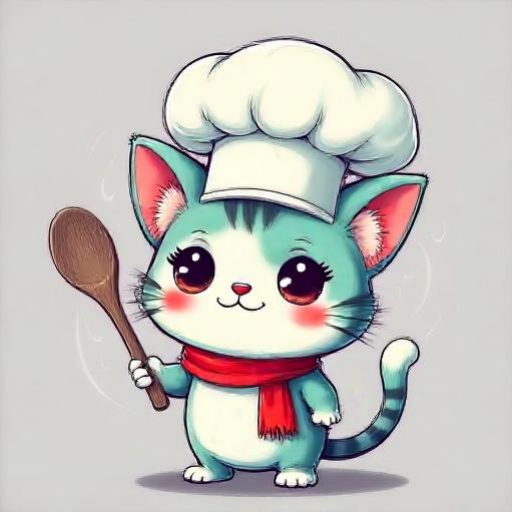}\hfill%
\includegraphics[width=0.164\linewidth,height=0.100\textheight,keepaspectratio]{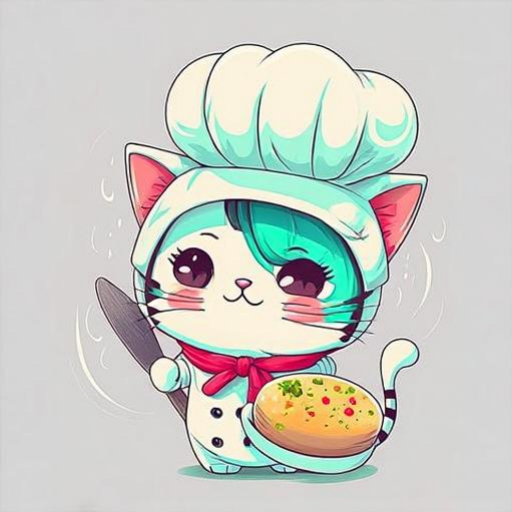}

\par\vspace{0.4mm}

{\fontsize{9}{10}\selectfont\itshape
A cute cartoon cat with a chef hat \deltext{and a pie}.\par}
\end{minipage}

\end{minipage}

\end{figure*}

\end{document}